\pdfoutput=1
\documentclass[11pt]{article}
\extrafloats{40}
\usepackage[utf8]{inputenc}
\usepackage[T1]{fontenc}
\usepackage{amsmath,amsthm}
\usepackage{newtxtext,newtxmath}

\usepackage{amssymb}
\usepackage{graphicx,booktabs,tabularx,array,microtype}
\usepackage{flafter,caption}
\usepackage[section]{placeins}

\usepackage[margin=1in]{geometry}
\usepackage[table]{xcolor}
\usepackage{titlesec,etoolbox}
\usepackage[authoryear,round]{natbib}
\usepackage{hyperref}
\usepackage{cleveref}
\hypersetup{
  colorlinks=true,
  linkcolor=blue!50!black,
  citecolor=blue!50!black,
  urlcolor=blue!50!black,
  pdftitle={SymbolicLight V3: Native Row- and Block-Sparse Dual-Path Language Modeling, Sub-3-Bit Zero-Index Compilation, Orthogonal Self-Speculation, and Tiered Hardware Execution},
  pdfauthor={Ting Liu},
  pdfkeywords={activation-sparse language models; block-sparse cortical FFN; dual-path hybrid architecture; real-gated linear recurrent unit; continuous firm shrinkage; dual-stage homeostasis; sub-3-bit zero-index compilation; orthogonal self-speculative decoding; conditional memory; memory-bandwidth roofline}
}

\definecolor{slblue}{HTML}{3568A8}
\definecolor{slgreen}{HTML}{168579}
\definecolor{slpale}{HTML}{EDF4F6}
\titleformat{\section}{\large\bfseries\color{black}}{\thesection}{0.7em}{}
\titleformat{\subsection}{\normalsize\bfseries}{\thesubsection}{0.7em}{}
\titleformat{\subsubsection}{\small\bfseries}{\thesubsubsection}{0.6em}{}
\renewcommand{\arraystretch}{1.16}
\arrayrulecolor{black}

\newtheorem{proposition}{Proposition}
\crefname{proposition}{Proposition}{Propositions}
\Crefname{proposition}{Proposition}{Propositions}

\newcommand{\slvone}{\mbox{SymbolicLight}~V1}
\newcommand{\slvtwo}{SL\mbox{-}V2}
\newcommand{\slvthree}{\mbox{SymbolicLight}~V3}
\newcommand{\slblock}{\mbox{SymbolicLight-Block}}
\newcommand{\moehybrid}{\mbox{MoE-Hybrid}}
\newcommand{\moefull}{\mbox{MoE-FullAttn}}
\newcommand{\firebit}{\texttt{SL3-FireBit}}
\newcommand{\deltaspec}{\texttt{SL3-DeltaSpec}}
\newcommand{\cleanengram}{\texttt{SL3-CleanEngram}}
\newcommand{\cublas}{\texttt{cuBLAS}}
\newcommand{\gnew}{GPT\mbox{-}2~194M}
\newcommand{\relulocal}{ReLU$^2$\mbox{-}Local}
\newcommand{\tps}{tok/s}
\newcolumntype{Y}{>{\raggedright\arraybackslash}X}
\newcommand\blfootnote[1]{%
  \begingroup
  \renewcommand\thefootnote{}\footnote{#1}%
  \addtocounter{footnote}{-1}%
  \endgroup
}

\title{\textbf{SymbolicLight V3: Native Row- and Block-Sparse Dual-Path Language Modeling, Sub-3-Bit Zero-Index Compilation, Orthogonal Self-Speculation, and Tiered Hardware Execution}}
\author{Ting Liu\\SymbolicLight Research\\Foshan, Guangdong, China\\\texttt{research@symboliclight.com}}
\date{January 4, 2027}

\begin{document}
\maketitle
\blfootnote{arXiv v2 (January 4, 2027; v1 posted December 23, 2026 as \texttt{arXiv:2612.38845v1}). Relative to v1, v2 adds Tensor-Core cortical block-firing and Dual-Stage Supply Homeostasis against fine-grained Mixture-of-Experts (\Cref{sec:block}), post-deadzone sub-3-bit zero-index compilation (\Cref{subsec:firebit}), zero-reread orthogonal self-speculative CUDA Graph kernels (\Cref{subsec:deltaspec}), and unit-sphere collision-free conditional memory with two-level PCIe circuit breakers (\Cref{subsec:cleanengram}).}

\begin{abstract}
Activation sparsity accelerates language model decoding only when the runtime omits zero-valued inputs from both arithmetic and memory traffic while preserving model quality. Earlier models in this lineage left modeling or execution gaps open: \slvone{} (\texttt{arXiv:2605.21333}) decoded more slowly on dense GPUs, whereas \mbox{SymbolicLight}~V2 (\texttt{arXiv:2609.09772}) lowered Alveo U50C FPGA and ARM CPU energy while trailing a same-budget dense \gnew{} control by roughly 18\% in perplexity. We present the complete native \slvthree{} architecture and execution stack across row-sparse and block-sparse granularities. At the foundational row-sparse level (197.45M parameters, 17 layers, tied 48K vocabulary), \slvthree{} combines \texttt{UnitRMSNorm} ($\mathbb{E}[\gamma_{\mathrm{eff}}^2]\equiv 1$) with straight-through-estimator-free continuous $2\times$ FirmShrink to establish an analytical Gaussian sparsity fixed point without auxiliary $L_1$ penalties, running RoPE + QK-RMSNorm + causal Softmax local attention ($W=256+4$ anchors) in parallel with causal $\mathrm{Conv1d}(k=4)$ and an output-gated Griffin RG-LRU in $O(1)$ inference state. Trained for 50.0B tokens ($253\times$ tokens/parameter) plus 80M chat fine-tuning tokens, \slvthree{} skips 59.94\% of backbone linear weights and outperforms a matched-recipe 50.0B dense \gnew{} control in 11-domain perplexity (35.53 vs.\ 37.82), natural-text bits per byte (1.3612 vs.\ 1.3763), 12,450-item zero-shot commonsense accuracy (39.25\% vs.\ 38.88\%), and 768-item procedural reasoning (35.81\% vs.\ 32.55\%), while bounding pre-norm kurtosis to 17.21 (vs.\ 436.43 in dense \gnew{}) so zero-calibration \texttt{NVFP4} shifts perplexity by only $+2.38\%$ (vs.\ $+308.63\%$). Paired with 1,024-byte anti-prefetch ARMv8.2-A \texttt{SDOT} tiling, fused warp-ballot 128-bit sparse GEMV, register-shuffle \texttt{FP4-E2M1} decoding, and a 17-layer fused \texttt{Split-K} C++/CUDA Graph, single-step decoding reaches 65.49\,\tps{} on ROCK~5T ($17.99\,$GB/s dense-equivalent bandwidth), 494.7\,\tps{} on GTX~1060~6GB ($4.50\times$ at 4K context), and 1,400.7\,\tps{} ($9.26\times$ at 4K) on RTX~5090 ($1{,}806.6\,$GB/s at 1.5B scale).

To scale beyond the $B\ge 8$ multi-request row-union boundary to Tensor Core grouped GEMMs, we introduce \slblock{}, pairing a 3:1 interleaved $O(1)$ mixer with \texttt{CorticalBlockFireFFN} ($3$ shared + $93$ dynamic $128$-channel two-matrix $\mathrm{ReLU}^2$ blocks gated by centered bounded \texttt{UnitRMSNorm}, continuous $\mathrm{FirmShrink}^+$, and a zero-copy 2D-to-3D \texttt{grouped\_mm} hot-switch). In a controlled 0.61B-parameter, 10.0B-token comparison against matched Top-6-of-62 plus 2-shared SwiGLU MoE baselines, \slblock{} cuts active backbone weight reads by 21.66\% below matched-$O(1)$ \moehybrid{} ($16.69\%$ vs.\ $21.31\%$), improves 768-item procedural reasoning by $+7.16\,$pp ($37.76\%$ vs.\ $30.60\%$), varies per-token compute across a $10.0\times$ dynamic range, and lowers FFN \texttt{FP4} traffic at both $B=1$ and $B=64$ via natural Zipf head reuse. Tracing shallow-layer block dormancy to positive-$\mathrm{SiLU}$ cone concentration on the unit sphere ($E_{\mathrm{DC}} + E_{\mathrm{AC}} = 1$), we formulate zero-overhead Dual-Stage Supply Homeostasis ($b_{\mathrm{cone}}=-W_{g2}\mu_{\mathrm{ema}}$ plus an AC swing floor), eliminating 100\% of dead blocks ($36 \to 0$) with a super-additive $-0.44$ perplexity reduction in a 227.30M $2\times 2$ factorial study. Finally, we introduce three native compiler and memory-hierarchy primitives verified on RTX~5090: \firebit{} exploits post-deadzone sparse Hessian skew ($7.33\%$ curvature in cold 50\% FFN channels vs.\ $76.49\%$ in hot 25\%) via zero-index bi-axial permutation ($9.95\times 10^{-14}$ FP64 identity), unidirectional \texttt{Cold(2b)$\to$Warm(3b)$\to$Hot(4b)} Cholesky feedback, and zero-padding 24-bit tri-plane kernels, slashing 197M perplexity at 3.04 bits by 7.53 below 3.25-bit \texttt{INT3} ($7.17\times$ decode speedup over \cublas{} BF16, $20.68\times$ dynamic bandwidth cut); \deltaspec{} proves zero core-reread draft/verify orthogonality via \texttt{TA-FirmShrink} ($\mathcal{S}_{\mathrm{draft}}\cap\mathcal{S}_{\mathrm{verify}}=\varnothing$, 96.61\% lossless acceptance) and defeats \cublas{} BF16 across $11/11$ strata under strict 256\,MiB Cold-L2 cache flushing via a single-kernel 16\,KiB shared-memory union-compaction and lock-free L2 \texttt{Split-K} CUDA Graph ($1.38\times$--$1.42\times$ on 197M; $2.46\times$--$2.63\times$ at $K=4$ on 1.5B, reaching $3{,}614\,$GB/s Cold-L2 / $3{,}706\,$GB/s Warm dense-equivalent bandwidth); and \cleanengram{} nulls $98.93\%$--$98.98\%$ of false-positive hash collisions via unit-sphere \texttt{FirmShrink} while cutting 6.44\,GB host-pinned DDR5 PCIe UVA traffic by 77.34\% ($4.36\times$ throughput, 96.0\% perplexity gain retained).
\end{abstract}


\section{Introduction}
\label{sec:intro}

\subsection{Memory-Bandwidth Limits and Cascading Execution Bottlenecks}
Single-sequence and small-batch autoregressive decoding in large language models (LLMs) is bounded primarily by off-chip memory bandwidth. Generating each token streams most linear projection weights from DRAM (LPDDR, GDDR, or HBM) at an arithmetic intensity of roughly $1$--$2\,$FLOP/byte, leaving Tensor Core and SIMD compute units underutilized. In full-attention Transformers \citep{vaswani2017attention}, the key/value (KV) cache also grows linearly with sequence length, adding memory footprint and per-step read traffic during long-context generation.

Activation sparsity reduces off-chip data movement directly when zero-valued inputs allow the runtime to omit the corresponding weight rows or blocks without reducing total parameter capacity \citep{liu2023dejavu,mirzadeh2024relu,song2024powerinfer,liu2025teal}. Yet building a complete, native activation-sparse language model architecture and inference stack from first principles requires resolving five coupled modeling and systems problems:
\begin{enumerate}
\item \textbf{Differentiable Sparsity Without Gain Drift or STE Distortion:} Discrete binary spikes or coarse event quantizers rely on straight-through estimators (STEs) across non-differentiable thresholds; discarding amplitude precision or allowing unconstrained normalization gains to inflate across long pre-training runs degrades perplexity, reasoning, and low-bit quantization fidelity.
\item \textbf{Hardware-Aligned Single-Step Execution Across Commodity Tiers:} Zero entries in floating-point tensors do not automatically accelerate off-the-shelf CPUs and GPUs; unaligned indirect loads, separate GPU index-compaction launches, and CPU adjacent-line hardware prefetchers readily erase arithmetic savings.
\item \textbf{Scaling Beyond Row-Wise Batch Union Limits Without Rigid Top-$K$ MoE Costs:} Under batched serving ($B \ge 8$), row-wise active sets rapidly approach 100\% union density. Conventional fine-grained Top-$K$ Mixture-of-Experts (MoE) layers \citep{shazeer2017outrageously,dai2024deepseekmoe,deepseek2024v3} address Tensor Core grouping via discrete $\operatorname{TopK}$ routing, but allocate rigid per-token compute regardless of token entropy, inflate multi-request expert unions through forced uniform load balancing \citep{fedus2022switch,wang2024auxlossfree}, and keep sequence mixers dense. Conversely, pairing nonlinear block-gate predictors with unit-sphere normalization introduces a shallow-layer positive-cone DC deadlock that leaves tail blocks permanently dormant.
\item \textbf{Sub-3-Bit Static Compression Without Runtime Gather Index Tables:} Uniform 3-bit and 2-bit post-training quantization \citep{frantar2023gptq,lin2024awq} fails on activation-sparse backbones because post-deadzone channel curvature follows a steep power law, whereas channel-wise mixed precision typically introduces runtime permutation index tables that break memory coalescing and tied embeddings.
\item \textbf{Multi-Token Speculative Union Inflation and Host-Offloaded Memory Traffic:} Standard $K$-token speculative verification \citep{leviathan2023fast,cai2024medusa,li2024eagle} inflates active row unions ($34.8\% \to 63.0\%$ at $K=4$) and rereads heavy core channels under naive shifted-threshold drafting, while offloading static world knowledge to multi-gigabyte host-pinned $N$-gram tables \citep{cheng2026engram} suffers false-positive hash-collision leakage and unthrottled PCIe bus saturation.
\end{enumerate}

\subsection{From SymbolicLight V1 and V2 to V3}
This monograph is the flagship native architectural and systems study of the third generation in the SymbolicLight series, resolving the open problems documented in V1 and V2 and extending the framework across block-sparse scaling, sub-3-bit compilation, orthogonal self-speculation, and conditional memory. \slvone{} \citep{liu2026symboliclightv1} combined Leaky Integrate-and-Fire (LIF) binary spikes with a continuous residual stream, first-order scalar decay, and local sliding-window attention. Pre-trained on 3.0B bilingual tokens across 10 domains, a 194M model achieved 89.96\% encoder spike sparsity within 7.7\% perplexity of a 201M GPT-2 baseline (8.90 vs.\ 8.27), while a follow-up CPU engine \citep{liu2026symboliclightcpu} explored spike-aware INT8 execution; however, running dense matrix multiplications on GPUs lowered RTX~2080~Ti throughput from 91.5 to 22.8\,\tps{}.

\mbox{SymbolicLight}~V2 \citep{liu2026symboliclightv2} extended sparse execution to graded signed events $e_\theta(x)$ and softmax-free $\mathrm{ReLU}\text{--}L_1 + \mathrm{ALiBi}$ local attention on an Alveo U50C FPGA and a ROCK~5T ARM CPU. Holding the checkpoint fixed on the U50C at 175\,MHz, active-row weight gathering and valid-slot KV loading raised short-context decode throughput from 474.6 to 643.2\,\tps{} and reduced estimated gross card energy by 27.6\% (0.06087 to 0.04407\,J/token), while four Cortex-A76 cores reached 65.4\,\tps{} at 0.151\,J/token AC. Nevertheless, at 4.0B tokens V2 trailed a same-budget dense \gnew{} control by roughly 18\% in held-out perplexity (14.75 vs.\ 12.50 on its 48K tokenizer), scored 23.44\% on four-choice procedural reasoning (below the 25\% random baseline), and slowed dense RTX~5090 decoding by 9.6\% (353.9 to 319.8\,\tps{}).

\subsection{Objectives and Eight Contributions}
We investigate whether continuous, large-signal-unbiased shrinkage gates normalized on unit-RMS spheres can anchor an end-to-end native sparse language modeling and execution paradigm---from 50.0B-token row-sparse pre-training and 10.0B-token cortical block-firing scaling down to zero-index sub-3-bit compilation, lock-free L2 self-speculative CUDA Graphs, and PCIe-throttled host conditional memory. All models and kernels in this monograph operate strictly on native \slvthree{} checkpoints and architectures sharing the same 48,000-piece bilingual tokenizer and decontaminated corpus protocol.

This work makes eight integrated contributions:
\begin{enumerate}
\item \textbf{Three-site continuous row-sparse dual-path architecture.} We trace V2's quality deficit to three structural factors and pair \texttt{UnitRMSNorm} with continuous $2\times$ FirmShrink \citep{gao1997waveshrink} to obtain a parameter-free Gaussian $\operatorname{erfc}$ sparsity fixed point, coupling \texttt{RoPE + QK-RMSNorm + Softmax} local attention ($W=256+4$ anchors) in parallel with linear causal depthwise \texttt{Conv1d}($k=4$) and an output-gated Griffin \texttt{RG-LRU} \citep{de2024griffin} across 17 tied-embedding layers (197.45M parameters; \Cref{sec:arch}).
\item \textbf{Controlled row-sparse scaling from 1.0B and 4.0B controls to 50.0B tokens.} Across a 1.0B-token progression ($94.02\%$ linear PPL gap reduction; $N=3$ seeds: $61.19 \pm 0.52$ PPL at $58.96\% \pm 0.30\%$ skip), six leave-one-out and shrinkage ablations including a 201.27M 19-layer \texttt{w/o RG-LRU} control, a 4.0B four-model comparison, and 50.0B-token WSD pre-training plus 80M-token chat SFT, \slvthree{} maintains $59.04\%$--$62.27\%$ backbone skipping and outperforms a matched-recipe 50.0B dense \gnew{} on PPL, BPB, 12,450-item commonsense accuracy, and 768-item procedural reasoning (\Cref{sec:protocol}).
\item \textbf{Zero-calibration quantization immunity under $253\times$ overtraining.} Zero-calibration \texttt{INT8+Q7.8} shifts 47.23M-token PPL by $+0.042\%$ with $0.000\,$pp downstream loss, and under $253\times$--$257\times$ overtraining where dense \gnew{} develops severe pre-norm outliers (max kurtosis $436.43$, \texttt{NVFP4} $+308.63\%$, \texttt{INT4-G128} $+1{,}578.44\%$), \slvthree{} bounds kurtosis to $17.21$ and holds \texttt{NVFP4} within $+2.38\%$ (\Cref{subsec:quant}).
\item \textbf{Cross-tier single-step CPU and GPU co-execution.} Co-designed ARMv8.2-A \texttt{SDOT} 1,024-B anti-prefetch tiling, fused warp-ballot 128-bit sparse GEMV, register-shuffle \texttt{FP4-E2M1} lookup, and a 17-layer fused \texttt{Split-K} C++/CUDA Graph deliver verified end-to-end speedups across ROCK~5T ($65.49\,$\tps{}, $17.99\,$GB/s dense-equivalent bandwidth), GTX~1060~6GB ($419.7$ INT8 / $494.7$ FP4\,\tps{}, $4.50\times$ at 4K), and RTX~5090 ($1.5\mathrm{B}$ backbone $1{,}806.6\,$GB/s; $197\mathrm{M}$ fused Graph $1{,}400.7\,$\tps{}, $9.26\times$ at 4K), alongside explicit batch-union boundaries (\Cref{sec:hardware,sec:roofline}).
\item \textbf{Cortical block-firing architecture (\slblock{}) and 10.0B-token MoE arena.} Extending continuous gating to Tensor-Core block granularity via a 3:1 interleaved $O(1)$ mixer, \texttt{CorticalBlockFireFFN} ($3$ shared + $93$ dynamic $128$-channel $\mathrm{ReLU}^2$ blocks), centered box-bounded \texttt{UnitRMSNorm}, continuous $\mathrm{FirmShrink}^+$, and a bit-exact zero-copy 2D-to-3D \texttt{grouped\_mm} hot-switch, \slblock{} (0.61B, 10.0B tokens) cuts active backbone reads by $21.66\%$ below matched-$O(1)$ \moehybrid{}, improves 768-item procedural reasoning by $+7.16\,$pp ($37.76\%$ vs.\ $30.60\%$), allocates a $10.0\times$ token-adaptive block range, and reduces $B=1..64$ FFN \texttt{FP4} traffic via intra-block zeros and natural Zipf reuse (\Cref{subsec:blk_design,subsec:arena}).
\item \textbf{Positive-$\mathrm{SiLU}$ cone deadlock theory and zero-overhead Dual-Stage Supply Homeostasis.} We prove exact unit-sphere DC/AC energy conservation ($E_{\mathrm{DC}} + E_{\mathrm{AC}} = 1$) explaining why $>91\%$ shallow $\mathrm{SiLU}$ feature-cone concentration locks up to $79.85\%$ of gate energy into static DC offsets, and resolve it via upstream foldable EMA cone subtraction ($b_{\mathrm{cone}}=-W_{g2}\mu_{\mathrm{ema}}$, $+0$ parameters, $+0$ runtime FLOPs) paired with a unit-sphere AC swing floor ($\sigma_{\mathrm{floor}}=0.70$), eliminating $100\%$ of dead blocks ($36 \to 0$) with a super-additive $-0.44$ perplexity improvement in a 227.30M $2\times 2$ factorial study (\Cref{subsec:homeostasis}).
\item \textbf{\firebit{} zero-index sub-3-bit post-deadzone compiler and 24-bit tri-plane kernel.} Exploiting $>20\times$ post-deadzone channel curvature skew via tied-embedding bi-axial inverse permutation ($0\,$B index table, $9.95\times 10^{-14}$ FP64 identity), unidirectional \texttt{Cold(2b)$\to$Warm(3b)$\to$Hot(4b)} upper-triangular Cholesky error absorption, zero-padding 24-bit tri-plane GPU \texttt{sm\_120} register-codebook execution, and an ARM \texttt{G=64} group-fence \texttt{TBL$\to$SDOT} bridge, \firebit{} at $3.037$ bits reduces 11-domain 197M PPL by $7.53$ below $3.25$-bit \texttt{INT3} and $3.95$ below $3.02$-bit per-tensor mixed GPTQ while accelerating 17-layer \texttt{ffn.down} decoding $7.17\times$ over \cublas{} BF16 ($20.68\times$ dynamic bandwidth cut; \Cref{subsec:firebit}).
\item \textbf{\deltaspec{} orthogonal self-speculation and \cleanengram{} conditional-memory circuit breakers.} Target-aligned truncated shrinkage (\texttt{TA-FirmShrink}) guarantees disjoint draft and verify supports ($\mathcal{S}_{\mathrm{draft}}\cap\mathcal{S}_{\mathrm{verify}}=\varnothing$, $0.0\%$ core reread, $96.61\%$ lossless acceptance) and, inside a single-kernel 16\,KiB shared-memory union-compaction and lock-free L2 \texttt{Split-K} CUDA Graph, beats \cublas{} BF16 across $11/11$ strata under strict 256\,MiB Cold-L2 cache flushing ($1.38\times$--$1.42\times$ on 197M; $1.99\times$ at $B=1$ and $2.46\times$--$2.63\times$ at $K=4$ on 1.5B, reaching $3{,}614\,$GB/s Cold-L2 / $3{,}706\,$GB/s Warm dense-equivalent bandwidth; \Cref{subsec:deltaspec}). Complementarily, \cleanengram{} pairs offline mean folding and unit-sphere \texttt{FirmShrink} ($98.93\%$--$98.98\%$ collision zeroing, $30\times$ lower leakage RMS) with a two-level 512\,KiB SRAM consensus bitmap and Layer-0 sparse mask \texttt{popcount} circuit breaker, cutting 6.44\,GB host-pinned DDR5 PCIe UVA traffic by $77.34\%$ ($4.36\times$ throughput at $48.56\,$Mtok/s, retaining $96.0\%$ PPL gain; \Cref{subsec:cleanengram}).
\end{enumerate}

\section{Row-Sparse Dual-Path Architecture and Gaussian Fixed Point}
\label{sec:arch}

\subsection{Structural Diagnosis of the V2 Quality Deficit}
\label{subsec:rootcause}
On our shared 48K bilingual tokenizer and 4.0B-token corpus (\Cref{tab:shootout4b}), \slvtwo{} records a held-out perplexity of $51.43$ compared with $33.59$ for dense \gnew{}. Controlled ablations trace this gap to three structural causes. First, V2 applied a constant surrogate derivative $1/\theta$ across both the dead-zone and rounding steps of $e_\theta(x)=\mathbf{1}[|x|\ge \theta]\operatorname{clip}(\operatorname{round}(x/\theta),-L,L)$, while feeding binary spikes to its decay and feed-forward down-projections. Propagating nonzero gradients through silent regions distorts channel magnitudes and encourages the optimizer to inflate normalization gains $\gamma$ so activations clear the threshold, creating heavy-tailed outlier channels. Second, replacing Softmax with $\mathrm{ReLU}\text{--}L_1$, rotary embeddings with static ALiBi slopes, and continuous Q/K/V vectors with a second discrete quantizer blunted sharp token retrieval needed for symbolic and arithmetic tasks, while V2's input-independent scalar recurrence $h_{\ell,t}=\alpha_\ell \odot h_{\ell,t-1} + (1-\alpha_\ell)\odot z_{\ell,t}$ could not selectively retain or overwrite state based on token content.

Third, untied vocabulary matrices reduced backbone depth. At $V=48{,}000$ and $D=768$, separate input and output embedding tables consume $73.73\mathrm{M}$ parameters ($38.0\%$ of a $194\mathrm{M}$ budget), restricting \slvtwo{} to 12 layers ($110.9\mathrm{M}$ backbone linear parameters) against 22 layers ($156.5\mathrm{M}$) in tied-embedding \gnew{}.

In strict terms, \slvthree{} is not a spiking neural network: it removes binary spikes, stateful LIF integrate-and-reset dynamics, multi-step temporal unrolling, and surrogate STE gradients, and we do not classify it as an SNN. Instead, the progression from V1 through V2 to V3 drops lossy biological-simulation constraints while formalizing three mechanisms that directly reduce hardware memory traffic: thresholded silence for active-row and active-block weight gathering, generalized from binary $\{0,1\}$ and integer events to dead-zone continuous activations obeying the same zero-skipping contract; $O(1)$ leaky-integrator memory, generalized from fixed scalar decay to input-gated \texttt{RG-LRU} recurrence; and homeostatic activity regulation, enforced geometrically through \texttt{UnitRMSNorm} rather than competing $L_1$ penalties.

\subsection{Core Sparsity Primitives: UnitRMSNorm and Continuous \texorpdfstring{$2\times$}{2x} FirmShrink}
\label{subsec:primitives}

\subsubsection{UnitRMSNorm: Preventing Threshold Bypass via Gain Inflation}
Standard RMSNorm \citep{zhang2019rmsnorm} scales normalized activations by an unconstrained vector $\gamma \in \mathbb{R}^D$. When followed by a fixed threshold, gradient descent can raise $\|\gamma\|_2$ globally so that activations escape the dead-zone, causing sparsity to decay over long runs. UnitRMSNorm projects $\gamma$ onto the sphere of unit root-mean-square magnitude:
\begin{equation}
  \gamma_{\mathrm{eff}} = \frac{\gamma}{\sqrt{\frac{1}{D}\sum_{i=1}^{D} \gamma_i^2 + \varepsilon}},
  \qquad
  \operatorname{UnitRMSNorm}(x) = \frac{x}{\sqrt{\frac{1}{D}\sum_{i=1}^{D} x_i^2 + \varepsilon}} \odot \gamma_{\mathrm{eff}},
  \label{eq:unitrmsnorm}
\end{equation}
with $\varepsilon = 10^{-6}$, satisfying the exact identity
\begin{equation}
  \mathbb{E}_{i}\!\left[\gamma_{\mathrm{eff},i}^2\right] \equiv 1.
  \label{eq:unitrms_identity}
\end{equation}
The optimizer can redistribute relative gain across channels, amplifying informative features while pushing redundant ones into the dead-zone, yet cannot bypass downstream thresholds by inflating overall scale. Bounding $\gamma_{\mathrm{eff}}$ also limits outlier channel growth during $250\times$ overtraining (\Cref{subsec:quant}), and $\gamma_{\mathrm{eff}}$ folds into static weights offline at zero runtime cost.

\subsubsection{Continuous \texorpdfstring{$2\times$}{2x} FirmShrink}
For threshold $t \ge 0$, $\operatorname{SoftShrink}(x;t)=\operatorname{sign}(x)\operatorname{ReLU}(|x|-t)$ is continuous everywhere but subtracts $t$ from every surviving large activation, compounding variance loss across layers. Conversely, $\operatorname{HardShrink}(x;t)=x\cdot\mathbf{1}[|x|>t]$ leaves large signals unbiased, but its $\pm t$ step discontinuity at $|x|=t$ requires an STE during training and turns small fixed-point rounding perturbations near $|x|\approx t$ into $\pm t$ jumps at inference (\Cref{subsec:ablation}).

\slvthree{} adopts the continuous piecewise-linear $2\times$ FirmShrink operator \citep{gao1997waveshrink}:
\begin{equation}
  \operatorname{FirmShrink}(x; t) = \operatorname{sign}(x)\cdot \min\!\Big(|x|,\; 2\operatorname{ReLU}(|x| - t)\Big),
  \label{eq:firmshrink}
\end{equation}
with piecewise form and sub-derivative
\begin{equation}
  \operatorname{FirmShrink}(x; t) =
  \begin{cases}
    0, & |x| \le t, \\
    2(|x| - t)\operatorname{sign}(x), & t < |x| < 2t, \\
    x, & |x| \ge 2t,
  \end{cases}
  \qquad
  \frac{\partial \operatorname{FirmShrink}(x; t)}{\partial x} =
  \begin{cases}
    0, & |x| \le t, \\
    2, & t < |x| < 2t, \\
    1, & |x| \ge 2t.
  \end{cases}
  \label{eq:firmshrink_deriv}
\end{equation}
Equation~\eqref{eq:firmshrink_deriv} is globally Lipschitz-2 continuous with exact gradients and no STE, preserves exact signal amplitude ($y=x$) for all $|x|\ge 2t$, maps near-threshold quantization noise smoothly across $[t,2t]$, and reduces in hardware to compare, subtract, shift-by-one, and clamp operations.

\subsubsection{Analytical Gaussian Sparsity Fixed Point}
Because \Cref{eq:unitrms_identity} fixes the per-channel mean-square gain to unity, normalized pre-gate activations closely follow $u \sim \mathcal{N}(0, 1)$. The probability of a nonzero output at threshold $t$ is given by the complementary error function:
\begin{equation}
  p_{\mathrm{nz}}(t) = \mathbb{P}(|u| > t) = \operatorname{erfc}\!\left(\frac{t}{\sqrt{2}}\right).
  \label{eq:erfc_fixed_point}
\end{equation}
Because the tail $|u|\ge 2t$ passes unattenuated, preserved signal variance exceeds active density. At Site~1 ($t_1 = 0.42$), \Cref{eq:erfc_fixed_point} predicts $p_{\mathrm{nz}}(0.42) = 67.45\%$, and the 50.0B checkpoint averages $66.24\%$ active elements while retaining $92.61\%$ of input variance. At Site~2 ($t_2 = 0.75$), \Cref{eq:erfc_fixed_point} predicts $p_{\mathrm{nz}}(0.75) = 45.33\%$, and the 50.0B checkpoint measures $40.19\%$ active elements while retaining $74.34\%$ of input variance. At Site~3, feed-forward hidden units use $\operatorname{ReLU}^2(z)=\operatorname{ReLU}(z)^2$ \citep{so2021primer}, zeroing negative values and quadratically damping small positive responses to yield $5.82\%$ active units at 50.0B tokens. Target memory-read ratios are therefore set directly through $(t_1, t_2)$ and hold steady throughout training without competing $L_1$ sparsity penalties.

\subsection{Three-Site Dynamic Sparsity Contract and \texorpdfstring{$O(1)$}{O(1)}-State Dual-Path Mixer}
\label{subsec:dualpath}

\begin{figure}[!t]
  \centering
  \includegraphics[width=\textwidth]{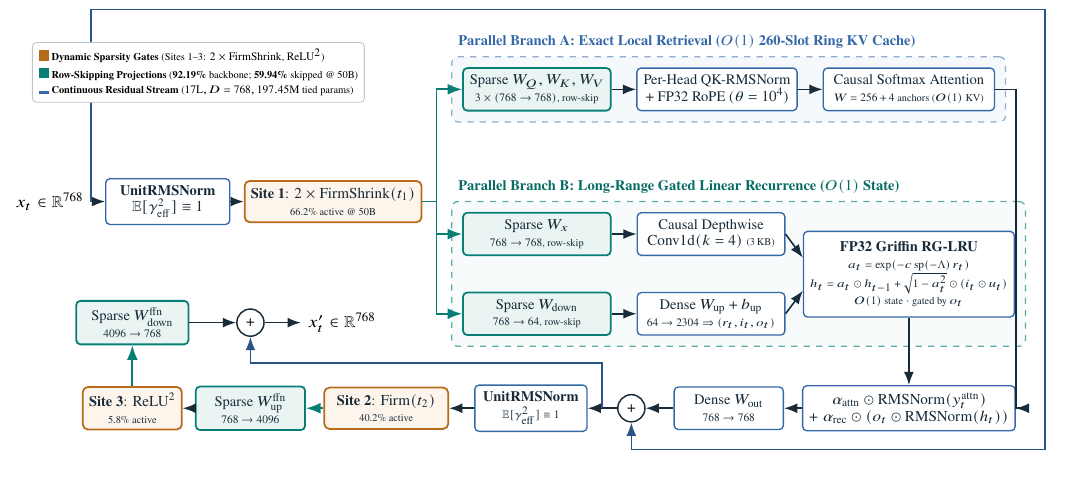}
  \caption{Single-block row-sparse architecture and three-site dynamic sparsity contract of \slvthree{} (17 layers, $D=768$). Site~1 shares one sparse input vector across five linear projections ($W_Q, W_K, W_V, W_x, W_{\mathrm{down}}$); Site~2 gates $W_{\mathrm{up}}^{\mathrm{ffn}}$; Site~3 ($\mathrm{ReLU}^2$) gates $W_{\mathrm{down}}^{\mathrm{ffn}}$. Sites~1--3 cover 92.19\% of backbone linear weights while both temporal branches run in $O(1)$ inference state.}
  \label{fig:arch}
\end{figure}

\Cref{fig:arch} illustrates one row-sparse \slvthree{} block. Each layer executes a local Softmax attention branch in parallel with a causal convolution and gated linear recurrence branch, placing dynamic zero-skipping gates at the three main projection inputs.

\subsubsection{Parallel Branch A: Local Sliding-Window Softmax Attention}
Branch~A applies dynamic sparsity only at its shared input $s_t = \operatorname{FirmShrink}(\operatorname{UnitRMSNorm}(x_t); t_1)$ and preserves continuous floating-point or fixed-point precision inside attention. Projected queries and keys $Q, K \in \mathbb{R}^{H \times d_h}$ ($H=12, d_h=64$) pass through parameter-free per-head \texttt{QK-RMSNorm} \citep{dehghani2023vit22b} and FP32 Rotary Position Embedding (RoPE, $\theta=10{,}000$; \citealp{su2024roformer}). Causal Softmax attention covers the latest $W=256$ tokens plus the first $4$ sequence tokens acting as global attention anchors \citep{xiao2024streamingllm}, fixing the KV ring buffer at $260$ slots ($O(1)$ state).

\subsubsection{Parallel Branch B: Linear Causal Conv4 and Output-Gated Griffin RG-LRU}
To propagate context beyond the 256-token window without $O(L)$ KV growth, Branch~B pairs a short causal convolution with an output-gated real-gated linear recurrent unit adapted from Griffin \citep{de2024griffin}. Reusing the Site~1 sparse vector $s_t$, Branch~B computes $v_t = W_x s_t \in \mathbb{R}^D$ together with a rank-$64$ linear gate bottleneck ($W_{\mathrm{down}} \in \mathbb{R}^{64\times D}$ without bias; $W_{\mathrm{up}} \in \mathbb{R}^{3D\times 64}$ with zero-initialized bias $b_{\mathrm{up}} \in \mathbb{R}^{3D}$):
\begin{equation}
  g_t = W_{\mathrm{up}}(W_{\mathrm{down}} s_t) + b_{\mathrm{up}} \in \mathbb{R}^{3D},
  \qquad
  [r_t^{\mathrm{pre}},\, i_t^{\mathrm{pre}},\, o_t^{\mathrm{pre}}] = \operatorname{split}(g_t).
  \label{eq:gate_bottleneck}
\end{equation}
A bias-free linear causal depthwise convolution with $k=4$ (initialized to $1.0$ on the current tap and $\mathcal{N}(0, 0.02^2)$ on the three history taps) produces $u_t = \operatorname{Conv1d}_{k=4}(v_{t-3:t})$. Its streaming shift state occupies $3\,$KB per layer ($52{,}224$ taps across 17 layers) and adds no extra nonlinearity.

Sigmoid gates $r_t=\sigma(r_t^{\mathrm{pre}})$, $i_t=\sigma(i_t^{\mathrm{pre}})$, and $o_t=\sigma(o_t^{\mathrm{pre}})$ control decay modulation, input write, and output gating. With per-channel parameter $\Lambda \in \mathbb{R}^D$ initialized so that $a_{\mathrm{base}}\big|_{r_t=1} = \exp(-c\,\operatorname{softplus}(-\Lambda)) = 2^{-1/\tau_{1/2}}$ spans log-uniform half-lives $\tau_{1/2}\in[2,512]$ tokens in the 50.0B model ($\tau_{1/2}\in[2,350]$ in the 1.0B and 4.0B runs) and $c=8.0$, the variance-preserving FP32 recurrence is
\begin{align}
  a_t &= \exp\!\big(-c \cdot \operatorname{softplus}(-\Lambda) \cdot r_t\big) \in (0, 1)^D, \label{eq:rglru_a} \\
  h_t &= a_t \odot h_{t-1} + \sqrt{1 - a_t^2 + \varepsilon} \odot (i_t \odot u_t). \label{eq:rglru_h}
\end{align}
Training evaluates \Cref{eq:rglru_h} via a custom FP32 Triton scan kernel (with a Hillis--Steele parallel scan fallback), while autoregressive decoding updates $h_t$ in a single $O(1)$ vector FMA step.

Before merging into $W_{\mathrm{out}}$, parameter-free channel \texttt{RMSNorm} normalizes both branch outputs, which are then weighted by learned vectors $\alpha_{\mathrm{attn}}, \alpha_{\mathrm{rec}} \in \mathbb{R}^D$ (initialized to $\mathbf{1}$) and output gate $o_t$:
\begin{equation}
  y_t = W_{\mathrm{out}}\!\Big(\alpha_{\mathrm{attn}} \odot \operatorname{RMSNorm}(y_t^{\mathrm{attn}}) + \alpha_{\mathrm{rec}} \odot \big(o_t \odot \operatorname{RMSNorm}(h_t)\big)\Big).
  \label{eq:fusion}
\end{equation}
At 50.0B tokens (\Cref{tab:scaling50b}), the recurrent branch contributes $49.07\%$ of fused RMS amplitude with gated inter-branch cosine $-0.3778$, indicating balanced complementary specialization across the two paths.

\subsubsection{Parameter Ledger and Active-Row Weight Gathering}
\slvthree{} stacks 17 blocks with tied input/output embeddings (embedding scale $\sqrt{768}\approx 27.713$, $D=768$, $H=12$, $D_{\mathrm{ff}}=4{,}096$, $V=48{,}000$), totaling $197{,}454{,}336$ parameters ($+1.78\%$ vs.\ \gnew{}'s $194.00\mathrm{M}$; \Cref{tab:ledger}). Storing transposed weights $W^{\mathsf{T}} \in \mathbb{R}^{K \times N}$ row-major by input channel converts single-sequence sparse GEMV into contiguous active-row accumulation:
\begin{equation}
  y = \sum_{k \in \mathcal{A}(x)} x_k \cdot W^{\mathsf{T}}_{k, :},
  \qquad
  \mathcal{A}(x) = \{k \in [0, K) : x_k \ne 0\}.
  \label{eq:row_gather}
\end{equation}
All five Site~1 projections share the active index set $\mathcal{A}(s_t)$, amortizing nonzero screening fivefold. At wider hidden dimensions (such as $1.5\mathrm{B}$ at $D=2{,}048$), the dense tied-head share drops from $18.67\%$ to roughly $6.9\%$, bringing whole-model read savings close to the backbone skip rate.

\begin{table}[!t]
\centering
\caption{Parameter ledger and three-site sparsity coverage of row-sparse \slvthree{} (197.45M). Active percentages are measured over all 47,228,904 tokens of \texttt{val.bin} on the 50.0B checkpoint ($t_1=0.42, t_2=0.75$; the 4.0B control uses $t_1=0.35, t_2=0.65$ and reads $46.92\%$ of backbone weights, skipping $53.08\%$).}
\label{tab:ledger}
\resizebox{\textwidth}{!}{%
\begin{tabular}{llrrrlr}
\toprule
Parameter Group / Projection Site & Per-Layer Shape & Layer Params & 17-Layer Total & Backbone \% & Dynamic Sparsity Primitive & 50B Active \% \\
\midrule
Site 1: $W_{Q,K,V} + W_x + W_{\mathrm{down}}$ & $768 \to 3{,}136$ (5 mats) & 2,408,448 & 40,943,616 & 25.52\% & $\mathrm{UnitRMSNorm} + 2\times\mathrm{FirmShrink}(t_1)$ & 66.24\% \\
Site 2: $W_{\mathrm{up}}^{\mathrm{ffn}}$ & $768 \to 4{,}096$ & 3,145,728 & 53,477,376 & 33.33\% & $\mathrm{UnitRMSNorm} + 2\times\mathrm{FirmShrink}(t_2)$ & 40.19\% \\
Site 3: $W_{\mathrm{down}}^{\mathrm{ffn}}$ & $4{,}096 \to 768$ & 3,145,728 & 53,477,376 & 33.33\% & $\mathrm{ReLU}^2$ & 5.82\% \\
Dense backbone: $W_{\mathrm{out}} + W_{\mathrm{up}}$ & $768\to 768;\; 64\to 2{,}304$ & 737,280 & 12,533,760 & 7.81\% & Dense execution & 100.00\% \\
\midrule
Backbone linear subtotal & -- & 9,437,184 & 160,432,128 & 100.00\% & 92.19\% dynamically sparse-gated & 40.06\% (59.94\% skip) \\
On-chip causal $\mathrm{Conv1d}(k=4)$ & $768 \times 4$ & 3,072 & 52,224 & -- & On-chip shift register & -- \\
1D norms, gates \& biases (incl.\ $\mathrm{LN}_f$) & -- & 6,144 (+1,536) & 105,984 & -- & On-chip vector constants & -- \\
Tied embedding / head ($E \equiv W_{\mathrm{head}}$) & $48{,}000 \times 768$ & -- & 36,864,000 & -- & Dense INT8 readout & 100.00\% \\
\midrule
Whole-model total & -- & -- & 197,454,336 & -- & Active whole-model INT8: 101.13\,MB/tok & Backbone: 64.26\,MB/tok \\
\bottomrule
\end{tabular}}
\end{table}

\section{Single-Step Cross-Platform Hardware Co-Execution Design}
\label{sec:hardware}

Turning \Cref{eq:row_gather} into wall-clock latency reductions requires matching the memory hierarchy of each processor class. On GPUs, launching a separate index-compaction kernel adds $10$--$12\,\mu$s of launch and synchronization overhead per site, exceeding the $4$--$10\,\mu$s GEMV execution time of a 197M matrix, while unaligned indirect loads forfeit 128-bit memory transaction coalescing. On ARM CPUs, skipping individual 64-B cache lines at moderate density ($\sim 50\%$) still triggers L2 adjacent-line hardware prefetchers and 2\,KB DRAM row-buffer opens across skipped rows, leaving off-chip bus traffic largely unchanged.

\subsection{GPU Execution: Fused Warp-Ballot 128-Bit Sparse GEMV and FP4 Register-Shuffle LUT}
\label{subsec:gpu_kernels}
Microbenchmarks on RTX~5090 ruled out Triton indirect indexing (which lowered to scalar loads) and two-pass CUDA index compaction (dominated by $\sim 12\,\mu$s compaction sync). Our fused warp-ballot 128-bit sparse GEMV screens and gathers active rows in one kernel pass without global index buffers. Transposed weights $W^{\mathsf{T}} \in \mathbb{R}^{K \times N}$ are tiled along $N$ into 128-bit (\texttt{uint4}, 16\,B = 16 \texttt{INT8} or 8 \texttt{BF16} elements) column strips with configurable \texttt{Split-K} reduction along $K$. Each 32-thread warp loads 32 consecutive inputs $x_{k_0 : k_0+31}$ into registers and computes a 32-bit active bitmap in a single instruction via \texttt{mask = \_\_ballot\_sync(0xFFFFFFFF, x\_val != 0.0f)}. All lanes then step uniformly through set bits using \texttt{lane = \_\_ffs(mask) - 1} and \texttt{mask \&= mask - 1}, broadcast $x_k$ via \texttt{\_\_shfl\_sync}, and issue contiguous 512-B warp-wide \texttt{uint4} loads across $N$ for active rows while omitting zero rows without branch divergence.

For end-to-end execution on both Pascal (\texttt{sm\_61}) and Blackwell (\texttt{sm\_120}), we fuse \texttt{UnitRMSNorm + FirmShrink}, \texttt{float2}-coalesced 260-slot local attention, \texttt{Conv4} shift updates, and \texttt{RG-LRU} recurrence into native device kernels captured inside a single C++/CUDA Graph, eliminating roughly 600 PyTorch micro-launches per token. To run 4-bit \texttt{FP4-E2M1} ($\pm\{0, 0.5, 1, 1.5, 2, 3, 4, 6\}$, $G=128$ with FP16 scales) on legacy GPUs lacking native FP4 Tensor Cores (such as Pascal GTX~1060), lanes $0..15$ keep the 16 float levels in registers and decode each 4-bit nibble in one instruction via \texttt{\_\_shfl\_sync(0xFFFFFFFF, lut\_reg, nibble)} with zero shared-memory traffic, whereas the Blackwell \texttt{sm\_120} fused graph engine decodes packed byte pairs through a single-cycle \texttt{\_\_constant\_\_} lookup table. Under this layout, the 197.45M model (FP4 backbone plus INT8 tied head) occupies $141.21\,$MB VRAM and reads $32.34\,$MB of active backbone weights per token.

\subsection{ARM64 CPU Execution: SDOT with 1,024-Byte Anti-Prefetch Tiling}
\label{subsec:arm_kernels}
On heterogeneous ARM boards (ROCK~5T with RK3588: $4\times$ Cortex-A76 + $4\times$ Cortex-A55, $13.6$--$14.2\,$GB/s LPDDR5), naive 64-B row skipping fails to outperform a pre-packed dense \texttt{SDOT} baseline at Site~2 ($\sim 50\%$ active) due to L2 adjacent-line over-prefetching, and 8-thread OpenMP scheduling stalls big cores behind Cortex-A55 threads ($5.5$--$15.9\,$\tps{}). Our standalone C++17 ARMv8.2-A engine pins worker threads strictly to the four Cortex-A76 cores (\texttt{cpu4--cpu7}), packs 4 input channels for \texttt{vdotq\_s32} (\texttt{SDOT}, 16 $\mathrm{INT8}\times\mathrm{INT8}\to\mathrm{INT32}$ MACs per instruction), and organizes Site~2 ($N=4{,}096$) into a 1,024-byte contiguous block layout (\texttt{[N/1024, K, 1024]}), paired with in-register 64-B \texttt{4\texttimes 16 vtrn + SDOT} tiling on Sites~1 and~3. Grouping 16 cache lines per input channel lets hardware prefetching stream sequentially within active 1\,KB blocks while stepping cleanly over full 1\,KB spans whenever an input is zero.

\subsection{Compatibility with SymbolicLight V2 FPGA Streaming Dataflow}
\label{subsec:fpga_continuity}
\slvthree{}'s three-site zero-skipping interface preserves V2's Alveo U50C HBM active-row gather and ring-KV execution contract \citep{liu2026symboliclightv2}. Updating the on-chip modules requires replacing $\mathrm{ReLU}\text{--}L_1 + \mathrm{ALiBi}$ with 260-slot \texttt{RoPE + QK-RMSNorm + Softmax} and replacing scalar decay with a $3\,$KB/layer \texttt{Conv4} shift register plus a 768-channel \texttt{RG-LRU} update. Because the present study focuses on end-to-end acceleration on unmodified CPUs and GPUs, FPGA RTL synthesis and board-sensor power measurements for \slvthree{} are deferred to dedicated hardware work, and V2's U50C energy numbers are not attributed to \slvthree{}.

\section{Row-Sparse Experimental Protocol and Scaling Results (1.0B to 50.0B)}
\label{sec:protocol}

\subsection{Corpora, Shared 48K Tokenizer, Decontamination, and Six-Task Protocol}
All pre-trained and baseline models constructed in this work share the 48,000-piece bilingual SentencePiece BPE tokenizer \texttt{sl48k\_ufw\_v3} (SHA-256 \texttt{c986a911...76942e98}) and train on strictly disjoint splits. Stage-1 pre-training uses \texttt{ufw\_v1\_1} ($59.94\mathrm{B}$ tokens), covering 11 English, Chinese, code, mathematics, encyclopedia, classical literature, and parallel text strata (\texttt{code\_other}, \texttt{code\_python}, \texttt{en\_books}, \texttt{en\_web}, \texttt{en\_wikisource}, \texttt{math}, \texttt{parallel}, \texttt{zh\_edu}, \texttt{zh\_web}, \texttt{zh\_wikipedia}, \texttt{zh\_wikisource}). Every 1.0B and 4.0B run consumes the identical leading prefix (\texttt{ufw\_v1\_1\_slice5b}), while Stage~1 of the 50.0B run consumes the first $43.00\mathrm{B}$ tokens ($71.74\%$) in a single pass. Stage-2 long-context annealing ($L=1{,}024$) uses \texttt{cooldown\_v1\_8b} ($7.46\mathrm{B}$ tokens), a six-source bilingual mix comprising top-5\% filtered Chinese web ($24.51\%$, shard-disjoint from Stage~1), English Cosmopedia~v2 ($21.85\%$), curated Python code ($14.75\%$), English Wikipedia ($14.08\%$), bilingual Q\&A text ($12.74\%$, with a disjoint 25\% tail reserved for SFT), and FineMath~4+ ($12.07\%$), consuming $7.00\mathrm{B}$ tokens in a single pass. Prior to training, exact document matching plus 13-word and 32-character sliding-window hash filtering against all 18,300 held-out documents, 13,218 benchmark questions, and 218 generation prompts removed $855{,}391$ candidate documents. Held-out \texttt{val.bin} contains $47{,}228{,}904$ scored tokens ($172{,}153{,}943$ UTF-8 bytes across 11 strata), and post-training chat SFT uses the reserved $80\mathrm{M}$ assistant response tokens.

\Cref{tab:recipes} summarizes the row-sparse model configurations and schedules. Checkpoints are evaluated in strict IEEE FP32 (TF32 disabled) with runner \texttt{shootout\_eval\_20260920\_v1} across six tasks: (1)~held-out \texttt{val.bin} perplexity ($47.23\mathrm{M}$ tokens across 11 strata); (2)~natural-text Heldout BPB ($172.15\mathrm{M}$ UTF-8 bytes for tokenizer-neutral comparison); (3)~zero-shot commonsense benchmarks (\texttt{mc\_downstream}, 12,450 items: PIQA 1,838 [\citealp{bisk2020piqa}], HellaSwag 10,042 [\citealp{zellers2019hellaswag}], and ARC-Easy 570 [\citealp{clark2018arc}], reporting raw \texttt{acc}, length-normalized \texttt{acc\_norm}, and byte-normalized \texttt{acc\_bpb}); (4)~procedurally generated four-choice reasoning (\texttt{mc\_procedural}, 768 items synthesized after training across EN/ZH arithmetic, EN/ZH logic, Python integer expressions, and number sequences, 128 per category); (5)~greedy 64-token repetition diagnostics (\texttt{noloop}, 240 continuations over 40 open prompts and 200 corpus prefixes, recording \texttt{no\_loop\_rate} and \texttt{hard\_loop\_rate}); and (6)~internal numerical probes (\texttt{probe}: causal padding perturbation error, simulated zero-calibration \texttt{INT8+Q7.8} $\Delta\mathrm{CE}$ and Top-1 agreement, layerwise kurtosis, active rates, and branch RMS share).

\begin{table}[!htbp]
\centering
\caption{Row-sparse model configurations and training schedules. At 5.0B tokens of the 50.0B run, a 500M-token decay fork produced the 5.5B gate checkpoint while the main WSD trunk held peak learning rate $5\times 10^{-4}$ to 43.0B before 7.0B Stage-2 annealing at $L=1{,}024$. Dense \gnew{} (50.0B) used the identical $43\mathrm{B}+7\mathrm{B}$ data and WSD schedule (0 skipped steps).}
\label{tab:recipes}
\resizebox{\textwidth}{!}{%
\begin{tabular}{lrrllll}
\toprule
Model / Stage & Params & Layers / Vocab & Sequence Mixer & Dynamic Sparsity Sites & Token Budget (Batch) & Precision \& Schedule \\
\midrule
\gnew{} (Dense 4B / 50B) & 194.00M & 22L, tied 48K & Full causal Softmax ($L=512 / 1024$) & None (0\% skip) & 4.0B (98K) / 43B+7B (262K) & BF16 + FP32 master, Cosine / WSD \\
\relulocal{} (FFN-only) & 194.88M & 14L, untied 48K & $256+4$ ALiBi Softmax (no recurrence) & Site 3 only ($\mathrm{ReLU}^2$) & 4.0B (98,304 tok/step) & BF16 + FP32 master, Cosine \\
\slvtwo{} (V2 baseline) & 194.02M & 12L, untied 48K & $256+4$ ALiBi $\mathrm{ReLU}\text{-}L_1 \parallel$ scalar decay & Graded events + binary spikes & 4.0B (98,304 tok/step) & BF16 + FP32 master, Cosine \\
\slvthree{} (4B control) & 197.45M & 17L, tied 48K & $256+4$ RoPE Softmax $\parallel$ Conv4 + RG-LRU & Sites 1--3: $\mathrm{Firm}(0.35, 0.65) + \mathrm{ReLU}^2$ & 4.0B (98,304 tok/step) & BF16 + FP32 RG-LRU scan, Cosine \\
\slvthree{} (50B main) & 197.45M & 17L, tied 48K & Same (Stage 2 annealed at $L=1{,}024$) & Sites 1--3: $\mathrm{Firm}(0.42, 0.75) + \mathrm{ReLU}^2$ & 43.0B + 7.0B (262,144 tok/step) & WSD ($5\text{e-}4 \to 3\text{e-}6$, z-loss $1\text{e-}4$, 0 skips) \\
\bottomrule
\end{tabular}}
\end{table}

\subsection{1.0B-Token Architectural Progression and 4.0B-Token Four-Model Comparison}
\label{subsec:evol1b}

\begin{figure}[!htbp]
  \centering
  \includegraphics[width=\textwidth]{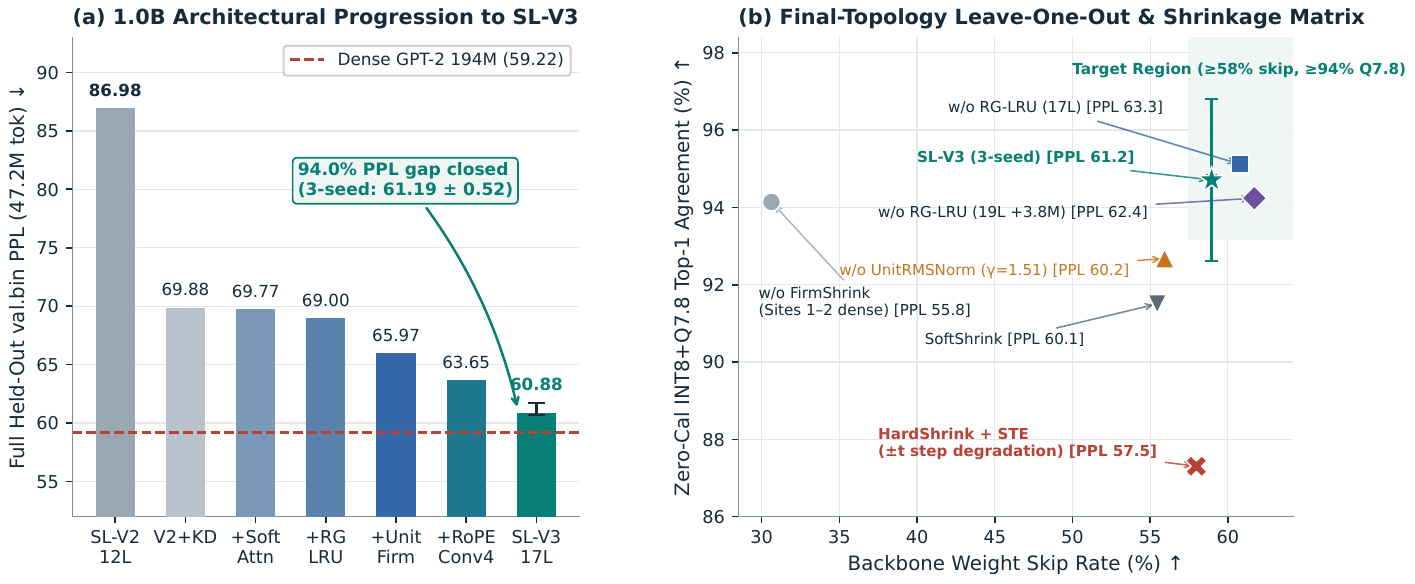}
  \caption{1.0B-token architectural progression and 17-layer ablations. (a)~Held-out \texttt{val.bin} perplexity across successive 1.0B runs, narrowing the \slvtwo{}--\gnew{} difference by 94.0\% ($N=3$ seeds: $61.19 \pm 0.52$). (b)~Single-factor leave-one-out and shrinkage ablations on the 17-layer topology, plotting backbone weight skip rate against zero-calibration \texttt{INT8+Q7.8} Top-1 agreement (\texttt{val.bin} PPL in brackets). Discontinuous \texttt{HardShrink+STE} drops to 87.30\% fixed-point agreement due to near-threshold rounding flips.}
  \label{fig:evol}
\end{figure}

Before launching multi-day runs, we evaluated each architectural modification incrementally on the same 1.0B-token prefix of \texttt{ufw\_v1\_1\_slice5b}. \Cref{fig:evol}a and \Cref{tab:evol1b} report full \texttt{val.bin} perplexity across this progression. Adding dense-teacher logit distillation to an unchanged V2 graph plateaus at $69.88$, and replacing fixed scalar decay with an initial Griffin RG-LRU branch reaches $69.00$. Introducing \texttt{UnitRMSNorm + $2\times$ FirmShrink} lowers perplexity by $3.03$ points to $65.97$; restoring \texttt{RoPE + QK-RMSNorm + Conv4 + output gating} reduces perplexity by a further $2.32$ points to $63.65$; and tying the 48K vocabulary to expand the backbone to 17 layers with normalized dual-branch fusion reaches $60.8768$ compared with $59.2164$ for dense \gnew{}, narrowing the linear perplexity difference by $94.02\%$ ($92.81\%$ in cross-entropy).

\begin{table}[!htbp]
\centering
\caption{1.0B-token same-slice architectural progression on full \texttt{val.bin} (47.23M tokens). Linear gap reduced is $(\mathrm{PPL}_{\mathrm{V2}}-\mathrm{PPL})/(\mathrm{PPL}_{\mathrm{V2}}-\mathrm{PPL}_{\mathrm{GPT2}})$; in cross-entropy, \slvthree{} narrows the difference by $92.81\%$.}
\label{tab:evol1b}
\resizebox{\textwidth}{!}{%
\begin{tabular}{llrrrr}
\toprule
Progression Stage & Principal Architectural Change & Params & \texttt{val.bin} PPL $\downarrow$ & Ratio vs.\ \gnew{} & Linear Gap Reduced $\uparrow$ \\
\midrule
\texttt{SL-V2} (V2 baseline) & 12L discrete graded events + $\mathrm{ReLU}\text{-}L_1$ + scalar decay & 194.02M & 86.9802 & $1.4689\times$ & 0.00\% (origin) \\
\texttt{V2 + Dense KD} & Adds dense-teacher logit distillation to unchanged V2 & 194.02M & 69.8757 & $1.1800\times$ & 61.61\% \\
\texttt{+ SoftShrink \& Softmax} & Continuous SoftShrink + causal Softmax local attention & 194.84M & 69.7660 & $1.1782\times$ & 62.00\% \\
\texttt{+ Base RG-LRU} & Replaces scalar decay with base Griffin RG-LRU branch & 195.15M & 69.0045 & $1.1653\times$ & 64.74\% \\
\texttt{+ UnitRMSNorm \& 2$\times$Firm} & Introduces \texttt{UnitRMSNorm + $2\times$ FirmShrink} & 195.67M & 65.9727 & $1.1141\times$ & 75.67\% \\
\texttt{+ RoPE, Conv4 \& Gate} & Restores RoPE + QK-RMSNorm + causal Conv4 + output gate & 196.53M & 63.6537 & $1.0749\times$ & 84.02\% \\
\slvthree{} & 17L tied-embedding reallocation + dual-branch RMSNorm & 197.45M & 60.8768 & $1.0280\times$ & 94.02\% \\
\texttt{\gnew{}} (dense reference) & 22L full causal Softmax attention, 0\% sparsity & 194.00M & 59.2164 & $1.0000\times$ & 100.00\% (reference) \\
\bottomrule
\end{tabular}}
\end{table}

\Cref{tab:shootout4b} compares four $\sim$195M models trained on the identical 4.0B-token slice. \slvtwo{} skips 66.96\% of its 12-layer backbone, but its perplexity rises to $51.43$ ($+53.1\%$), procedural reasoning falls to $23.83\%$, and hard repetition reaches $52.50\%$. Skipping $53.08\%$ of backbone weights ($112.14\,$MB/token whole-model INT8 read, $42.0\%$ below \gnew{}), \slvthree{} narrows the cross-entropy difference by $84.57\%$ (BPB within $+2.47\%$) and scores highest among the four models on both 768-item procedural reasoning ($30.34\%$ vs.\ $28.65\%$ for dense \gnew{}; $91.41\%$ on sequence induction) and PIQA ($61.32\%$). Compared with \relulocal{}, which leaves attention inputs dense and uses untied embeddings, \slvthree{} reads less whole-model INT8 weight per token ($112.14$ vs.\ $119.84\,$MB) while gaining $+4.82\,$pp on procedural reasoning ($30.34\%$ vs.\ $25.52\%$) through recurrent state propagation beyond 256 tokens. Padding perturbations alter \slvthree{} logits by at most $5.20\times 10^{-5}$ ($100\%$ Top-1 match), confirming strict causality across \texttt{Conv1d}($k=4$) and Triton \texttt{RG-LRU} scans.

\begin{table}[!htbp]
\centering
\caption{Controlled 4.0B-token comparison of four models sharing the same tokenizer, training slice, random seed, and strict FP32 evaluation suite.}
\label{tab:shootout4b}
\resizebox{\textwidth}{!}{%
\begin{tabular}{lrrrr}
\toprule
Evaluation Metric & \gnew{} (100\% Dense) & \relulocal{} (FFN-Only) & \slvtwo{} (V2 Baseline) & \slvthree{} (4.0B) \\
\midrule
Total / backbone linear parameters & 194.00M / 156.5M & 194.88M / 121.1M & 194.02M / 110.9M & 197.45M / 160.4M \\
Backbone read ratio / weight skip rate & $1.0000\times$ / 0.00\% & $0.6851\times$ / 31.49\% & $0.3304\times$ / 66.96\% & $0.4692\times$ / 53.08\% \\
Active whole-model INT8 read (MB/token) $\downarrow$ & 193.39 & 119.84 & 82.87 & 112.14 ($-42.0\%$ vs.\ GPT-2) \\
Overall \texttt{val.bin} PPL (47.23M tok) $\downarrow$ & 33.5928 & 34.2605 & 51.4302 & 35.8750 ($1.0679\times$; 84.6\% CE gap) \\
11-stratum median / worst PPL ratio vs.\ \gnew{} $\downarrow$ & $1.0000\times / 1.0000\times$ & $1.0247\times / 1.0541\times$ & $1.531\times / 1.892\times$ & $1.0762\times / 1.1176\times$ \\
Natural-text Heldout BPB (172.15M bytes) $\downarrow$ & 1.3453 & 1.3611 & 1.5215 & 1.3785 ($1.0247\times$; 81.1\% gap) \\
\texttt{mc\_procedural} overall \texttt{acc\_norm} (768 items) $\uparrow$ & 28.65\% & 25.52\% & 23.83\% & 30.34\% \\
\hspace{1em}\texttt{sequence} induction subset (128 items) $\uparrow$ & 88.28\% & 89.84\% & 62.50\% & 91.41\% \\
\texttt{mc\_downstream} overall \texttt{acc\_bpb} (12,450 items) $\uparrow$ & 35.42\% & 34.92\% & 32.62\% & 34.31\% (\texttt{acc\_norm} 33.94\%) \\
\hspace{1em}PIQA \texttt{acc\_norm} (1,838 items) $\uparrow$ & 60.83\% & 59.30\% & 57.51\% & 61.32\% \\
\hspace{1em}HellaSwag \texttt{acc\_norm} (10,042 items) $\uparrow$ & 30.04\% & 29.92\% & 27.10\% & 28.90\% \\
\hspace{1em}ARC-Easy \texttt{acc} / \texttt{acc\_norm} (570 items) $\uparrow$ & 45.26\% / 34.39\% & 44.39\% / 35.26\% & 40.00\% / 31.58\% & 42.28\% / 34.56\% \\
\texttt{noloop} no-loop / hard-loop rate (240 items) & 39.17\% / 34.17\% & 31.67\% / 34.58\% & 18.33\% / 52.50\% & 29.58\% / 40.00\% (prompts: 25.0\% = GPT-2) \\
Causal padding perturbation max logit diff $\downarrow$ & -- & -- & -- & $5.20\times 10^{-5}$ (100\% Top-1) \\
\bottomrule
\end{tabular}}
\end{table}

\subsection{50.0B-Token WSD Scaling and Matched Dense Comparison}
\label{subsec:scaling50b}

To evaluate long-horizon convergence under high token-to-parameter ratios ($\sim 253\times$; \citealp{hu2024minicpm,liu2024mobilellm}) in recurrent-attentive hybrids \citep{gu2023mamba,peng2023rwkv,de2024griffin}, we trained \slvthree{} for $50.0\mathrm{B}$ tokens ($43.0\mathrm{B}$ Stage~1 at $L=512$ plus $7.0\mathrm{B}$ Stage~2 at $L=1{,}024$, $190{,}735$ steps, \texttt{skipped\_steps = 0}) at thresholds $(t_1, t_2)=(0.42, 0.75)$, followed by $80\mathrm{M}$-token chat SFT. For direct comparison, we trained a 22-layer dense \gnew{} control on the same $43.0\mathrm{B}+7.0\mathrm{B}$ WSD schedule (\texttt{skipped\_steps = 0}).

\begin{figure}[!htbp]
  \centering
  \includegraphics[width=\textwidth]{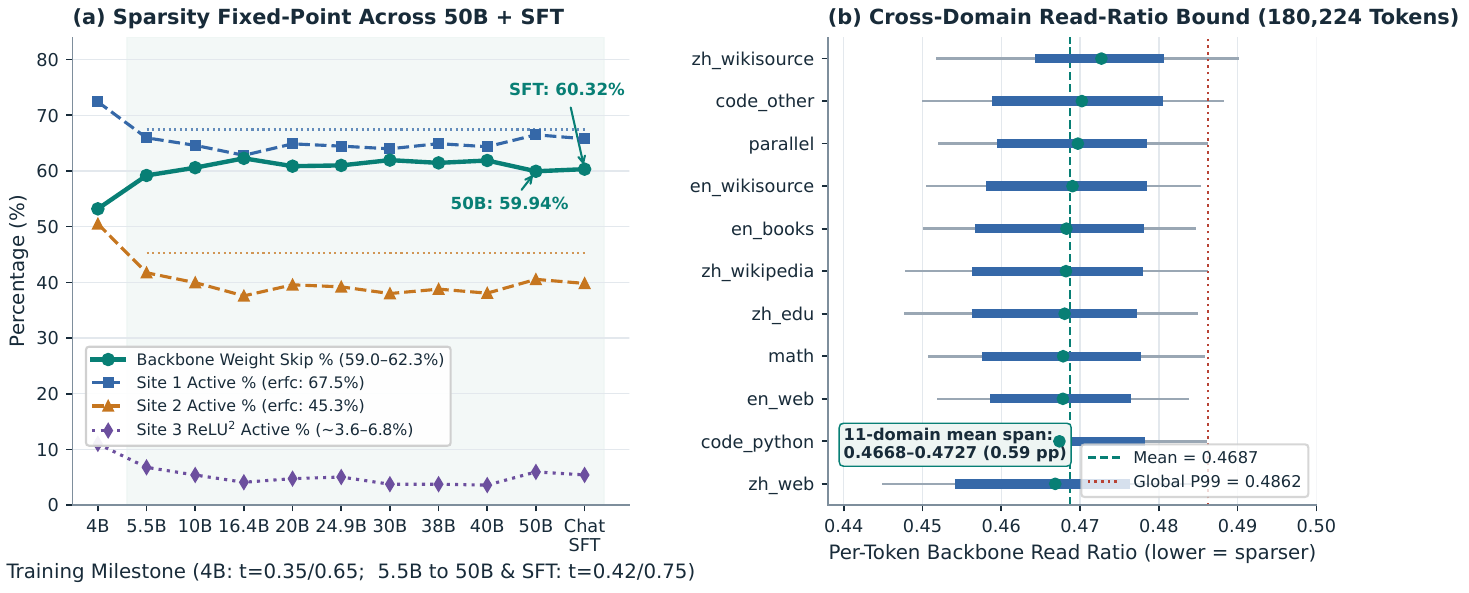}
  \caption{Sparsity fixed-point trajectory and cross-domain read-ratio distribution. (a)~Measured Site~1/2/3 active rates and backbone weight skip rate across 11 checkpoints from 4.0B through 50.0B pre-training and 80M-token chat SFT; dotted lines indicate analytical Gaussian values $\operatorname{erfc}(t/\sqrt{2})$. (b)~Per-token backbone read-ratio quantiles ($P_{01}$--$P_{99}$ whiskers, $P_{10}$--$P_{90}$ bars, mean circles) over 180,224 tokens across 11 domains ($0.59\,$pp cross-domain mean span, global $P_{99}=0.4862$).}
  \label{fig:sparsity}
\end{figure}

\begin{table}[!htbp]
\centering
\caption{Dynamic sparsity trajectory across 50.0B pre-training and 80M chat SFT. Milestones 4.0B--40.0B are measured on a GTX~1060~6GB native \texttt{sm\_61} INT8 engine (INT8 vs.\ FP32 cosine $\ge 0.99998$); 50.0B Final reports the full 47.23M-token \texttt{val.bin} ledger (61.00\% skip and $1.511\times$ backbone speedup on the GTX~1060 sequence); 50B-Chat reports the 39,688-token held-out assistant validation set (60.91\% skip on GTX~1060).}
\label{tab:milestones}
\resizebox{\textwidth}{!}{%
\begin{tabular}{llrrrrrr}
\toprule
Checkpoint Milestone & Schedule Phase \& $(t_1, t_2)$ & Site 1 Active & Site 2 Active & Site 3 ($\mathrm{ReLU}^2$) & Backbone Skip & Active Backbone INT8 & GTX 1060 INT8 E2E (Speedup) \\
\midrule
4.0B (control) & Cosine annealed $(0.35, 0.65)$ & 72.41\% & 50.51\% & 11.00\% & 53.20\% & 75.07\,MB/tok & 414.3\,\tps{} ($1.265\times$) \\
5.5B (gate fork) & Fast-decay fork $(0.42, 0.75)$ & 65.95\% & 41.72\% & 6.78\% & 59.19\% & 65.47\,MB/tok & 435.9\,\tps{} ($1.334\times$) \\
10.0B & Stage-1 plateau $(0.42, 0.75)$ & 64.60\% & 39.95\% & 5.40\% & 60.59\% & 63.23\,MB/tok & 442.1\,\tps{} ($1.458\times$) \\
16.4B & Stage-1 plateau $(0.42, 0.75)$ & 62.81\% & 37.57\% & 4.10\% & 62.27\% & 60.53\,MB/tok & 448.4\,\tps{} ($1.439\times$) \\
20.0B & Stage-1 plateau $(0.42, 0.75)$ & 64.87\% & 39.56\% & 4.75\% & 60.86\% & 62.79\,MB/tok & 425.5\,\tps{} ($1.352\times$) \\
24.9B & Stage-1 plateau $(0.42, 0.75)$ & 64.46\% & 39.19\% & 5.04\% & 61.00\% & 62.57\,MB/tok & 422.6\,\tps{} ($1.378\times$) \\
30.0B & Stage-1 plateau $(0.42, 0.75)$ & 63.98\% & 37.99\% & 3.75\% & 61.95\% & 61.04\,MB/tok & 428.0\,\tps{} ($1.361\times$) \\
38.0B & Stage-1 plateau $(0.42, 0.75)$ & 64.91\% & 38.78\% & 3.75\% & 61.45\% & 61.85\,MB/tok & 420.8\,\tps{} ($1.454\times$) \\
40.0B & Stage-1 plateau $(0.42, 0.75)$ & 64.35\% & 38.06\% & 3.59\% & 61.88\% & 61.16\,MB/tok & 420.3\,\tps{} ($1.480\times$) \\
50.0B Final & Stage-2 annealed $(0.42, 0.75)$ & 66.24\% & 40.19\% & 5.82\% & 59.94\% & 64.26\,MB/tok & 419.7\,\tps{} ($1.364\times$) (FP4: 494.7) \\
50B-Chat SFT & 80M chat SFT $(0.42, 0.75)$ & 65.78\% & 39.81\% & 5.42\% & 60.32\% & 63.65\,MB/tok & 423.3\,\tps{} ($1.360\times$) (FP4: 493.5) \\
\bottomrule
\end{tabular}}
\end{table}

\Cref{fig:sparsity}a and \Cref{tab:milestones} show that once thresholds $(0.42, 0.75)$ are reached, backbone weight skipping remains between $59.04\%$ and $62.27\%$ from 5.5B through 50.0B tokens ($59.94\%$ at 50.0B), with neither gradual densification nor dead-channel collapse. Subsequent full-parameter SFT on conversational data leaves the skip rate at $60.32\%$.

\begin{table}[!htbp]
\centering
\caption{Scaling trajectory of \slvthree{} from 4.0B to 50.0B tokens compared against a matched-recipe 50.0B dense \gnew{} control. Values marked $^*$ include \texttt{zh\_wikisource} (0\% weight in Stage-2 annealing), where distribution shift affects both models and produces a larger rise in dense \gnew{} ($298.25$ vs.\ $262.32$).}
\label{tab:scaling50b}
\resizebox{\textwidth}{!}{%
\begin{tabular}{lrrrr}
\toprule
Evaluation Task \& Metric & \slvthree{} (4.0B) & \slvthree{} (5.5B Gate) & \slvthree{} (50.0B Final) & Dense \gnew{} (50.0B) \\
\midrule
Backbone weight skip rate $\uparrow$ (active backbone INT8) & 53.08\% (75.3\,MB) & 59.04\% (65.7\,MB) & 59.94\% (64.26\,MB) & 0.00\% (156.52\,MB) \\
Modern domain PPL $\downarrow$ (same-doc BPB $\downarrow$) & & & & \\
\hspace{1em}\texttt{code\_python} (Python code) & 7.32 & 6.91 & 5.18 (0.6469) & 5.13 (0.6267) \\
\hspace{1em}\texttt{math} (mathematical text) & 12.33 & 11.70 & 8.98 (0.9290) & 8.99 (0.9171) \\
\hspace{1em}\texttt{zh\_web} (modern Chinese web) & 49.71 & 45.99 & 40.72 (1.2143) & 43.17 (1.2280) \\
\hspace{1em}\texttt{zh\_edu} (Chinese educational text) & 52.26 & 48.18 & 46.14 (1.1187) & 49.03 (1.1301) \\
\hspace{1em}\texttt{en\_web} (modern English web) & 16.92 & 15.86 & 15.21 (0.7933) & 15.40 (0.7918) \\
\hspace{1em}\texttt{en\_wikisource} (English literature) & 28.02 & 26.57 & 25.47 (1.2271) & 26.22 (1.2319) \\
\hspace{1em}\texttt{zh\_wikisource} (classical Chinese, 0\% in Stage 2) & 191.04 & 174.72 & 262.32 (shift) & 298.25 (shift) \\
Overall 11-stratum \texttt{val.bin} PPL / Heldout BPB $\downarrow$ & 35.88 / 1.3785 & 33.62 / 1.3527 & 35.53$^*$ / 1.3612$^*$ & 37.82$^*$ / 1.3763$^*$ \\
\texttt{mc\_downstream} (12,450 items) & & & & \\
\hspace{1em}Overall \texttt{acc} / \texttt{acc\_norm} / \texttt{acc\_bpb} $\uparrow$ & 33.67 / 33.94 / 34.31\% & 33.88 / 34.56 / 34.92\% & 36.31 / 38.14 / 39.25\% & 36.40 / 37.95 / 38.88\% \\
\hspace{1em}PIQA \texttt{acc\_norm} / \texttt{acc\_bpb} $\uparrow$ & 61.32\% / 59.25\% & 60.83\% / 58.98\% & 62.89\% / 63.28\% & 64.09\% / 62.95\% \\
\hspace{1em}HellaSwag \texttt{acc\_norm} / \texttt{acc\_bpb} $\uparrow$ & 28.90\% / 29.76\% & 29.76\% / 30.54\% & 33.63\% / 34.75\% & 33.13\% / 34.36\% \\
\hspace{1em}ARC-Easy \texttt{acc} / \texttt{acc\_norm} / \texttt{acc\_bpb} $\uparrow$ & 42.28 / 34.56 / 34.04\% & 42.81 / 34.39 / 34.39\% & 50.35 / 37.89 / 41.05\% & 50.88 / 38.60 / 40.88\% \\
\texttt{mc\_procedural} (768 items) overall \texttt{acc\_norm} $\uparrow$ & 30.34\% & 39.32\% & 35.81\% & 32.55\% \\
\hspace{1em}\texttt{sequence} (128) / \texttt{python\_expression} (128) $\uparrow$ & 91.41\% / 4.69\% & 94.53\% / 2.34\% & 98.44\% / 7.03\% & 96.09\% / 7.81\% \\
\texttt{noloop} repetition diagnostics (240 total / 40 prompts) & & & & \\
\hspace{1em}Overall no-loop $\uparrow$ / hard-loop $\downarrow$ & 29.58\% / 40.00\% & 30.42\% / 42.08\% & 47.08\% / 24.58\% & 47.92\% / 24.17\% \\
\hspace{1em}Open-prompt (40) no-loop $\uparrow$ / hard-loop $\downarrow$ & 25.00\% / 50.00\% & 25.00\% / 52.50\% & 57.50\% / 17.50\% & 55.00\% / 27.50\% \\
Internal probes (\texttt{probe}) & & & & \\
\hspace{1em}Padding perturbation max logit diff $\downarrow$ & $5.20\times 10^{-5}$ & $3.43\times 10^{-5}$ & $4.39\times 10^{-5}$ & $2.69\times 10^{-4}$ \\
\hspace{1em}Simulated \texttt{INT8+Q7.8} Top-1 $\uparrow$ / $\Delta\mathrm{CE}$ $\downarrow$ & 98.28\% / $+0.00042$ & 97.61\% / $+0.00051$ & 96.29\% / $+0.00064$ & 94.97\% / $+0.00197$ \\
\hspace{1em}Max pre-norm (\texttt{ln1}) activation kurtosis $\downarrow$ & 6.27 & 8.94 & 17.21 & 436.43 ($25.4\times$) \\
\hspace{1em}Recurrent RMS share / gated branch cosine & 45.41\% / $-0.8019$ & 45.18\% / $-0.6236$ & 49.07\% / $-0.3778$ & -- \\
\hspace{1em}Input variance retained (Site 1 / Site 2) & 95.69\% / 79.50\% & 92.06\% / 71.65\% & 92.61\% / 74.34\% & -- \\
\bottomrule
\end{tabular}}
\end{table}

In \Cref{tab:scaling50b}, \slvthree{} trailed dense \gnew{} by $+6.79\%$ PPL at $4.0\mathrm{B}$ tokens, whereas training both architectures to $50.0\mathrm{B}$ tokens reverses their ordering. Skipping $59.94\%$ of backbone linear weights ($64.26\,$MB vs.\ $156.52\,$MB active INT8 read, $-58.9\%$), \slvthree{} achieves lower 11-stratum \texttt{val.bin} PPL ($35.53$ vs.\ $37.82$, $-6.05\%$) and natural-text BPB ($1.3612$ vs.\ $1.3763$), higher 12,450-item downstream \texttt{acc\_bpb} ($39.25\%$ vs.\ $38.88\%$, leading on PIQA, HellaSwag, and ARC-Easy individually) and \texttt{acc\_norm} ($38.14\%$ vs.\ $37.95\%$), higher 768-item procedural accuracy ($35.81\%$ vs.\ $32.55\%$, $+3.26\,$pp; sequence induction $98.44\%$, $126/128$), and lower open-prompt hard-loop rate ($17.50\%$ vs.\ $27.50\%$). This crossover is consistent with improved optimization conditioning from \texttt{RoPE + QK-RMSNorm + UnitRMSNorm} under $250\times$ overtraining relative to learned absolute position embeddings and unconstrained LayerNorm.

\begin{table}[!htbp]
\centering
\caption{Comparison of \slvthree{} (50.0B) with public sub-200M dense models under identical FP32 evaluation (\texttt{context=512, stride=256}, 1,457 stratified documents / $5.89\,$MB UTF-8). Pure non-Chinese \texttt{EN+Code+Math} BPB is separated from bilingual 11-stratum and 7-modern-stratum BPB.}
\label{tab:oss}
\resizebox{\textwidth}{!}{%
\begin{tabular}{llrrrrrrr}
\toprule
Model (Strict FP32) & Params / Tokens & Active BB $\downarrow$ & 12.4K \texttt{norm/bpb} $\uparrow$ & PIQA / Hella / ARC-E \texttt{bpb} $\uparrow$ & Proc $\uparrow$ & \texttt{EN+Code+Math} BPB $\downarrow$ & All-11 / Mod-7 BPB $\downarrow$ \\
\midrule
\texttt{GPT-2 124M} \citep{radford2019gpt2} & 124.4M / $\sim$10B & $\sim$85.0\,MB & 36.01 / 36.19\% & 62.51 / 31.32 / 37.19\% & 28.91\% & 1.2795 (\texttt{en} 0.8929) & 1.8411 / 1.6975 \\
\texttt{Pythia-160M} \citep{biderman2023pythia} & 162.3M / 300B ($6\times$) & $\sim$85.0\,MB & 35.94 / 35.99\% & 61.75 / 31.37 / 34.39\% & 22.53\% & 0.9663 (\texttt{en} 0.8785) & 1.4030 / 1.2141 \\
\slvthree{} (50.0B) & 197.5M / 50B & 64.26\,MB & 38.14 / 39.25\% & 63.28 / 34.75 / 41.05\% & 35.81\% & 0.9632 (\texttt{en} 0.8262) & 1.0956 / 0.9615 \\
\texttt{SmolLM2-135M} \citep{allal2025smollm2} & 134.5M / 2,000B ($40\times$) & $\sim$106.2\,MB & 47.37 / 47.96\% & 68.77 / 43.74 / 55.26\% & 36.72\% & 0.8477 (\texttt{en} 0.7413) & 1.2102 / 1.0396 \\
\bottomrule
\end{tabular}}
\end{table}

\Cref{tab:oss} places \slvthree{} (50.0B) alongside public sub-200M dense models. Reading $64.26\,$MB of active backbone weights per token and trained on $6\times$ fewer tokens, \slvthree{} improves over English-trained \texttt{Pythia-160M-deduped} (300B) by $+3.26\,$pp on 12,450 English downstream items ($39.25\%$ vs.\ $35.99\%$), by $+13.28\,$pp on procedural reasoning ($35.81\%$ vs.\ $22.53\%$), and on non-Chinese \texttt{EN+Code+Math} BPB ($0.9632$ vs.\ $0.9663$). Compared with 30-layer \texttt{SmolLM2-135M} trained on $2{,}000\mathrm{B}$ ($40\times$) English-centric tokens, the expected data-volume difference appears on English commonsense ($39.25\%$ vs.\ $47.96\%$), while 50B-trained \slvthree{} comes within $0.91\,$pp on procedural reasoning ($35.81\%$ vs.\ $36.72\%$; English logic $39.06\%$ vs.\ $27.34\%$) and records lower bilingual 11-domain BPB ($1.0956$ vs.\ $1.2102$) at $39.5\%$ lower active backbone read. After 80M-token chat SFT, held-out assistant PPL is $6.114$ ($6.383$ in zero-calibration \texttt{FP4-E2M1}, $60.32\%$ skip) and clean EOS termination increases from $12.5\%$ ($1/8$) to $55.0\%$ ($11/20$, greedy) and $70.0\%$ ($14/20$, $T=0.4$), while multi-step word problems and uncommon factual recall remain bounded by 197M parameter capacity.

\subsection{Cross-Domain Sparsity Stability and Zero-Calibration Low-Bit Quantization}
\label{subsec:quant}

Sampled over $180{,}224$ tokens across all 11 strata on the 4.0B checkpoint (\Cref{fig:sparsity}b), per-token backbone read ratio averages $0.4687 \pm 0.0091$ ($P_{10}=0.4575$, $P_{50}=0.4692$, $P_{90}=0.4784$, $P_{99}=0.4862$), with domain means confined to $[0.4668, 0.4727]$ ($0.59\,$pp range, SD $0.0016$). Latency variation across input text genres is therefore tightly bounded. Applying zero-calibration per-channel \texttt{INT8} weights with \texttt{Q7.8} fixed-point activations over all $47{,}228{,}904$ tokens of \texttt{val.bin} changes PPL from $35.8750$ to $35.8902$ ($+0.042\%$, $\Delta\mathrm{CE}=+0.00042\,$nats, $98.28\%$ Top-1 agreement) and leaves 12,450-item downstream \texttt{acc\_bpb} at $34.32\%$ ($0.000\,$pp loss).

\begin{figure}[!htbp]
  \centering
  \includegraphics[width=\textwidth]{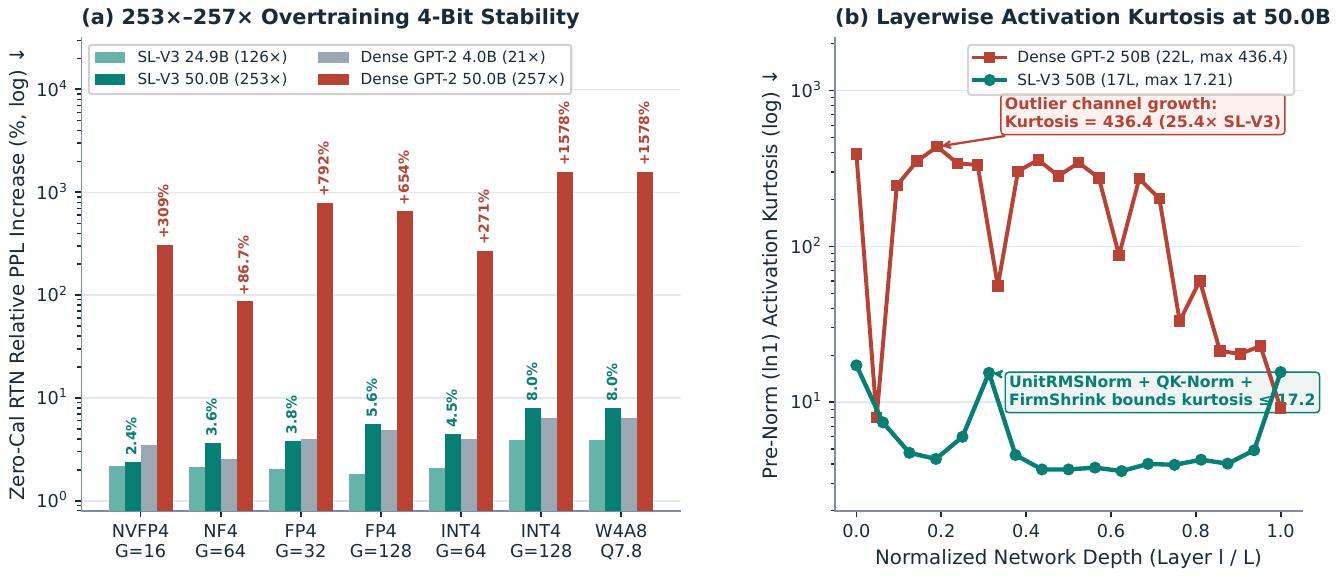}
  \caption{Zero-calibration 4-bit RTN quantization across overtraining scales and layerwise pre-norm kurtosis. (a)~Relative perplexity increase (log scale) across seven 4-bit RTN formats on 16 multi-domain windows (4,096 tokens): dense \gnew{} rises from $+2.5\%$--$+6.4\%$ at 4.0B ($21\times$) to $+86.7\%$--$+1{,}578.4\%$ at 50.0B ($257\times$), whereas \slvthree{} at 50.0B ($253\times$) holds \texttt{NVFP4} at $+2.38\%$ and \texttt{INT4-G64} at $+4.47\%$. (b)~Layerwise pre-norm (\texttt{ln1}) activation kurtosis at 50.0B ($17.21$ max in \slvthree{} vs.\ $436.43$ in dense \gnew{}).}
  \label{fig:quant}
\end{figure}

\begin{table}[!htbp]
\centering
\caption{Zero-calibration round-to-nearest (RTN) 8-bit and 4-bit quantization across overtraining ratios (16 multi-domain windows, 4,096 tokens; no GPTQ, AWQ, or calibration data). Tied embeddings remain INT8 except in the bottom full-4-bit row. $^*$Includes \texttt{zh\_wikisource} window.}
\label{tab:quant4bit}
\resizebox{\textwidth}{!}{%
\begin{tabular}{lrrrrrrr}
\toprule
Zero-Cal RTN Format (INT8 head unless noted) & Footprint (V3 / GPT-2) & V3 5.5B ($28\times$) & V3 24.9B ($126\times$) & V3 50.0B ($253\times$) & GPT-2 4B ($21\times$) & GPT-2 50B ($257\times$) & V3 50B Skip \\
\midrule
\texttt{FP32} baseline & 789.2 / 773.6\,MB & 37.07 ($+0.00\%$) & 36.46 ($+0.00\%$) & 39.58$^*$ ($+0.00\%$) & 37.93 ($+0.00\%$) & 42.28$^*$ ($+0.00\%$) & 59.85\% \\
\texttt{INT8 per-channel} & 197.8 / 193.8\,MB & $+0.02\%$ (98.1\%) & $+0.03\%$ (96.9\%) & $+0.08\%$ (97.1\%) & $+0.09\%$ (97.9\%) & $+0.11\%$ (95.8\%) & 59.85\% \\
\texttt{NVFP4} ($G=16$, FP8 scale) & 127.2 / 121.8\,MB & $+2.52\%$ (90.2\%) & $+2.17\%$ (89.1\%) & $+2.38\%$ (85.1\%) & $+3.50\%$ (88.3\%) & $+308.63\%$ (36.6\%) & 59.82\% \\
\texttt{NF4} ($G=64$; \citealp{dettmers2023qlora}) & 122.2 / 118.5\,MB & $+2.08\%$ (90.5\%) & $+2.14\%$ (89.8\%) & $+3.65\%$ (85.5\%) & $+2.53\%$ (88.2\%) & $+86.74\%$ (52.1\%) & 59.82\% \\
\texttt{FP4-E2M1} ($G=32$, FP16 scale) & 127.2 / 121.8\,MB & $+2.52\%$ (89.8\%) & $+2.04\%$ (88.6\%) & $+3.83\%$ (84.6\%) & $+4.01\%$ (88.0\%) & $+791.77\%$ (26.3\%) & 59.84\% \\
\texttt{FP4-E2M1} ($G=128$, FP16 scale) & 119.7 / 116.9\,MB & $+2.50\%$ (88.5\%) & $+1.82\%$ (87.0\%) & $+5.62\%$ (83.4\%) & $+4.92\%$ (86.5\%) & $+654.18\%$ (27.3\%) & 59.85\% \\
\texttt{MXFP4} ($G=32$, E8M0 + Q7.8; \citealp{rouhani2023microscaling}) & 122.2 / 118.5\,MB & $+3.55\%$ (87.2\%) & $+4.35\%$ (84.8\%) & $+5.65\%$ (81.1\%) & $+5.63\%$ (83.5\%) & $+2{,}762.95\%$ (13.2\%) & 60.13\% \\
\texttt{INT4-G64} asymmetric (\texttt{Q4\_1}) & 127.2 / 121.8\,MB & $+2.47\%$ (89.9\%) & $+2.08\%$ (88.2\%) & $+4.47\%$ (84.1\%) & $+3.97\%$ (86.0\%) & $+270.58\%$ (38.9\%) & 59.82\% \\
\texttt{INT4-G64} symmetric & 122.2 / 118.5\,MB & $+2.72\%$ (88.4\%) & $+3.30\%$ (85.8\%) & $+5.89\%$ (81.5\%) & $+4.65\%$ (84.9\%) & $+474.38\%$ (30.5\%) & 59.91\% \\
\texttt{INT4-G128} symmetric (\texttt{Q4\_0}) & 119.7 / 116.9\,MB & $+3.26\%$ (86.7\%) & $+3.94\%$ (85.0\%) & $+8.04\%$ (79.4\%) & $+6.35\%$ (83.0\%) & $+1{,}578.44\%$ (18.7\%) & 59.91\% \\
\texttt{W4A8} (\texttt{INT4-G128 + Q7.8} act) & 119.7 / 116.9\,MB & $+3.26\%$ (86.7\%) & $+3.90\%$ (85.0\%) & $+7.99\%$ (79.3\%) & $+6.36\%$ (83.2\%) & $+1{,}577.51\%$ (18.8\%) & 60.08\% \\
\texttt{INT4 per-channel} (no grouping) & 117.5 / 115.5\,MB & $+6.05\%$ & $+8.10\%$ & $+12.38\%$ & $+10.05\%$ & $+1{,}998.65\%$ & 59.83\% \\
\texttt{INT4-G128} whole-model (incl.\ 4-bit vocab) & 101.8 / 98.9\,MB & $+15.53\%$ & $+18.18\%$ & $+23.25\%$ & $+15.66\%$ & $+1{,}745.31\%$ & 59.88\% \\
\bottomrule
\end{tabular}}
\end{table}

Precision scaling laws \citep{kumar2024precision} indicate that post-training low-bit quantization degrades rapidly once dense Transformers train past $\sim 100\times$ tokens per parameter. \Cref{fig:quant} and \Cref{tab:quant4bit} observe this behavior in dense \gnew{} and isolate why \slvthree{} avoids it. Between $4\mathrm{B}$ ($21\times$) and $50\mathrm{B}$ ($257\times$), unconstrained LayerNorm and linear biases in dense \gnew{} produce high-kurtosis outlier channels (max \texttt{ln1} kurtosis $436.43$; \texttt{c\_attn.bias} peak $5.07 \to 21.15$), causing large perplexity rises across all 4-bit RTN formats (\texttt{NVFP4} $+308.63\%$, \texttt{INT4-G128} $+1{,}578.44\%$). Trained on the identical $50\mathrm{B}$ ($253\times$) schedule, \slvthree{}'s bias-free projections, \texttt{UnitRMSNorm}, \texttt{QK-RMSNorm}, and \texttt{FirmShrink} limit max \texttt{ln1} kurtosis to $17.21$, keeping zero-calibration \texttt{NVFP4} at $+2.38\%$ and \texttt{INT4-G64} at $+4.47\%$ while preserving $59.82\%$--$60.13\%$ dynamic skipping ($\sim 32.3\,$MB/token active backbone read). Keeping the shared embedding table in INT8 avoids the $+23.25\%$ penalty of 4-bit vocabulary quantization.

\subsection{Final-Topology Leave-One-Out Ablations, Shrinkage Operators, and Seed Variance}
\label{subsec:ablation}

Because \Cref{tab:evol1b} accumulated modifications sequentially, we ran eight additional 1.0B-token experiments directly on the final 17-layer \slvthree{} topology (nine 1.0B models total including \texttt{seed=42}, $9.0\mathrm{B}$ training tokens under the \Cref{tab:evol1b} setup) to evaluate seed variance, parameter-matched recurrence removal, spherical gain normalization, and alternative shrinkage functions (\Cref{fig:evol}b, \Cref{tab:ablation}). Across \texttt{seed=42, 43, 44}, held-out \texttt{val.bin} PPL is $61.191 \pm 0.522$ ($\mathrm{CV}=0.85\%$), 12,450-item downstream \texttt{acc\_bpb} is $32.44\% \pm 0.35\%$, and backbone skipping is $58.96\% \pm 0.30\%$, confirming that \Cref{eq:erfc_fixed_point} depends on $(t_1,t_2)$ rather than random initialization.

Dropping the recurrent branch at 17 layers raises PPL to $63.33$ ($>4\sigma$ above the three-seed mean), and reinvesting the saved parameters into two extra attention+FFN blocks (\texttt{19L}, $201.27\mathrm{M}$ parameters, $+3.82\mathrm{M}$ larger than 17L \slvthree{}) still yields $62.38$ PPL ($+2.27\sigma$ worse, with deep \texttt{ln2} kurtosis reaching $332.54$), ruling out parameter count alone. Replacing \texttt{UnitRMSNorm} with unconstrained \texttt{RMSNorm} lets the optimizer raise $\max\mathrm{rms}(\gamma)$ to $1.201$ (\texttt{ln1}) and $1.514$ (\texttt{ln2}, $+51.4\%$) within 1.0B tokens, reducing backbone skipping by $3.03\,$pp ($58.96\% \to 55.93\%$). Comparing shrinkage operators, setting $t_1=t_2=0$ (\texttt{w/o FirmShrink}) cuts backbone skipping nearly in half ($30.63\%$, $-28.33\,$pp), while \texttt{SoftShrink} loses $3.51\,$pp of skipping ($55.45\%$) and lowers \texttt{INT8+Q7.8} agreement to $91.50\%$. Discontinuous \texttt{HardShrink+STE} reaches lower ideal FP32 PPL at 1.0B ($57.49$), yet its $\pm t$ jump at $|x|=t$ degrades under fixed-point and 4-bit quantization: simulated \texttt{INT8+Q7.8} Top-1 agreement drops to $87.30\%$ ($\Delta\mathrm{CE}=+0.02540$, $5.4\times$ the drift of FirmShrink's $94.71\% \pm 2.10\%$) and zero-calibration \texttt{NVFP4}/\texttt{W4A8} errors rise to $+2.30\% / +4.52\%$.

\begin{table}[!htbp]
\centering
\caption{Single-factor leave-one-out ablations, shrinkage comparison, and $N=3$ seed statistics on the 17-layer \slvthree{} topology (1.0B tokens, strict FP32; all 8 new runs verify causal padding logit diff $\le 6.20\times 10^{-5}$, 100\% Top-1). $^*$Computed over \texttt{seed=43, 44}.}
\label{tab:ablation}
\resizebox{\textwidth}{!}{%
\begin{tabular}{lrrrrrrrrr}
\toprule
Configuration (Single-Factor Change on 17L \slvthree{}) & Seed & Params & \texttt{val.bin} PPL $\downarrow$ (CE) & BB Skip $\uparrow$ (S1 / S2 / S3 Active) & $\max\mathrm{rms}(\gamma)$ & Downstream \texttt{bpb} & Procedural & \texttt{INT8+Q7.8} Top-1 / $\Delta$CE & \texttt{NVFP4 / W4A8} \\
\midrule
\slvthree{} (anchor) & 42 & 197.45M & 60.8768 (4.1089) & 58.62\% (67.4 / 42.7 / 6.4\%) & 1.000 / 1.000 & -- & -- & 92.43\% / $+0.01019$ & -- \\
\slvthree{} (rep \#2) & 43 & 197.45M & 60.9026 (4.1093) & 59.10\% (66.8 / 41.9 / 6.3\%) & 1.000 / 1.000 & 32.69\% & 38.41\% & 96.58\% / $+0.00010$ & $+1.05 / +1.47\%$ \\
\slvthree{} (rep \#3) & 44 & 197.45M & 61.7938 (4.1238) & 59.16\% (66.7 / 41.7 / 6.3\%) & 1.000 / 1.000 & 32.19\% & 22.66\% & 95.12\% / $+0.00391$ & $+1.76 / +3.63\%$ \\
\slvthree{} ($N=3$ mean $\pm$ SD) & 42--44 & 197.45M & 61.191 $\pm$ 0.522 & 58.96\% $\pm$ 0.30\% & 1.000 / 1.000 & 32.44 $\pm$ 0.35\%$^*$ & 30.53 $\pm$ 11.1\%$^*$ & 94.71\% $\pm$ 2.10\% / $+0.00473$ & $+1.41 / +2.55\%^*$ \\
\midrule
\texttt{w/o RG-LRU} (17L same-depth) & 42 & 183.97M & 63.3275 ($+2.45$) & 60.78\% (68.4 / 44.0 / 6.6\%) & 1.000 / 1.000 & 32.71\% & 31.38\% & 95.12\% / $+0.00397$ & $+1.65 / +3.21\%$ \\
\texttt{w/o RG-LRU} (19L over-param $+3.8\mathrm{M}$) & 42 & 201.27M & 62.3773 ($+1.50$) & 61.70\% (67.3 / 42.5 / 6.2\%) & 1.000 / 1.000 & 32.42\% & 23.44\% & 94.24\% / $+0.00617$ & $+1.51 / +2.61\%$ \\
\texttt{w/o UnitRMSNorm} (unconstrained $\gamma$) & 42 & 197.45M & 60.2440 (4.0984) & 55.93\% ($-3.03\,$pp) & 1.201 / 1.514 & 32.52\% & 26.30\% & 92.68\% / $+0.00556$ & $+0.75 / +2.30\%$ \\
\texttt{w/o FirmShrink} ($t_1=t_2=0$, Site 3 only) & 42 & 197.45M & 55.8335 (4.0224) & 30.63\% ($-28.33\,$pp) & 1.000 / 1.000 & 32.86\% & 23.44\% & 94.14\% / $+0.00474$ & $+1.33 / +2.11\%$ \\
\texttt{SoftShrink} (biased threshold $0.35/0.65$) & 42 & 197.45M & 60.0547 (4.0953) & 55.45\% ($-3.51\,$pp) & 1.000 / 1.000 & 32.40\% & 26.82\% & 91.50\% / $+0.01467$ & $+1.63 / +2.29\%$ \\
\texttt{HardShrink + STE} (discontinuous $0.35/0.65$) & 42 & 197.45M & 57.4861 (4.0515) & 57.97\% (68.4 / 44.1 / 6.2\%) & 1.000 / 1.000 & 32.52\% & 29.17\% & 87.30\% / $+0.02540$ & $+2.30 / +4.52\%$ \\
\bottomrule
\end{tabular}}
\end{table}

\section{Cross-Tier Single-Step Commodity Hardware Execution}
\label{sec:roofline}

We benchmark single-step row-sparse \slvthree{} across three commodity hardware tiers spanning a $126\times$--$132\times$ physical DRAM-bandwidth range ($13.6$--$14.2 \to 114$--$137 \to 1{,}792\,$GB/s), verifying numerical agreement against FP32 and dense integer or floating-point references on every device. Throughout this work, dense-equivalent effective bandwidth denotes full dense linear weight bytes divided by measured sparse execution time; values exceeding a device's physical STREAM or D2D read ceiling confirm that omitted zero rows reduce off-chip byte transfers below the dense footprint.

\subsection{ARM64 CPU: ROCK 5T (13.6--14.2\texorpdfstring{\,}{ }GB/s LPDDR5)}
\label{subsec:rock5t}

On a ROCK~5T (RK3588, 15\,GiB LPDDR5, \texttt{g++ 12.2.0}), we compare our 1,024-B tiled sparse \texttt{SDOT} engine pinned to Cortex-A76 cores against a pre-packed zero-transpose dense \texttt{SDOT} baseline over interleaved 64-token code generation (\Cref{tab:rock5t}). On the 50.0B checkpoint ($62.15\%$ measured skip), four Cortex-A76 cores reach $65.49\,$\tps{} ($15.27\,$ms/token, $1.311\times$ end-to-end and $1.532\times$ backbone speedup). This corresponds to $17.99\,$GB/s dense-equivalent backbone bandwidth ($+32.2\%$ above the measured $13.61\,$GB/s LPDDR5 STREAM read ceiling), with a $6.28\times$ Site~3 speedup and $0.00$ bit-exact error against dense \texttt{SDOT} ($0.999950$ cosine vs.\ FP32). Raising skip rate from $54.74\%$ (4.0B) to $62.15\%$ (50.0B) also turns single-core (\texttt{1T}) execution from $0.967\times$ into a $1.063\times$ speedup ($40.91\,$\tps{}).

\begin{table}[!htbp]
\centering
\caption{Measured ARM64 \texttt{SDOT} end-to-end decode performance on ROCK~5T (RK3588, 17 layers + 48K tied head, 199.07\,MB INT8). Sequence active rates: 4.0B = $71.80 / 49.78 / 7.59\%$ ($54.74\%$ skip); 50.0B = $64.47 / 38.07 / 2.68\%$ ($62.15\%$ skip).}
\label{tab:rock5t}
\resizebox{\textwidth}{!}{%
\begin{tabular}{lrrrrrrrr}
\toprule
Checkpoint \& Cortex-A76 Threads & STREAM Read & Max Err / FP32 Cos & Dense \texttt{SDOT} E2E & Sparse \texttt{SDOT} E2E & E2E Speedup & Backbone Speedup & Dense-Eq.\ BW & Site 3 Speedup \\
\midrule
50.0B Final \texttt{4T} ($4\times$ A76) & 13.61\,GB/s & $0.00 / 0.999950$ & 20.02\,ms (49.95\,\tps{}) & 15.27\,ms (65.49\,\tps{}) & $1.311\times$ & $1.532\times$ ($13.66\to 8.92\,$ms) & 17.99\,GB/s ($+32.2\%$) & $6.28\times$ ($4.90\to 0.78\,$ms) \\
50.0B Final \texttt{2T} ($2\times$ A76) & 12.46\,GB/s & $0.00 / 0.999950$ & 20.65\,ms (48.42\,\tps{}) & 17.13\,ms (58.38\,\tps{}) & $1.206\times$ & $1.345\times$ ($13.92\to 10.35\,$ms) & 15.50\,GB/s ($+24.4\%$) & $5.53\times$ ($4.98\to 0.90\,$ms) \\
50.0B Final \texttt{1T} ($1\times$ A76) & 10.28\,GB/s & $0.00 / 0.999950$ & 26.00\,ms (38.47\,\tps{}) & 24.45\,ms (40.91\,\tps{}) & $1.063\times$ & $1.107\times$ ($17.59\to 15.89\,$ms) & 10.10\,GB/s & $4.61\times$ ($6.18\to 1.34\,$ms) \\
4.0B Control \texttt{4T} ($4\times$ A76) & 14.20\,GB/s & $0.00 / 0.999929$ & 20.68\,ms (48.37\,\tps{}) & 17.51\,ms (57.12\,\tps{}) & $1.181\times$ & $1.302\times$ ($14.19\to 10.90\,$ms) & 14.71\,GB/s ($+3.6\%$) & $3.34\times$ ($5.04\to 1.51\,$ms) \\
4.0B Control \texttt{2T} ($2\times$ A76) & 12.53\,GB/s & $0.00 / 0.999929$ & 21.00\,ms (47.63\,\tps{}) & 19.05\,ms (52.48\,\tps{}) & $1.102\times$ & $1.165\times$ ($14.15\to 12.14\,$ms) & 13.22\,GB/s ($+5.5\%$) & $3.01\times$ ($5.05\to 1.68\,$ms) \\
4.0B Control \texttt{1T} ($1\times$ A76) & 10.19\,GB/s & $0.00 / 0.999929$ & 27.16\,ms (36.81\,\tps{}) & 28.10\,ms (35.59\,\tps{}) & $0.967\times$ & $0.952\times$ & 8.24\,GB/s & $2.24\times$ ($6.42\to 2.86\,$ms) \\
\bottomrule
\end{tabular}}
\end{table}

\subsection{Consumer Desktop GPU (GTX 1060 6GB) and Flagship GPU (RTX 5090)}
\label{subsec:gtx1060_rtx5090}

\begin{figure}[!htbp]
  \centering
  \includegraphics[width=\textwidth]{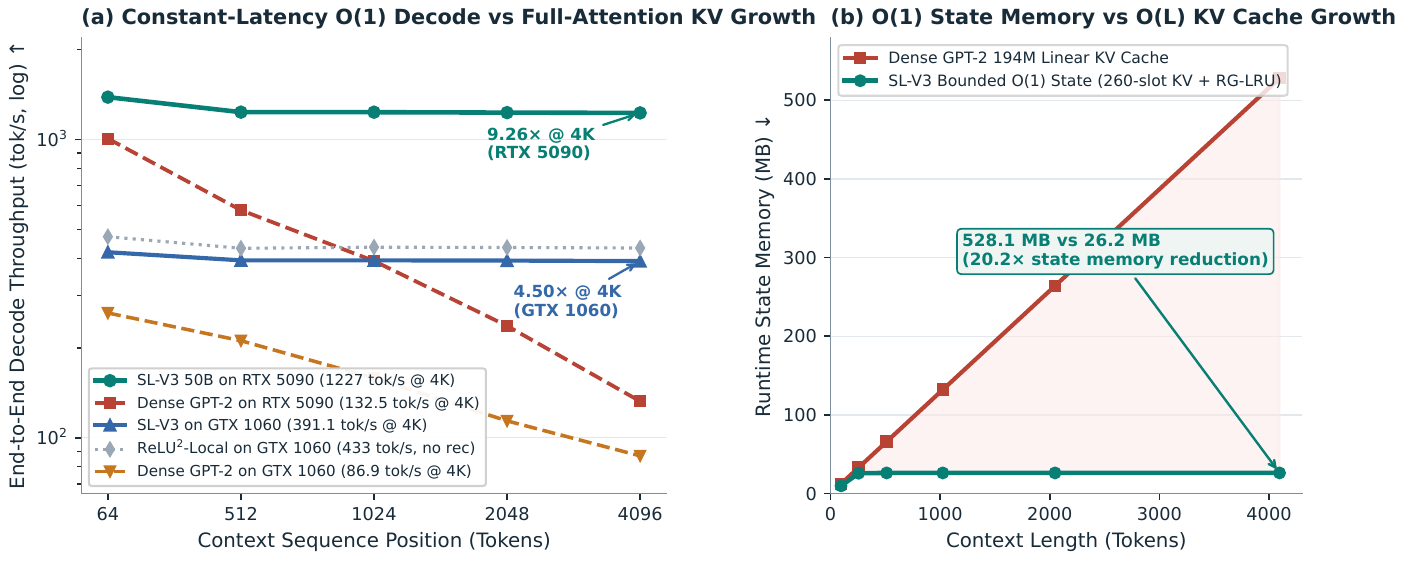}
  \caption{Long-context decode throughput and runtime state memory up to 4,096 tokens. (a)~End-to-end INT8 decode throughput from position $64$ to $4{,}096$ on GTX~1060~6GB and RTX~5090 (17-layer fused \texttt{Split-K} C++/CUDA Graph), reaching $4.50\times$ (GTX~1060) and $9.26\times$ (RTX~5090) over full-attention \gnew{} at 4,096 tokens. (b)~Runtime state memory growth, showing $20.2\times$ lower state footprint at 4,096 tokens ($26.2\,$MB bounded state vs.\ $528.1\,$MB linear KV cache).}
  \label{fig:longctx}
\end{figure}

With a $1.57\,$MB L2 cache ($>100\times$ smaller than model weights), the Pascal GTX~1060~6GB (\texttt{sm\_61}, 10 SMs) directly reflects off-chip GDDR5 bandwidth efficiency (\Cref{fig:longctx}, \Cref{tab:gtx1060}). \slvthree{} (4.0B) decodes $1.60\times$ faster than dense \gnew{} at short context ($418.7$ vs.\ $262.0\,$\tps{}), and at 4,096 context sustains $391.1\,$\tps{} ($4.50\times$ faster than \gnew{}'s $86.9\,$\tps{}) with a constant $26.20\,$MB state ($20.2\times$ smaller than $528.13\,$MB). On 50.0B and 50B-Chat checkpoints, INT8 decoding reaches $419.7$ and $423.3\,$\tps{} ($1.511\times$ backbone speedup), while register-shuffle \texttt{FP4-E2M1 ($G=128$)} reduces total VRAM to $141.21\,$MB ($32.34\,$MB/token active read) and raises throughput to $494.74\,$\tps{} (FP32 cosine $0.99965$, exact Top-1 match).

\begin{table}[!htbp]
\centering
\caption{Same-engine four-model short- and 4K long-context INT8 decode comparison on GTX~1060~6GB (measured D2D bandwidth 114.08\,GB/s; median of $5\times 64$ uninstrumented steps; \gnew{} clamps learned position index $\ge 512$ while reading the full causal KV cache).}
\label{tab:gtx1060}
\resizebox{\textwidth}{!}{%
\begin{tabular}{lrrrrrr}
\toprule
4.0B Same-Corpus Model & Backbone Dense$\to$Active (Skip) & FP32 Cosine & Short \texttt{pos=32..95} Dense$\to$Sparse & Long \texttt{pos=512 / 1024 / 2048 / 4096} (\tps{}) & State \texttt{@96$\to$@4096} & 4B PPL / Proc \\
\midrule
\gnew{} (22L full attention) & $156.52 \to 156.52\,$MB (0.00\%) & 0.999968 & 262.0\,\tps{} (3.817\,ms, $1.00\times$) & 211.5 / 158.5 / 113.9 / 86.9 (11.502\,ms) & $12.38 \to 528.13\,$MB & 33.59 / 28.65\% \\
\relulocal{} (14L untied, no rec) & $121.11 \to 82.88\,$MB (31.57\%) & 0.999966 & $421.5 \to 472.0\,$\tps{} ($1.12\times$) & 431.6 / 435.4 / 434.2 / 432.6 (2.312\,ms) & $7.88 \to 21.41\,$MB & 34.26 / 25.52\% \\
\slvtwo{} (12L untied, old V2) & $110.89 \to 37.15\,$MB (66.50\%) & 0.999326 & $419.1 \to 624.7\,$\tps{} ($1.49\times$) & 554.0 / 552.5 / 549.2 / 534.0 (1.873\,ms) & $6.79 \to 18.39\,$MB & 51.43 / 23.83\% \\
\slvthree{} (17L tied dual-path) & $160.43 \to 75.07\,$MB (53.20\%) & 0.999982 & $314.4 \to 418.7\,$\tps{} ($1.33\times$) & 393.3 / 393.3 / 392.6 / 391.1 (2.557\,ms) & $9.76 \to 26.20\,$MB & 35.88 / 30.34\% \\
\bottomrule
\end{tabular}}
\end{table}

On an NVIDIA RTX~5090 (Blackwell \texttt{sm\_120}, 170 SMs, $96$--$100.7\,$MB L2 cache, $1{,}792\,$GB/s theoretical / $1{,}522\,$GB/s measured D2D GDDR7), we evaluate both an L2-exceeding 1.5B-parameter 24-layer backbone ($D=2{,}048, D_{\mathrm{ff}}=8{,}192$, $2.67\,$GB BF16 weights) and the trained 197M 17-layer 50.0B model (\Cref{tab:rtx5090}). At 1.5B scale, all three sparse sites outperform \cublas{} ($1.121\times$, $1.443\times$, and $4.994\times$, with Site~3 reaching $6{,}951.9\,$GB/s dense-equivalent bandwidth, $3.88\times$ the GDDR7 specification); across the full 24-layer 1.5B BF16 backbone, fused warp-ballot GEMV runs in $1.477\,$ms versus $1.981\,$ms for \cublas{} ($1.342\times$, $1{,}806.6\,$GB/s dense-equivalent bandwidth), and whole-model INT8 reaches $708\,$\tps{} ($1.489\times$ over BF16 \cublas{}). Capturing all 17 layers of the 197M model inside a single native \texttt{sm\_120} fused \texttt{Split-K} C++/CUDA Graph (\texttt{sk\_6\_6\_32\_6}, 64/64 exact token match vs.\ eager) removes PyTorch's 600-launch bottleneck and raises short-context INT8 throughput to $1{,}400.7\,$\tps{} warm ($0.7139\,$ms; backbone $1.421\times$) and $1{,}285.0\,$\tps{} cold GDDR7-flushed ($1.320\times$ warm and $1.287\times$ cold over same-engine dense \gnew{} INT8), and reaches $1{,}227.4\,$\tps{} INT8 vs.\ $132.5\,$\tps{} ($9.26\times$) at 4,096 context (\Cref{fig:longctx}a).

\begin{table}[!htbp]
\centering
\caption{RTX~5090 single-step fused warp-ballot 128-bit sparse GEMV operator and full-network benchmarks (max abs.\ error vs.\ dense $\le 7.6\times 10^{-6}$).}
\label{tab:rtx5090}
\resizebox{\textwidth}{!}{%
\begin{tabular}{llrrrrrrr}
\toprule
Benchmark Target ($\ge 500\,$MB cold working set / full linear stack) & Prec. & Active \% & Dense CUDA & Fused Sparse & \cublas{} & Dense-Eq.\ BW (GB/s) & Speedup vs.\ \cublas{} \\
\midrule
\texttt{Site 1 1.5B} ($2048 \to 8320$) single operator & BF16 & 72.67\% & $24.47\,\mu$s & $20.32\,\mu$s & $22.78\,\mu$s & 1,677.0 & $1.121\times$ \\
\texttt{Site 2 1.5B} ($2048 \to 8192$) single operator & BF16 & 50.31\% & $23.73\,\mu$s & $15.48\,\mu$s & $22.34\,\mu$s & 2,167.5 ($1.21\times$ spec) & $1.443\times$ \\
\texttt{Site 3 1.5B} ($8192 \to 2048$) single operator & BF16 & 11.17\% & $27.61\,\mu$s & $4.83\,\mu$s & $24.10\,\mu$s & 6,951.9 ($3.88\times$ spec) & $4.994\times$ \\
\texttt{Site 3 1.5B} ($8192 \to 2048$) single operator & INT8 & 11.09\% & $20.27\,\mu$s & $5.89\,\mu$s & -- & 2,847.1 ($1.59\times$ spec) & $3.44\times$ vs.\ dense \\
\texttt{Site 3 197M} ($4096 \to 768$) single operator & BF16 & 11.20\% & $10.23\,\mu$s & $3.88\,\mu$s & $8.36\,\mu$s & 1,619.5 & $2.151\times$ \\
\midrule
1.5B 24L full backbone linear (2.67\,GB) & BF16 & 49.97\% & 2.241\,ms & 1.477\,ms & 1.981\,ms & 1,806.6 ($1.01\times$ spec) & $1.342\times$ \\
1.5B 24L whole-model incl.\ 48K head & BF16 & 53.40\% & 2.360\,ms & 1.597\,ms (626\,\tps{}) & 2.104\,ms & 1,794.0 ($1.00\times$ spec) & $1.318\times$ \\
1.5B 24L whole-model incl.\ 48K head & INT8 & 53.29\% & 1.928\,ms & 1.413\,ms (708\,\tps{}) & 2.104\,ms (BF16) & 1,013.5 & $1.489\times$ ($1.364\times$ vs.\ INT8) \\
197M 17L real weights (cold L2-flushed, unfused linear) & BF16 & 47.08\% & 0.838\,ms & 0.707\,ms & 0.508\,ms & 454.1 & $0.719\times$ (launch-bound) \\
197M 17L real weights (L2-warm residency) & INT8 & 47.08\% & 0.632\,ms & 0.428\,ms & 0.506\,ms (BF16) & -- & $1.182\times$ ($1.477\times$ vs.\ INT8) \\
\bottomrule
\end{tabular}}
\end{table}

\begin{figure}[!htbp]
  \centering
  \includegraphics[width=\textwidth]{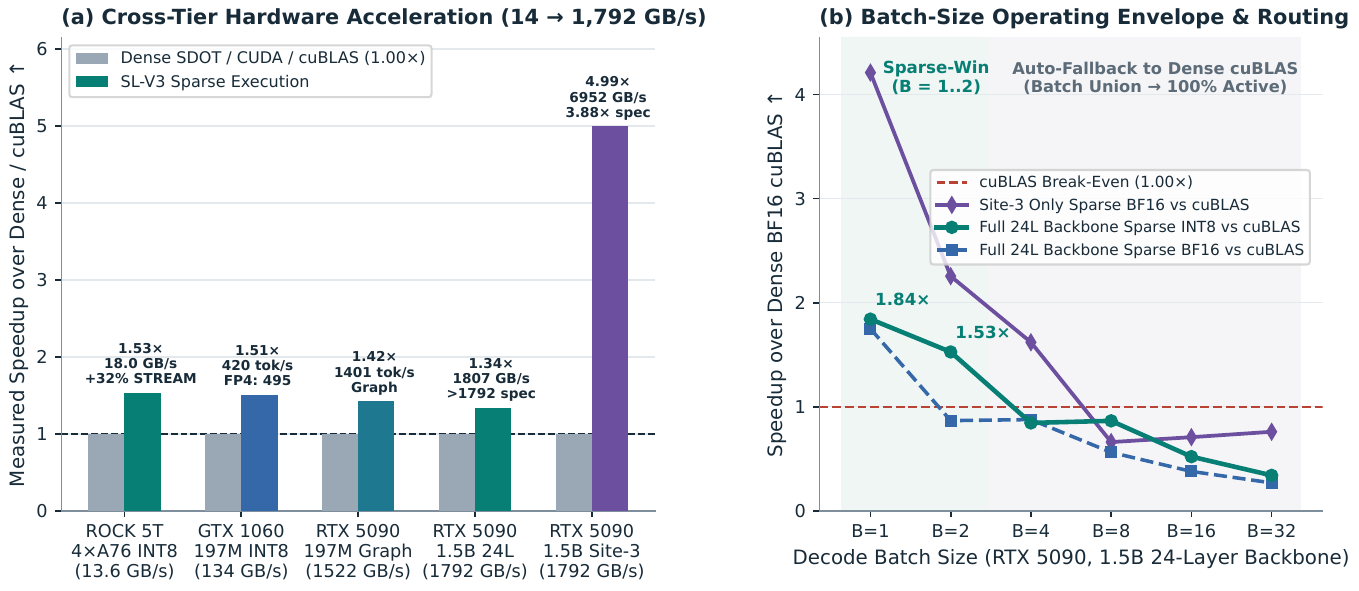}
  \caption{Cross-tier sparse acceleration and RTX~5090 batch-size operating envelope. (a)~Measured sparse speedup over dense \texttt{SDOT} / CUDA / \cublas{} across a $>126\times$ physical bandwidth span ($13.6$--$1{,}792\,$GB/s). (b)~RTX~5090 1.5B 24-layer backbone speedup versus decode batch size $B=1..32$, showing the $B=1..2$ row-sparse operating region ($1.84\times$ and $1.53\times$) and the union-density boundary at $B \ge 4$.}
  \label{fig:roofline}
\end{figure}

\begin{table}[!htbp]
\centering
\caption{Summary of single-step row-sparse \slvthree{} execution across three commodity memory-bandwidth tiers ($126\times$--$132\times$ span).}
\label{tab:roofline}
{\footnotesize
\begin{tabularx}{\textwidth}{lllrrY}
\toprule
Platform & DRAM BW / LLC & Model \& Prec. & BB Speedup & E2E Throughput & Key Bandwidth \& Systems Finding \\
\midrule
ROCK 5T & 13.6--14.2\,GB/s & 197M INT8 & $1.532\times$ & 65.49\,\tps{} & 17.99\,GB/s dense-eq.\ ($+32.2\%$ vs.\ STREAM); Site 3 $6.28\times$; bit-exact \\
(4$\times$ A76) & 2\,MB L2/L3 & (50B / 4B) & (4B: $1.302\times$) & (4B: 57.12) & single-core \texttt{1T} also positive ($1.063\times$ at 50B) \\
\addlinespace[2pt]
GTX 1060 & 114--137\,GB/s & 197M INT8 / & $1.34$--$1.51\times$ & 419.7 INT8 & 141--216\,MB VRAM; $4.50\times$ speed \& $20.2\times$ state reduction @ 4K \\
(Pascal \texttt{sm\_61}) & 1.57\,MB L2 & FP4-E2M1 & (INT8) & 494.7 FP4\,\tps{} & DRAM-bandwidth bound ($>100\times$ L2 capacity) \\
\addlinespace[2pt]
RTX 5090 & 1,522--1,792\,GB/s & 1.5B 24L / & $1.34$--$1.52\times$ & 1.5B: 708\,\tps{} & 1.5B 1,807\,GB/s (Site 3 6,952\,GB/s); 197M $9.26\times$ vs.\ GPT-2 @ 4K \\
(Blackwell) & 96--101\,MB L2 & 197M Graph & / $1.42\times$ & 197M: 1,400.7 & fused \texttt{Split-K} CUDA Graph positive in both cold \& warm GDDR7 \\
\bottomrule
\end{tabularx}}
\end{table}

\Cref{fig:roofline} and \Cref{tab:roofline} synthesize the single-step hardware envelope and expose two clear scaling frontiers that motivate \Cref{sec:block,sec:native_systems}. First, sweeping concurrent decode batch sizes $B=1..32$ on the 1.5B row-sparse backbone (\Cref{fig:roofline}b) shows strong wins at $B=1$ ($1.84\times$ INT8, $1.75\times$ BF16) and $B=2$ ($1.53\times$ INT8), break-even near $B=4$, and union saturation for $B \ge 8$---motivating Tensor-Core-aligned block-level sparsity with Zipfian head reuse (\Cref{sec:block}). Second, under multi-token $K=4$ speculative verification or sub-3-bit static packing on a 197M model, separate kernel launches and active-row union inflation degrade Cold-L2 efficiency ($0.719\times$ in unfused cold 197M linear layers, \Cref{tab:rtx5090})---motivating zero-index sub-3-bit compilation and target-aligned orthogonal self-speculation inside a single lock-free L2 kernel (\Cref{sec:native_systems}).

\section{Scaling to Tensor-Core Block Granularity: SymbolicLight-Block and Dual-Stage Supply Homeostasis}
\label{sec:block}

\subsection{3:1 Interleaved Constant-State Mixer and Differentiable Cortical Block-Firing}
\label{subsec:blk_design}

\begin{figure}[!htbp]
  \centering
  \includegraphics[width=\textwidth]{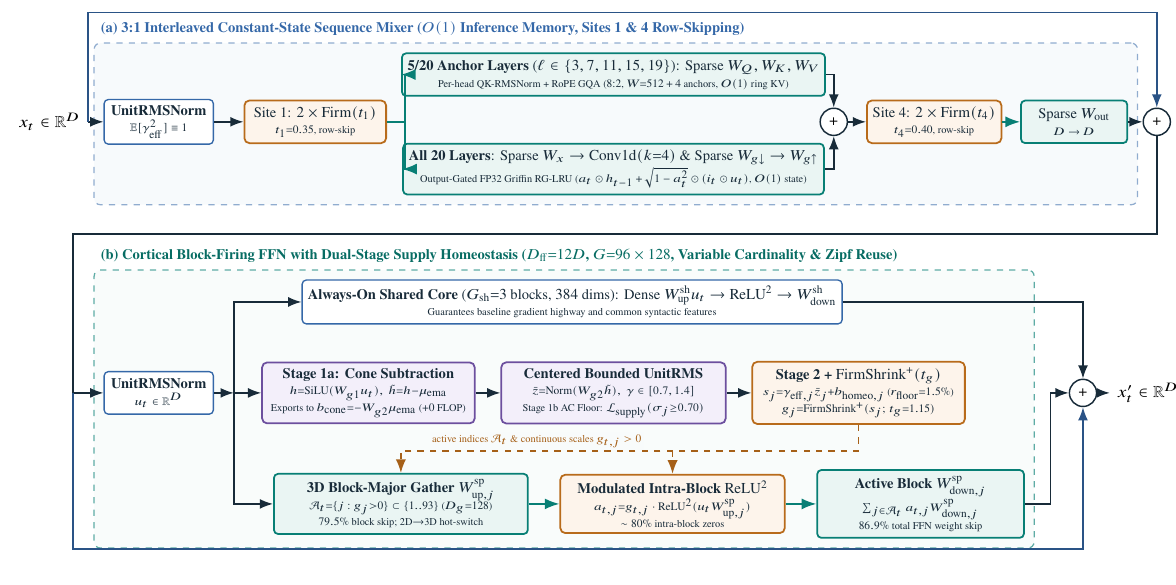}
  \caption{Layer architecture of \slblock{}. (a)~The 3:1 interleaved constant-state sequence mixer applies \texttt{UnitRMSNorm} and Site~1 $2\times$ FirmShrink ($t_1=0.35$) across all 20 layers to drive sparse-row $\mathrm{Conv1d}(k=4)$ and output-gated FP32 Griffin RG-LRU recurrence, augmented every fourth layer ($\ell\in\{3,7,11,15,19\}$) by parallel local RoPE grouped-query attention ($W=512+4$ anchors, $O(1)$ ring KV), followed by Site~4 $2\times$ FirmShrink ($t_4=0.40$) before $W_{\mathrm{out}}$. (b)~\texttt{CorticalBlockFireFFN} splits $D_{\mathrm{ff}}=12D$ into $G_{\mathrm{sh}}=3$ shared blocks and $G_{\mathrm{sp}}=93$ dynamic $128$-channel blocks controlled by Dual-Stage Supply Homeostasis and intra-block $\mathrm{ReLU}^2$ secondary sparsity.}
  \label{fig:blk_arch}
\end{figure}

Fine-grained Top-$K$ Mixture-of-Experts (MoE) architectures \citep{shazeer2017outrageously,lepikhin2021gshard,fedus2022switch,zhou2022expertchoice,gale2023megablocks,jiang2024mixtral,dai2024deepseekmoe,deepseek2024v3} scale feed-forward capacity via discrete $\operatorname{TopK}$ selection, but enforce rigid per-token compute ($K$ experts on stopwords and deduction steps alike), push marginal expert frequencies toward $K/E_r$ via load-balancing penalties or bias leveling \citep{wang2024auxlossfree}---driving concurrent batch unions $1 - (1 - K/E_r)^B$ above $91\%$ at $B=64$---and leave three-matrix SwiGLU experts \citep{shazeer2020glu} and $O(L)$-cache sequence mixers dense. Recent differentiable ReMoE routing \citep{wang2025remoe} replaces Top-$K$ with unnormalized $\mathrm{ReLU}$ gates and adaptive $L_1$ penalties, yet retains three-matrix SwiGLU experts, uniform expert-balancing weights, and unbounded pre-gate variance.

\slblock{} (\Cref{fig:blk_arch}) extends native continuous shrinkage to hardware-aligned $128$-channel blocks while keeping every sublayer in $O(1)$ inference state. Across $L=20$ layers ($D=1{,}024$), a 3:1 interleaved mixer runs 15 pure $\mathrm{Conv1d}(k=4) + \text{output-gated}$ Griffin RG-LRU layers alongside 5 parallel anchor layers ($\ell\in\{3,7,11,15,19\}$) adding local RoPE QK-RMSNorm grouped-query attention ($H_q=8, H_{kv}=2, d_h=128$, window $W=512+4$ anchors = $516$ ring slots). Continuous $2\times$ FirmShrink gates both mixer inputs at Site~1 ($t_1=0.35$) and fused mixer outputs before $W_{\mathrm{out}}$ at Site~4 ($t_4=0.40$):
\begin{equation}
  \tilde{x}_t = \operatorname{FirmShrink}\!\big(\operatorname{UnitRMSNorm}(x_t);\, t_1\big),
  \qquad
  x_t^{\mathrm{mid}} = x_t + W_{\mathrm{out}}\operatorname{FirmShrink}\!\big(y_t^{\mathrm{mix}};\, t_4\big).
  \label{eq:blk_sites14}
\end{equation}

In the feed-forward sublayer (\texttt{CorticalBlockFireFFN}), replacing three-matrix SwiGLU with two-matrix $\mathrm{ReLU}^2$ expands total intermediate width by $1.5\times$ at the exact same $24 D^2$ parameter budget ($D_{\mathrm{ff}} = 12D = 12{,}288$ vs.\ $64 \times 128 = 8{,}192$ SwiGLU channels). We partition $D_{\mathrm{ff}}$ into $G = 96$ contiguous blocks of width $D_g = D_{\mathrm{ff}}/G$ ($D_g=128$ at $0.61\mathrm{B}$, $D_g=96$ at $227\mathrm{M}$): an always-on shared core ($G_{\mathrm{sh}}=3$ blocks, $y_t^{\mathrm{sh}} = \operatorname{ReLU}^2(u_t W_{\mathrm{up}}^{\mathrm{sh}}) W_{\mathrm{down}}^{\mathrm{sh}}$ on $u_t = \operatorname{UnitRMSNorm}(x_t^{\mathrm{mid}})$) plus a dynamic pool of $G_{\mathrm{sp}} = 93$ blocks stored as contiguous 3D block-major tensors $W_{\mathrm{up}}^{\mathrm{sp}} \in \mathbb{R}^{G_{\mathrm{sp}}\times D\times D_g}$ and $W_{\mathrm{down}}^{\mathrm{sp}} \in \mathbb{R}^{G_{\mathrm{sp}}\times D_g\times D}$. A rank-$r_g$ ($r_g=D_g$) two-layer predictor ($W_{g1}\in\mathbb{R}^{r_g\times D}, W_{g2}\in\mathbb{R}^{G_{\mathrm{sp}}\times r_g}$, $0.57\%$ of FFN parameters) maps $h_t = \operatorname{SiLU}(W_{g1}u_t)$ to raw block scores $z_t = W_{g2} h_t \in \mathbb{R}^{G_{\mathrm{sp}}}$.

To prevent router mean drift and scale inflation across long runs, \texttt{CenteredBoundedUnitRMSNorm} normalizes $z_t$ across the $G_{\mathrm{sp}}$ block axis per token and pairs it with a box-clamped ($[\gamma_{\min}, \gamma_{\max}] = [0.70, 1.40]$) unit-RMS gain $\gamma_{\mathrm{eff}}$:
\begin{equation}
\label{eq:centered_norm}
\begin{aligned}
  z_{c,t,j} &= z_{t,j} - \frac{1}{G_{\mathrm{sp}}}\sum_{m=1}^{G_{\mathrm{sp}}} z_{t,m},
  \qquad
  \bar{z}_{t,j} = \frac{z_{c,t,j}}{\sqrt{\frac{1}{G_{\mathrm{sp}}}\sum_{m=1}^{G_{\mathrm{sp}}} z_{c,t,m}^2 + \varepsilon}}, \\
  \gamma_{\mathrm{eff},j} &= \frac{\operatorname{clip}(\gamma_j, \gamma_{\min}, \gamma_{\max})}{\sqrt{\frac{1}{G_{\mathrm{sp}}}\sum_{m=1}^{G_{\mathrm{sp}}} \operatorname{clip}(\gamma_m, \gamma_{\min}, \gamma_{\max})^2 + \varepsilon}}.
\end{aligned}
\end{equation}
With non-negative survival bias $b_{\mathrm{homeo},j} \in [0, b_{\max}]$ ($b_{\max}=0.35$), pre-gate scores $s_{t,j} = \gamma_{\mathrm{eff},j}\bar{z}_{t,j} + b_{\mathrm{homeo},j}$ pass through continuous one-sided $\mathrm{FirmShrink}^+$ at threshold $t_g = 1.15$:
\begin{equation}
\label{eq:firmshrink_plus}
\begin{aligned}
  g_{t,j} &= \operatorname{FirmShrink}^+(s_{t,j};\, t_g)
  = \min\!\big(\operatorname{ReLU}(s_{t,j}),\; 2\operatorname{ReLU}(s_{t,j} - t_g)\big), \\
  y_t^{\mathrm{ffn}} &= y_t^{\mathrm{sh}} + \sum_{j \in \mathcal{A}_t} \Big(g_{t,j}\cdot \operatorname{ReLU}^2\!\big(u_t W_{\mathrm{up},j}^{\mathrm{sp}}\big)\Big) W_{\mathrm{down},j}^{\mathrm{sp}},
\end{aligned}
\end{equation}
where $\mathcal{A}_t = \{j \in \{1,\dots,G_{\mathrm{sp}}\} : g_{t,j} > 0\}$ has variable token-adaptive cardinality $|\mathcal{A}_t| \in [0, G_{\mathrm{sp}}]$ bounded deterministically by \Cref{prop:sparsity_bound}.

\begin{proposition}[Scale-Invariant Per-Token Block Sparsity Ceiling]
\label{prop:sparsity_bound}
For every token $t$ and arbitrary predictor weights $(W_{g1}, W_{g2})$ and gain parameters $\gamma \in \mathbb{R}^{G_{\mathrm{sp}}}$, \Cref{eq:centered_norm} satisfies $\frac{1}{G_{\mathrm{sp}}}\sum_{j=1}^{G_{\mathrm{sp}}} \bar{z}_{t,j} = 0$, $\frac{1}{G_{\mathrm{sp}}}\sum_{j=1}^{G_{\mathrm{sp}}} \bar{z}_{t,j}^2 < 1$, and $\gamma_{\mathrm{eff},j} \le \gamma_{\max}/\gamma_{\min}$. Consequently, for any threshold $t_g > b_{\max}$, the active sparse block fraction on every individual token is deterministically upper-bounded without distribution assumptions by
\begin{equation}
  \frac{|\mathcal{A}_t|}{G_{\mathrm{sp}}}
  \;\le\; \min\!\left(1,\; \frac{(\gamma_{\max}/\gamma_{\min})^2}{1 + (t_g - b_{\max})^2 (\gamma_{\min}/\gamma_{\max})^2},\; \frac{\frac{1}{G_{\mathrm{sp}}}\sum_{j\in\mathcal{A}_t}\gamma_{\mathrm{eff},j}^2\bar{z}_{t,j}^2}{(t_g - b_{\max})^2}\right),
  \label{eq:det_ceiling}
\end{equation}
and under isotropic unit-gain scores ($\gamma_{\mathrm{eff},j}=1, b_{\mathrm{homeo},j}=0$), Cantelli's one-sided inequality yields $|\mathcal{A}_t|/G_{\mathrm{sp}} \le (1 + t_g^2)^{-1} = 43.06\%$ in the worst adversarial distribution and $\mathbb{P}(\bar{z} > t_g) = 1 - \Phi(1.15) = 12.51\%$ under Gaussian scores $\bar{z}_{t,j} \sim \mathcal{N}(0,1)$.
\end{proposition}
\begin{proof}
By \Cref{eq:centered_norm}, $\sum_j z_{c,t,j} = 0$ and $\sigma_t^2 \equiv \frac{1}{G_{\mathrm{sp}}}\sum_j \bar{z}_{t,j}^2 < 1$, while $\operatorname{clip}(\gamma_m,\gamma_{\min},\gamma_{\max}) \ge \gamma_{\min} > 0$ implies $\gamma_{\mathrm{eff},j} \le \gamma_{\max}/\gamma_{\min}$. Every $j \in \mathcal{A}_t$ satisfies $\bar{z}_{t,j} > (t_g - b_{\max})(\gamma_{\min}/\gamma_{\max}) \equiv \tau > 0$. Applying the finite-sample one-sided Cantelli inequality to zero-mean $\{\bar{z}_{t,1},\dots,\bar{z}_{t,G_{\mathrm{sp}}}\}$ gives $|\mathcal{A}_t|/G_{\mathrm{sp}} \le \sigma_t^2/(\sigma_t^2 + \tau^2) < (1+\tau^2)^{-1}$; at $\tau = t_g = 1.15$, $(1 + 1.15^2)^{-1} = 0.43057$.
\end{proof}

A layer-average metabolic band regularizer $\mathcal{L}_{\mathrm{meta}} = \frac{\rho_{\mathrm{ramp}}}{L}\sum_{\ell=1}^{L}[\lambda_{L1}\mathbb{E}_{t,j}[g_{t,j}^{(\ell)}] + \lambda_{\mathrm{rate}}(\operatorname{ReLU}(\bar{p}^{(\ell)}-\rho_\star)^2 + \operatorname{ReLU}(0.75\rho_\star - \bar{p}^{(\ell)})^2)]$ ($\bar{p}^{(\ell)} = \mathbb{E}_{t,j}[\sigma(10(s_{t,j}^{(\ell)}-t_g))]$, $\rho_\star = 8.5/93$, $\lambda_{L1}=2\times 10^{-3}$, $\lambda_{\mathrm{rate}}=0.20$) softly centers layer activity without forcing per-block uniformity $\bar{p}_j \approx \rho_\star$, allowing natural Zipfian head/tail specialization. Because 3D block-major weights share an identical memory layout with a 2D matrix of width $G_{\mathrm{sp}}D_g$, training executes a \emph{two-phase zero-copy hot-switch}: Phase~1 ($s \le s_{\mathrm{end}}$, threshold ramp) runs dense 2D Tensor Core GEMMs with in-place $g_{t,j}$ masking, and Phase~2 ($s > s_{\mathrm{end}}$) flips \texttt{use\_grouped\_mm = True} to run native BF16 3D \texttt{torch.\_grouped\_mm} solely over active $(t,j)$ pairs with zero loss discontinuity (steps $5{,}950 \to 6{,}000 \to 6{,}050$ CE: $3.1496 \to 3.2201 \to 3.0659$). At inference, block-level skipping ($79.49\%$) compounds with intra-block $\mathrm{ReLU}^2$ column zeros ($\sim 80\%$) on $W_{\mathrm{down},j}^{\mathrm{sp}}$ at $B=1$ to yield $86.88\%$ total FFN weight-read skipping.

\subsection{Controlled 0.61B, 10.0B-Token Three-Corner Arena Against Fine-Grained MoE}
\label{subsec:arena}

We pre-train three matched 20-layer, $D=1{,}024$ models for $10{,}000{,}007{,}168$ tokens ($38{,}147$ steps at $L_{\mathrm{seq}}=2{,}048$, global batch $262{,}144$ tokens, WSD schedule) under identical data, optimizer, and strict IEEE FP32 four-gate evaluation (\Cref{tab:arena_arch}): \slblock{} ($610.61\mathrm{M}$), \moehybrid{} ($609.02\mathrm{M}$, sharing the identical 3:1 $O(1)$ mixer while replacing the FFN with a DeepSeek-V3-style $2$-shared + Top-$6$-of-$62$ SwiGLU MoE of identical $24D^2 = 25{,}165{,}824$ core FFN parameters/layer and auxiliary-loss-free bias balancing), and \moefull{} ($606.21\mathrm{M}$, replacing all 20 mixers with full $O(L)$ causal RoPE GQA).

\begin{table}[!htbp]
\centering
\caption{Architectural specifications and parameter parity across the 0.61B three-corner 10.0B-token comparison ($L=20$, $D=1{,}024$, tied 48,000-piece vocabulary, identical $25{,}165{,}824 = 24D^2$ core FFN parameters per layer).}
\label{tab:arena_arch}
\resizebox{\textwidth}{!}{%
\begin{tabular}{lrrr}
\toprule
Specification & \slblock{} & \moehybrid{} & \moefull{} \\
\midrule
Total trainable parameters / Tied embedding & 610,612,548 / 49,152,000 & 609,020,928 / 49,152,000 & 606,210,048 / 49,152,000 \\
Sequence mixer topology ($L=20$) & 15 RG-LRU + 5 Hybrid GQA ($W{=}512{+}4$) & 15 RG-LRU + 5 Hybrid GQA ($W{=}512{+}4$) & 20 Full Causal RoPE GQA ($O(L)$) \\
Mixer sparsity sites & Site~1 ($0.35$) \& Site~4 ($0.40$) & None (100\% dense mixer) & None (100\% dense mixer) \\
FFN topology ($24D^2$/layer core) & $3$ shared + $93$ blocks ($D_g{=}128$, 2-mat $\mathrm{ReLU}^2$) & $2$ shared + $62$ routed ($d_{\mathrm{exp}}{=}128$, 3-mat SwiGLU) & $2$ shared + $62$ routed ($d_{\mathrm{exp}}{=}128$, 3-mat SwiGLU) \\
Routing \& load regulation (gate overhead) & $\mathrm{FirmShrink}^+(1.15)$, variable $|\mathcal{A}_t|$ ($0.57\%$) & Sigmoid Top-6 + aux-free bias ($0.25\%$) & Sigmoid Top-6 + aux-free bias ($0.25\%$) \\
Inference state @ $L=2{,}048$ / $8{,}192$ & $2.85\,$MB / $2.85\,$MB ($O(1)$) & $2.85\,$MB / $2.85\,$MB ($O(1)$) & $41.94\,$MB / $167.77\,$MB ($O(L)$) \\
\bottomrule
\end{tabular}}
\end{table}

\begin{figure}[!htbp]
  \centering
  \includegraphics[width=\textwidth]{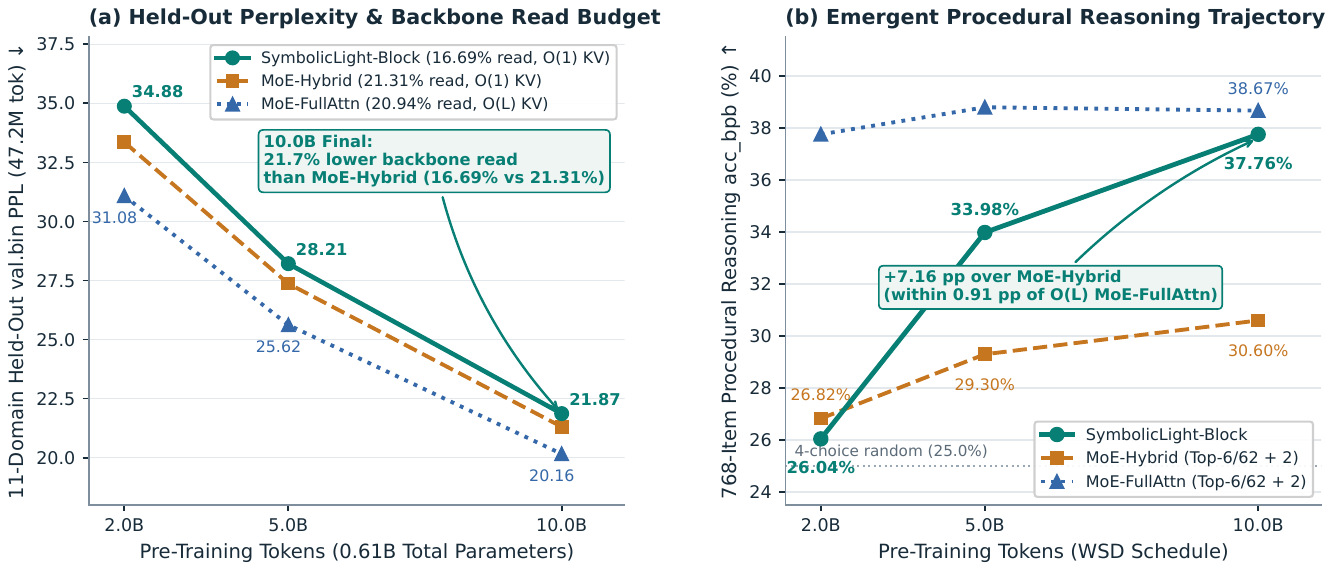}
  \caption{Scaling trajectory across 2.0B, 5.0B, and 10.0B pre-training tokens in the 0.61B three-corner arena. (a)~11-domain held-out \texttt{val.bin} perplexity ($47{,}228{,}904$ tokens) annotated with active backbone weight-read budgets. (b)~Zero-shot 768-item procedural multi-step reasoning accuracy (\texttt{acc\_bpb}), where \slblock{} overtakes matched-$O(1)$ \moehybrid{} by $+7.16\,$pp at 10.0B tokens and approaches $O(L)$ \moefull{} within $0.91\,$pp.}
  \label{fig:arena_scaling}
\end{figure}

\begin{table}[!htbp]
\centering
\caption{Three-corner 0.61B progression at 2.0B, 5.0B, and 10.0B tokens (strict IEEE FP32 evaluation across $47{,}228{,}904$ held-out tokens, 768-item procedural reasoning, 12,450-item downstream commonsense, and 240-item greedy-512 loop resistance).}
\label{tab:arena_main}
\resizebox{\textwidth}{!}{%
\begin{tabular}{llrrrrrrrrrr}
\toprule
Model & Stage & \texttt{val.bin} PPL $\downarrow$ (CE) & BB Read $\downarrow$ & FFN Read $\downarrow$ & Proc.\ MC $\uparrow$ & Down.\ \texttt{bpb} $\uparrow$ & PIQA & HellaSwag & ARC-E & NoLoop $\uparrow$ \\
\midrule
\slblock{} & 2.0B & 34.88 (3.5518) & 15.82\% & 11.86\% & 26.04\% & 34.06\% & 59.03\% & 29.55\% & 33.16\% & 31.25\% \\
(610.61M, $O(1)$ KV) & 5.0B & 28.21 (3.3397) & 16.05\% & 12.52\% & 33.98\% & 36.50\% & 61.37\% & 31.90\% & 37.37\% & 37.50\% \\
 & 10.0B & 21.87 (3.0849) & 16.69\% & 13.12\% & 37.76\% & 39.60\% & 63.22\% & 35.33\% & 38.60\% & 43.75\% \\
\midrule
\moehybrid{} & 2.0B & 33.35 (3.5072) & 21.31\% & 12.72\% & 26.82\% & 34.72\% & 58.87\% & 30.29\% & 34.74\% & 32.92\% \\
(609.02M, $O(1)$ KV) & 5.0B & 27.37 (3.3094) & 21.31\% & 12.72\% & 29.30\% & 37.35\% & 60.72\% & 33.12\% & 36.49\% & 37.08\% \\
 & 10.0B & 21.31 (3.0590) & 21.31\% & 12.72\% & 30.60\% & 40.70\% & 64.47\% & 36.38\% & 40.18\% & 47.92\% \\
\midrule
\moefull{} & 2.0B & 31.08 (3.4366) & 20.94\% & 12.72\% & 37.76\% & 35.47\% & 60.07\% & 30.98\% & 35.26\% & 35.42\% \\
(606.21M, $O(L)$ KV) & 5.0B & 25.62 (3.2433) & 20.94\% & 12.72\% & 38.80\% & 38.33\% & 62.79\% & 33.80\% & 39.30\% & 39.58\% \\
 & 10.0B & 20.16 (3.0036) & 20.94\% & 12.72\% & 38.67\% & 41.47\% & 65.51\% & 37.02\% & 42.46\% & 50.83\% \\
\bottomrule
\end{tabular}}
\end{table}

\begin{table}[!htbp]
\centering
\caption{Per-domain held-out \texttt{val.bin} perplexity ($47{,}228{,}904$ scored tokens at context $2{,}048$) and 768-item procedural reasoning subtask breakdown (\texttt{acc\_bpb}) at 10.0B tokens.}
\label{tab:arena_domains}
\resizebox{\textwidth}{!}{%
\begin{tabular}{lrrrrrrrrrrrr}
\toprule
Model (10.0B) & \texttt{py} & \texttt{code} & \texttt{math} & \texttt{para} & \texttt{en\_web} & \texttt{en\_book} & \texttt{en\_wiki} & \texttt{zh\_wiki} & \texttt{zh\_web} & \texttt{zh\_edu} & \texttt{zh\_cls} & Overall \\
\midrule
\slblock{} & 4.46 & 3.97 & 7.75 & 8.19 & 10.70 & 17.61 & 18.02 & 22.68 & 29.60 & 30.84 & 102.58 & 21.87 \\
\moehybrid{} & 4.36 & 3.89 & 7.52 & 8.03 & 10.39 & 16.99 & 17.42 & 22.38 & 29.18 & 30.44 & 101.91 & 21.31 \\
\moefull{} & 3.99 & 3.63 & 7.08 & 7.63 & 9.92 & 16.14 & 16.69 & 21.20 & 27.72 & 28.53 & 96.24 & 20.16 \\
\midrule
\multicolumn{13}{l}{\textit{768-Item Zero-Shot Procedural Reasoning Subtasks ($n=128$ per task, \texttt{acc\_bpb})}} \\
\midrule
Model (10.0B) & \multicolumn{2}{r}{\texttt{arith\_en}} & \multicolumn{2}{r}{\texttt{arith\_zh}} & \multicolumn{2}{r}{\texttt{logic\_en}} & \multicolumn{2}{r}{\texttt{logic\_zh}} & \multicolumn{2}{r}{\texttt{python\_expr}} & \texttt{sequence} & Macro Avg \\
\midrule
\slblock{} & \multicolumn{2}{r}{32.81\%} & \multicolumn{2}{r}{31.25\%} & \multicolumn{2}{r}{27.34\%} & \multicolumn{2}{r}{33.59\%} & \multicolumn{2}{r}{2.34\%} & 99.22\% & 37.76\% \\
\moehybrid{} & \multicolumn{2}{r}{31.25\%} & \multicolumn{2}{r}{33.59\%} & \multicolumn{2}{r}{13.28\%} & \multicolumn{2}{r}{4.69\%} & \multicolumn{2}{r}{2.34\%} & 98.44\% & 30.60\% \\
\moefull{} & \multicolumn{2}{r}{43.75\%} & \multicolumn{2}{r}{32.03\%} & \multicolumn{2}{r}{35.16\%} & \multicolumn{2}{r}{21.88\%} & \multicolumn{2}{r}{2.34\%} & 96.88\% & 38.67\% \\
\bottomrule
\end{tabular}}
\end{table}

\Cref{fig:arena_scaling}, \Cref{tab:arena_main}, and \Cref{tab:arena_domains} show that \slblock{} holds active backbone reads at $16.69\%$ at 10.0B tokens---$21.66\%$ lower than \moehybrid{} ($21.31\%$) and $20.25\%$ lower than \moefull{} ($20.94\%$)---while bounding inference state at $2.85\,$MB ($58.9\times$ smaller than \moefull{} at $L=8{,}192$). Within $+2.62\%$ PPL ($21.87$ vs.\ $21.31$), \slblock{} surpasses matched-$O(1)$ \moehybrid{} by $+7.16\,$pp on 768-item procedural reasoning ($37.76\%$ vs.\ $30.60\%$; \texttt{logic\_en} $27.34\%$ vs.\ $13.28\%$, \texttt{logic\_zh} $33.59\%$ vs.\ $4.69\%$), closing to within $0.91\,$pp of full-attention \moefull{} ($38.67\%$).

\begin{figure}[!htbp]
  \centering
  \includegraphics[width=\textwidth]{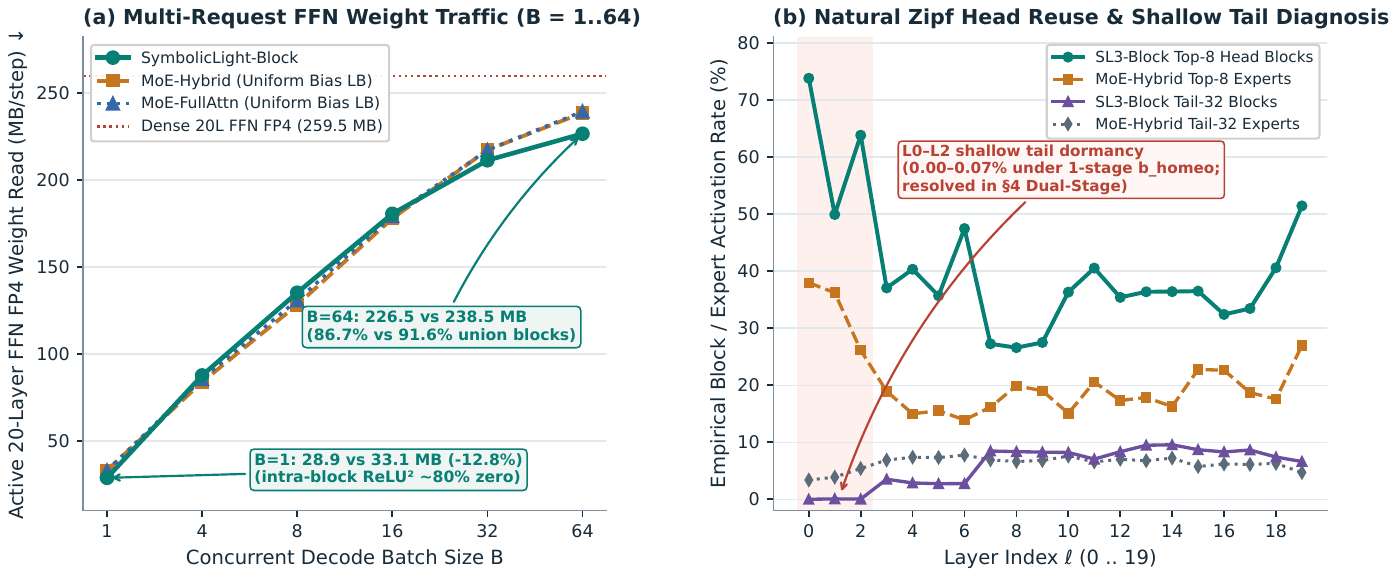}
  \caption{Multi-request FFN weight traffic and layer-wise activation distributions at 10.0B tokens. (a)~Empirical 20-layer active FFN \texttt{FP4-G128} weight bytes fetched per decode step across batch sizes $B \in \{1,4,8,16,32,64\}$. \slblock{} reads fewer bytes at both $B=1$ ($-12.8\%$, intra-block $\mathrm{ReLU}^2$) and $B=64$ ($-5.0\%$, Zipf reuse). (b)~Layer-wise Top-8 head vs.\ Tail-32 firing rates, contrasting natural Zipf head concentration against flattened MoE routing and highlighting shallow-layer (\texttt{L0--L2}) tail dormancy under single-stage homeostasis.}
  \label{fig:batch_zipf}
\end{figure}

\begin{table}[!htbp]
\centering
\caption{Empirical multi-request FFN union block/expert read percentage, active 20-layer \texttt{FP4-G128} weight traffic ($0.515625\,$B/param, dense ceiling $259.52\,$MB/step), and unfused PyTorch eager \texttt{grouped\_mm} latency across concurrent batch sizes $B=1..64$ at 10.0B tokens.}
\label{tab:gate_b}
\resizebox{\textwidth}{!}{%
\begin{tabular}{lrrrrrrrrrrrr}
\toprule
 & \multicolumn{4}{c}{\slblock{} (10.0B)} & \multicolumn{4}{c}{\moehybrid{} (10.0B)} & \multicolumn{4}{c}{\moefull{} (10.0B)} \\
\cmidrule(lr){2-5}\cmidrule(lr){6-9}\cmidrule(lr){10-13}
Batch $B$ & Union \% & MB/step & MB/tok & PyTorch ms & Union \% & MB/step & MB/tok & PyTorch ms & Union \% & MB/step & MB/tok & PyTorch ms \\
\midrule
$B = 1$  & 17.24\% & 28.86 & 28.86 & 18.55 & 12.50\% & 33.10 & 33.10 & 10.39 & 12.50\% & 33.10 & 33.10 & 10.55 \\
$B = 4$  & 41.33\% & 87.70 & 21.93 & 19.14 & 32.09\% & 83.94 & 20.99 & 10.65 & 32.72\% & 85.58 & 21.40 & 11.00 \\
$B = 8$  & 56.39\% & 135.22 & 16.90 & 18.95 & 49.17\% & 128.26 & 16.03 & 10.62 & 50.19\% & 130.90 & 16.36 & 10.78 \\
$B = 16$ & 70.36\% & 180.54 & 11.28 & 19.07 & 68.28\% & 177.86 & 11.12 & 10.66 & 68.81\% & 179.23 & 11.20 & 10.60 \\
$B = 32$ & 80.94\% & 211.27 & 6.60 & 19.40 & 83.44\% & 217.19 & 6.79 & 10.64 & 83.42\% & 217.14 & 6.79 & 10.61 \\
$B = 64$ & 86.72\% & 226.53 & 3.54 & 19.47 & 91.64\% & 238.48 & 3.73 & 10.82 & 91.95\% & 239.29 & 3.74 & 10.90 \\
\bottomrule
\end{tabular}}
\end{table}

\begin{table}[!htbp]
\centering
\caption{Zero-calibration round-to-nearest (RTN) backbone quantization across 10 formats ($16 \times 256 = 4{,}096$ validation tokens, strict IEEE FP32 activations, INT8 per-channel head/embeddings) and token-entropy adaptive compute metrics at 10.0B tokens.}
\label{tab:quant_entropy}
\resizebox{\textwidth}{!}{%
\begin{tabular}{lrrrrrrrrr}
\toprule
 & \multicolumn{3}{c}{\slblock{} (10.0B)} & \multicolumn{3}{c}{\moehybrid{} (10.0B)} & \multicolumn{3}{c}{\moefull{} (10.0B)} \\
\cmidrule(lr){2-4}\cmidrule(lr){5-7}\cmidrule(lr){8-10}
Quantization Format & PPL $\downarrow$ & $\Delta$PPL \% & Top-1 $\uparrow$ & PPL $\downarrow$ & $\Delta$PPL \% & Top-1 $\uparrow$ & PPL $\downarrow$ & $\Delta$PPL \% & Top-1 $\uparrow$ \\
\midrule
\texttt{FP32} (reference) & 28.436 & 0.00\% & 100.00\% & 27.411 & 0.00\% & 100.00\% & 26.821 & 0.00\% & 100.00\% \\
\texttt{INT8} (per-channel) & 28.474 & $+0.13\%$ & 97.97\% & 27.461 & $+0.18\%$ & 97.31\% & 26.909 & $+0.33\%$ & 97.05\% \\
\texttt{NF4-G64} & 28.989 & $+1.95\%$ & 88.75\% & 27.898 & $+1.78\%$ & 89.09\% & 27.535 & $+2.66\%$ & 89.87\% \\
\texttt{NVFP4-G16} (FP8 scale) & 29.062 & $+2.20\%$ & 89.67\% & 27.926 & $+1.88\%$ & 89.01\% & 27.611 & $+2.94\%$ & 90.14\% \\
\texttt{FP4-E2M1-G128} & 29.471 & $+3.64\%$ & 87.57\% & 28.444 & $+3.77\%$ & 86.35\% & 27.823 & $+3.74\%$ & 88.06\% \\
\texttt{INT4-G64} (symmetric) & 29.478 & $+3.67\%$ & 85.01\% & 28.328 & $+3.34\%$ & 86.84\% & 27.956 & $+4.23\%$ & 87.72\% \\
\texttt{MXFP4-G32} (E8M0 scale) & 29.500 & $+3.74\%$ & 86.84\% & 28.678 & $+4.62\%$ & 86.30\% & 28.094 & $+4.75\%$ & 86.28\% \\
\texttt{INT4-G128} (symmetric) & 30.264 & $+6.43\%$ & 83.08\% & 28.781 & $+5.00\%$ & 85.23\% & 27.982 & $+4.33\%$ & 86.79\% \\
\texttt{INT3-G64} (uniform sym.) & 41.370 & $+45.49\%$ & 63.89\% & 34.187 & $+24.72\%$ & 72.14\% & 32.648 & $+21.72\%$ & 73.27\% \\
\texttt{INT3-G128} (uniform sym.) & 54.333 & $+91.07\%$ & 54.96\% & 35.793 & $+30.58\%$ & 70.29\% & 33.845 & $+26.19\%$ & 69.19\% \\
\midrule
Low-Q25 / High-Q75 entropy blocks & \multicolumn{3}{c}{$14.186$ / $15.211$ ($1.072\times$)} & \multicolumn{3}{c}{$6.000$ / $6.000$ ($1.000\times$)} & \multicolumn{3}{c}{$6.000$ / $6.000$ ($1.000\times$)} \\
Per-token Min--Max (Pearson $r$) & \multicolumn{3}{c}{$2.05$--$20.55$ ($10.02\times$, $r{=}{+}0.1479$)} & \multicolumn{3}{c}{$6.00$--$6.00$ ($1.00\times$, $r{=}0.0000$)} & \multicolumn{3}{c}{$6.00$--$6.00$ ($1.00\times$, $r{=}0.0000$)} \\
\bottomrule
\end{tabular}}
\end{table}

Across concurrent decode batches (\Cref{fig:batch_zipf}a, \Cref{tab:gate_b}), \slblock{} lowers active FFN \texttt{FP4} traffic both at $B=1$ ($28.86$ vs.\ $33.10\,$MB, $-12.8\%$, via lighter 2-matrix blocks and intra-block $\mathrm{ReLU}^2$ column zeros) and at $B=32, 64$ ($226.53$ vs.\ $238.48\,$MB at $B=64$), because natural Zipfian head concentration ($26.58\%$--$73.80\%$ firing on Top-8 blocks) reuses hot blocks across concurrent requests whereas balanced MoE touches $91.64\%$--$91.95\%$ of experts. Across 4,096 validation tokens (\Cref{tab:quant_entropy}), \slblock{} varies active dynamic blocks over a $10.02\times$ span ($2.05$--$20.55$ blocks/layer, entropy correlation $r = +0.1479$ vs.\ $0.0000$ in Top-6 MoE) and holds zero-calibration \texttt{NF4-G64} and \texttt{NVFP4-G16} within $+1.95\%$ and $+2.20\%$. Two structural findings in \Cref{tab:quant_entropy} and \Cref{fig:batch_zipf}b motivate our next two advances: (i)~shallow layers \texttt{L0--L2} exhibit localized tail dormancy ($118 / 1{,}860$ blocks $<0.1\%$ overall, zero dead blocks in \texttt{L7--L19}), addressed in \Cref{subsec:homeostasis}; and (ii)~uniform 3-bit RTN (\texttt{INT3-G64} $+45.49\%$) clips high-energy Zipf head channels, directly motivating frequency-stratified heterogeneous 2/3/4-bit compilation in \Cref{subsec:firebit}.

\subsection{Positive-\texorpdfstring{$\mathrm{SiLU}$}{SiLU} Cone Deadlock and Zero-Overhead Dual-Stage Supply Homeostasis}
\label{subsec:homeostasis}

\begin{figure}[!htbp]
  \centering
  \includegraphics[width=\textwidth]{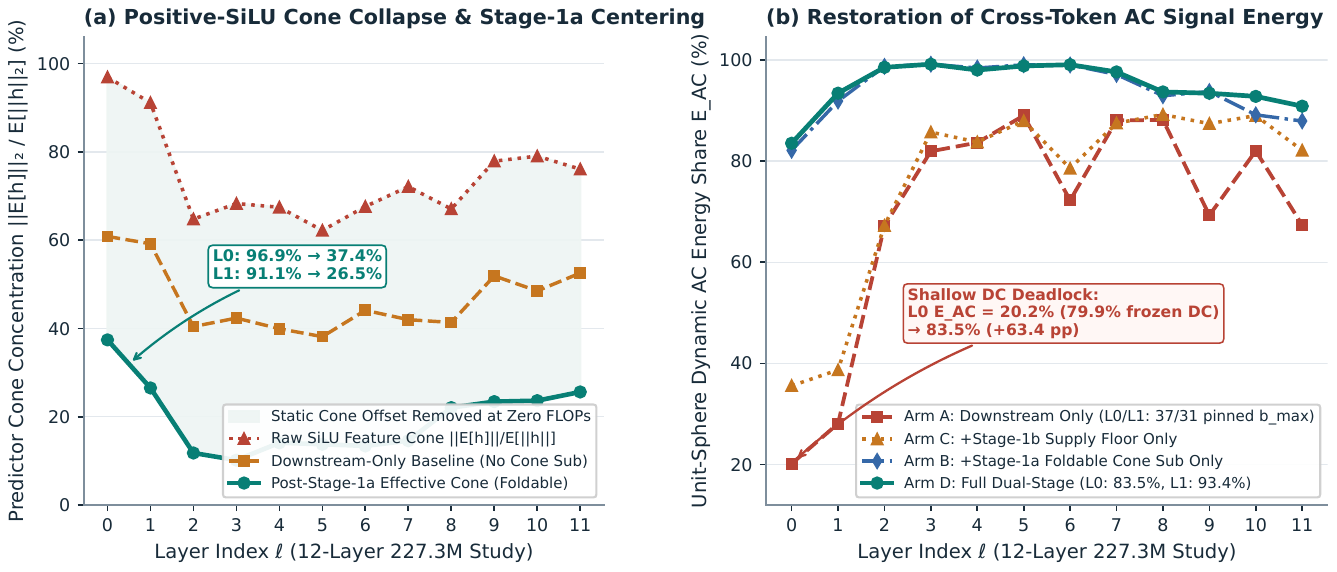}
  \caption{Layer-wise geometric diagnosis of shallow block dormancy across the 12-layer (227.30M) $2\times 2$ study. (a)~Positive-$\mathrm{SiLU}$ feature-cone concentration $\kappa_\ell = \|\mathbb{E}[h]\|_2 / \mathbb{E}[\|h\|_2]$, exceeding $96.9\%$ in Layer~0 and $91.1\%$ in Layer~1 before Stage~1a foldable cone subtraction reduces effective concentration to $37.4\%$ and $26.5\%$ at zero inference FLOPs. (b)~Unit-sphere cross-token dynamic AC energy share $E_{\mathrm{AC}} = 1 - E_{\mathrm{DC}}$ across all four factorial arms.}
  \label{fig:cone_geometry}
\end{figure}

Why does downstream homeostatic bias $b_{\mathrm{homeo},j} \in [0, 0.35]$ keep $100\%$ of blocks alive in layers $7$--$19$ yet fail in layers $0$--$2$? Because $\operatorname{SiLU}(u) = u\sigma(u) \ge -0.2785$ maps zero-mean inputs asymmetrically into the positive orthant, $h_t = \operatorname{SiLU}(W_{g1}u_t)$ concentrates around $\mu_h = \mathbb{E}_t[h_t] \neq 0$, reaching cone alignment $\kappa_\ell = \|\mathbb{E}_t[h_t]\|_2 / \mathbb{E}_t[\|h_t\|_2] = 96.93\%$ in Layer~0 and $91.14\%$ in Layer~1 (\Cref{fig:cone_geometry}a). Projecting through $W_{g2}$ yields $z_t = W_{g2}\mu_h + W_{g2}(h_t - \mu_h) \equiv d + \delta_t$. Crucially, per-token cross-block centering in \Cref{eq:centered_norm} does \emph{not} remove the cross-token static vector $d$, and dividing by $\operatorname{rms}(z_{c,t}) \approx \sqrt{\operatorname{rms}(d_c)^2 + \operatorname{rms}(\delta_{c,t})^2}$ actively crushes dynamic swing whenever $\|d_c\|_2 \gg \|\delta_{c,t}\|_2$.

\begin{proposition}[Unit-Sphere DC/AC Energy Partition and Downstream Bias Deadlock]
\label{prop:sphere_dc_ac}
Let $\bar{z}_t \in \mathbb{R}^{G_{\mathrm{sp}}}$ satisfy $\frac{1}{G_{\mathrm{sp}}}\sum_{j=1}^{G_{\mathrm{sp}}} \bar{z}_{t,j}^2 = 1$ and $\sum_{j=1}^{G_{\mathrm{sp}}} \bar{z}_{t,j} = 0$ for every token $t$ ($\varepsilon \to 0^+$), with cross-token static DC coordinate $\mu_{\bar{z},j} = \mathbb{E}_t[\bar{z}_{t,j}]$ and dynamic AC standard deviation $\sigma_j = \sqrt{\mathbb{E}_t[(\bar{z}_{t,j} - \mu_{\bar{z},j})^2]}$. Then unit-sphere energy partitions identically as
\begin{equation}
  E_{\mathrm{DC}} + E_{\mathrm{AC}} = 1,
  \qquad
  E_{\mathrm{DC}} \equiv \frac{1}{G_{\mathrm{sp}}}\sum_{j=1}^{G_{\mathrm{sp}}} \mu_{\bar{z},j}^2,
  \qquad
  E_{\mathrm{AC}} \equiv \frac{1}{G_{\mathrm{sp}}}\sum_{j=1}^{G_{\mathrm{sp}}} \sigma_j^2,
  \qquad
  \sum_{j=1}^{G_{\mathrm{sp}}} \mu_{\bar{z},j} = 0.
  \label{eq:pythagorean_sphere}
\end{equation}
Whenever $E_{\mathrm{DC}} \to 1 - \eta$ ($\eta \ll 1$), zero-sum conservation $\sum_j \mu_{\bar{z},j} = 0$ forces a substantial fraction of blocks into negative DC coordinates $\mu_{\bar{z},j} < 0$ while starving them of AC swing ($\frac{1}{G_{\mathrm{sp}}}\sum_j \sigma_j^2 = \eta$). Any block $j$ with $\gamma_{\mathrm{eff},j}\mu_{\bar{z},j} + b_{\max} < t_g - k\gamma_{\mathrm{eff},j}\sigma_j$ remains $k$ standard deviations below $t_g$ even at saturated bias $b_{\mathrm{homeo},j} = b_{\max}$, locking $g_{t,j} \equiv 0$ and $\nabla_{W_{g2}[j,:]}\mathcal{L}_{\mathrm{task}} \equiv 0$.
\end{proposition}
\begin{proof}
Averaging $\mathbb{E}_t[\bar{z}_{t,j}^2] = \mu_{\bar{z},j}^2 + \sigma_j^2$ across $j=1,\dots,G_{\mathrm{sp}}$ gives $E_{\mathrm{DC}} + E_{\mathrm{AC}} = \mathbb{E}_t[\frac{1}{G_{\mathrm{sp}}}\sum_j \bar{z}_{t,j}^2] = 1$, and $\sum_j \mu_{\bar{z},j} = \mathbb{E}_t[\sum_j \bar{z}_{t,j}] = 0$. When $s_{t,j} \le t_g$, $\operatorname{FirmShrink}^+(s_{t,j}; t_g) = 0$ with zero derivative.
\end{proof}

In Layer~0 of single-stage \texttt{Arm A}, static DC consumes $E_{\mathrm{DC}} = 79.85\%$ ($E_{\mathrm{AC}} = 20.15\%$, $\sigma_{\min} = 0.1250$; \Cref{prop:sphere_dc_ac}), pinning negative-cone blocks $>15\sigma$ below $t_g = 1.15$ even at $b_{\max}=0.35$. We resolve this deadlock at zero inference cost (\Cref{prop:bias_folding}) via Dual-Stage Supply Homeostasis (\texttt{SupplyGatedCorticalFFN}, \Cref{fig:blk_arch}b):
\begin{itemize}
\item \textbf{Stage~1a (Upstream Foldable EMA Feature-Cone Subtraction):} A non-trainable buffer $\mu_{\mathrm{ema}} \leftarrow \beta_{\mathrm{cone}}\mu_{\mathrm{ema}} + (1 - \beta_{\mathrm{cone}})\mathbb{E}_{B,S}[h_t]$ ($\beta_{\mathrm{cone}}=0.985$, frozen over the final $10\%$ WSD steps) centers $\tilde{h}_t = h_t - \mu_{\mathrm{ema}}$ before $z_t = W_{g2}\tilde{h}_t$, eliminating $d = W_{g2}\mu_h$ upstream of sphere projection.
\item \textbf{Stage~1b (Unit-Sphere Cross-Token AC Swing Floor):} A hinge regularizer $\mathcal{L}_{\mathrm{supply}} = \frac{\lambda_{\mathrm{supply}}}{L G_{\mathrm{sp}}}\sum_{\ell,j}\operatorname{ReLU}(\sigma_{\mathrm{floor}} - \sigma_{\ell,j})^2$ ($\sigma_{\mathrm{floor}}=0.70, \lambda_{\mathrm{supply}}=0.08$) acts on $\bar{z}$ \emph{upstream} of $\mathrm{FirmShrink}^+$, rotating low-variance rows $W_{g2}[j,:]$ back into high-variance semantic directions even when $g_{t,j}\equiv 0$ and vanishing once $\sigma_{\ell,j} \ge 0.70$.
\item \textbf{Stage~2 (Downstream Asymmetric Survival Bias):} No-grad firing tracker $\bar{r}_j$ nudges only blocks below $r_{\mathrm{floor}} = 1.5\%$ upward by $+2\times 10^{-3}$ ($b_{\mathrm{homeo},j}\in[0,0.35]$), applying zero negative penalties to Zipf head blocks.
\end{itemize}

\begin{proposition}[Exact Zero-Overhead Static Bias Folding at Inference Export]
\label{prop:bias_folding}
For any frozen cone buffer $\mu_{\mathrm{ema}} \in \mathbb{R}^{r_g}$ and bias-free matrix $W_{g2} \in \mathbb{R}^{G_{\mathrm{sp}}\times r_g}$, precomputing the static bias $b_{\mathrm{cone}} = -W_{g2}\mu_{\mathrm{ema}} \in \mathbb{R}^{G_{\mathrm{sp}}}$ makes $\hat{z}_t = W_{g2}h_t + b_{\mathrm{cone}}$ algebraically identical to $W_{g2}(h_t - \mu_{\mathrm{ema}})$ for every $B \ge 1, S \ge 1$, adding zero trainable parameters, zero runtime buffers, zero extra FLOPs, and zero batch dependency during $B=1, S=1$ decoding (verified to $3.58 \times 10^{-7}$ max FP32 deviation across 12 layers).
\end{proposition}
\begin{proof}
By linearity of matrix multiplication, $W_{g2}(h_t - \mu_{\mathrm{ema}}) = W_{g2}h_t - W_{g2}\mu_{\mathrm{ema}} = W_{g2}h_t + b_{\mathrm{cone}}$ pointwise for every $h_t \in \mathbb{R}^{r_g}$.
\end{proof}

\begin{figure}[!htbp]
  \centering
  \includegraphics[width=\textwidth]{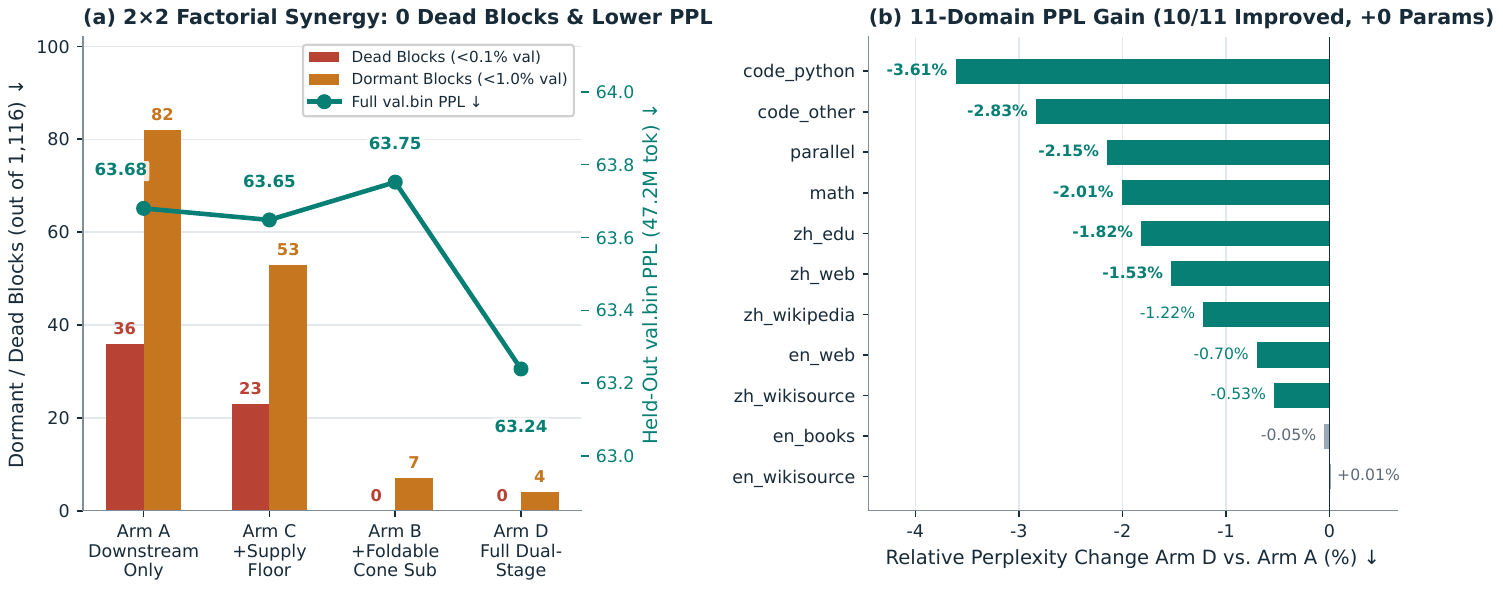}
  \caption{From-scratch $2\times 2$ factorial results across the 12-layer (227.30M) \slblock{} arms ($157.3\mathrm{M}$ identical batch-stream tokens). (a)~Dead blocks ($<0.1\%$ validation firing), dormant blocks ($<1.0\%$), and full $47.23\mathrm{M}$-token \texttt{val.bin} perplexity, showing complete dead-block elimination ($36 \to 0$) and super-additive perplexity reduction ($63.68 \to 63.24$). (b)~Per-domain relative perplexity change of \texttt{Arm D} over \texttt{Arm A}, improving 10 of 11 domains at $+0$ parameters.}
  \label{fig:ablation_results}
\end{figure}

\begin{table}[!htbp]
\centering
\caption{Complete $2\times 2$ factorial ablation of Dual-Stage Supply Homeostasis on the 12-layer \slblock{} backbone ($227{,}295{,}708$ parameters in every arm; evaluated in strict IEEE FP32 across $47{,}228{,}904$ \texttt{val.bin} tokens; per-domain breakdown in \Cref{tab:ablation_domains}).}
\label{tab:ablation_2x2}
\resizebox{\textwidth}{!}{%
\begin{tabular}{lcccc}
\toprule
Metric & \texttt{Arm A}: Downstream Only & \texttt{Arm C}: +Supply Floor & \texttt{Arm B}: +Foldable Cone & \texttt{Arm D}: Full Dual-Stage \\
\midrule
Stage~1a Foldable Cone / Stage~1b AC Floor & Off / Off & Off / $\sigma_{\mathrm{floor}}{=}0.70$ & $\beta{=}0.985$ / Off & $\beta{=}0.985$ / $\sigma_{\mathrm{floor}}{=}0.70$ \\
Trainable parameters / Inference FLOP delta & 227,295,708 / $+0$ & 227,295,708 / $+0$ & 227,295,708 / $+0$ & 227,295,708 / $+0$ \\
$B{=}1, S{=}1$ bias-folding max abs.\ diff & $1.19\times 10^{-7}$ & $1.19\times 10^{-7}$ & $3.58\times 10^{-7}$ & $3.58\times 10^{-7}$ \\
\midrule
Shallow \texttt{L0--L2} static DC $E_{\mathrm{DC}}$ $\downarrow$ / dynamic AC $E_{\mathrm{AC}}$ $\uparrow$ & 61.53\% / 38.47\% & 52.83\% / 47.17\% & 9.10\% / 90.90\% & 8.18\% / 91.82\% \\
Shallow \texttt{L0--L2} worst block swing $\sigma_{\min}$ $\uparrow$ / pinned $b_{\max}$ $\downarrow$ & 0.1250 / 81 & 0.2757 / 63 & 0.4443 / 3 & 0.6004 / 1 \\
Dead blocks ($<0.1\%$ firing) $\downarrow$ / Dormant ($<1.0\%$) $\downarrow$ & 36 (3.23\%) / 82 (7.35\%) & 23 (2.06\%) / 53 (4.75\%) & 0 (0.00\%) / 7 (0.63\%) & 0 (0.00\%) / 4 (0.36\%) \\
Full $47.23\mathrm{M}$-token \texttt{val.bin} PPL $\downarrow$ (CE) & 63.6800 (4.15387) & 63.6482 (4.15337) & 63.7520 (4.15500) & 63.2391 (4.14692) \\
Backbone weight skip \% $\uparrow$ (FFN skip \%) & 84.13\% (88.82\%) & 84.13\% (88.82\%) & 84.78\% (89.52\%) & 84.68\% (89.40\%) \\
$B=1$ / $B=64$ active FFN \texttt{FP4} traffic (MB/step) $\downarrow$ & 8.84 / 75.40 & 9.04 / 78.52 & 8.92 / 66.27 & 8.75 / 69.39 ($-8.0\%$) \\
Zero-cal \texttt{NVFP4-G16} / \texttt{INT3-G128} $\Delta$PPL $\downarrow$ & $+1.09\%$ / $+8.73\%$ & $+0.68\%$ / $+8.74\%$ & $+1.15\%$ / $+8.95\%$ & $+0.52\%$ / $+7.08\%$ \\
Token-entropy Pearson correlation $r$ $\uparrow$ & $+0.1749$ & $+0.1847$ & $+0.1718$ & $+0.2052$ \\
\bottomrule
\end{tabular}}
\end{table}

Tested in a four-arm $2\times 2$ from-scratch factorial study on identical 12-layer, $227{,}295{,}708$-parameter models (\Cref{fig:ablation_results}, \Cref{tab:ablation_2x2}, and \Cref{tab:ablation_domains}), Stage~1a and Stage~1b exhibit strong super-additive synergy: whereas linear addition of \texttt{Arm B} ($+0.072\,$PPL) and \texttt{Arm C} ($-0.032\,$PPL) predicts $+0.040\,$PPL, combining both in \texttt{Arm D} lifts shallow $E_{\mathrm{AC}}$ from $38.47\%$ to $91.82\%$ ($\sigma_{\min}: 0.1250 \to 0.6004$), eliminates $100\%$ of dead blocks ($36 \to 0$), lowers held-out PPL by $-0.4409$ to $63.2391$ (interaction gain $-0.481\,$PPL) at higher backbone skip ($84.68\%$ vs.\ $84.13\%$), cuts $B=64$ union traffic by $8.0\%$, halves \texttt{NVFP4-G16} error ($+0.52\%$), and improves 10 of 11 domains led by Python ($-3.61\%$) and multi-language code ($-2.83\%$).

\section{Native Sub-3-Bit Compilation, Orthogonal Self-Speculation, and Conditional-Memory Circuit Breakers}
\label{sec:native_systems}

Having established native row- and block-sparse pre-training architectures, we address the three systems bottlenecks that arise when pushing native \slvthree{} checkpoints below 3 bits per weight, across $K=4$ multi-token speculative verification steps, and over host-pinned PCIe conditional memory banks (provenance ledger \texttt{J01}--\texttt{J04} and CUDA sources \texttt{C01}--\texttt{C02} in \Cref{app:provenance}, \Cref{tab:sha256_v2}). Throughout every GPU kernel evaluation in this section, we enforce a \textbf{Strict Cold-Cache and Live-Mask Benchmarking Protocol}: (i)~zero precomputed nonzero indices or bitmasks (thresholding, differencing, warp-ballot compaction, and bitplane unpacking execute 100\% live inside each timed \texttt{CUDAGraph}); (ii)~mandatory Cold-L2 cache flushing by overwriting an independent $256\,$MiB GDDR7 buffer prior to every graph replay to evict the entire $96\,$MiB Blackwell L2 cache, reported side by side with Warm timings; (iii)~strict separation between training-prefix calibration (\texttt{train\_prefix.bin}) and 11-stratum held-out evaluation (\texttt{val.bin}), where deterministic \emph{equal-stratum} window sampling ($8\times 512\times 11 = 45{,}056$ scored tokens in \texttt{J03}, FP32 PPL $23.7230$ and uniform \texttt{INT3-G64} $35.8700$; $4\times 512\times 11 = 22{,}528$ tokens in \texttt{J01}/\texttt{J04}, FP32 PPL $23.1704$ and uniform \texttt{INT3-G64} $35.3900$) weights all 11 strata equally on the exact frozen 50.0B checkpoint whose corpus-volume-weighted $47.23\mathrm{M}$-token \texttt{val.bin} PPL is $35.53$ (\Cref{tab:scaling50b}); and (iv)~element-wise numerical verification against FP32/BF16 references.

\subsection{\texorpdfstring{\firebit{}}{SL3-FireBit}: Post-Deadzone Sparse Hessian Zero-Index Sub-3-Bit Compilation}
\label{subsec:firebit}

\begin{figure}[!htbp]
  \centering
  \includegraphics[width=\textwidth]{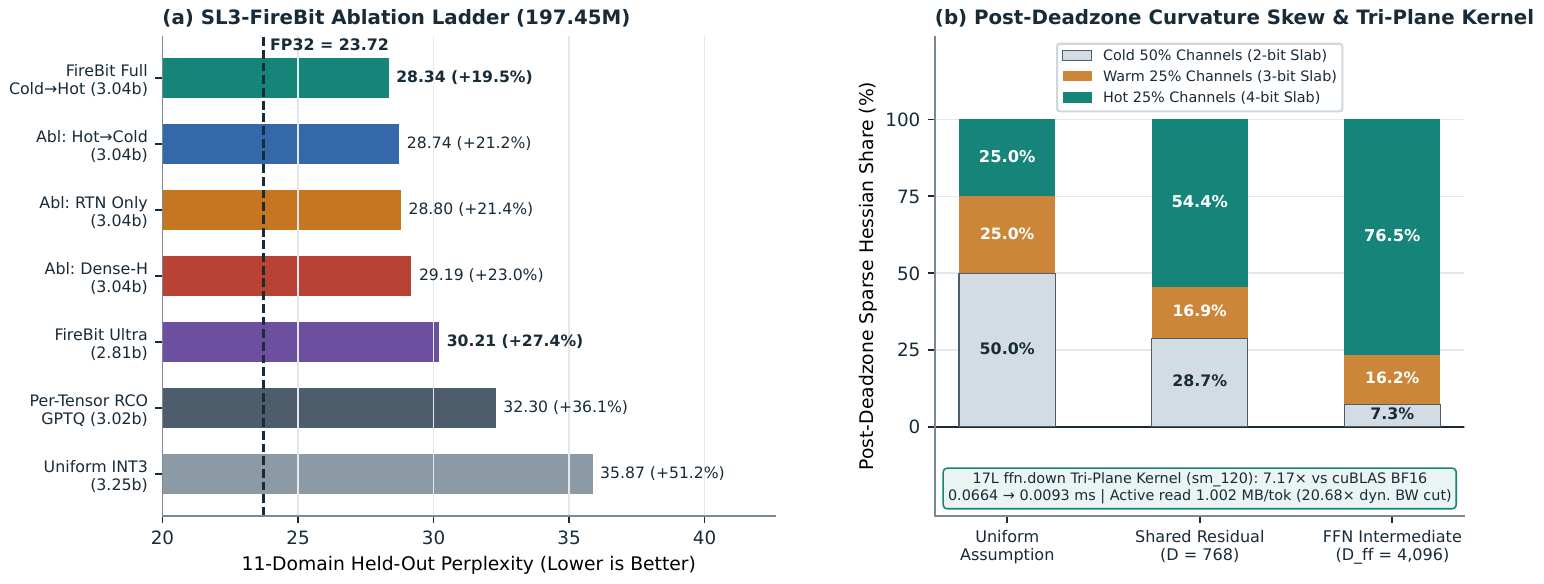}
  \caption{\firebit{} native quantization evaluation on 197.45M \slvthree{} (\texttt{J03}). (a)~11-domain perplexity across uniform, per-tensor mixed GPTQ, and \firebit{} ablation tiers: Full \firebit{} ($3.04$b) cuts perplexity by $7.53$ below $3.25$b \texttt{INT3} and $3.95$ below $3.02$b \texttt{RCO GPTQ}, while $2.81$b UltraCompact also beats both. (b)~Measured post-deadzone sparse Hessian curvature skew across Cold 50\%, Warm 25\%, and Hot 25\% channel slabs alongside the 17-layer \texttt{ffn.down} tri-plane \texttt{sm\_120} decode benchmark ($7.17\times$ over \cublas{} BF16, $20.68\times$ dynamic bandwidth cut).}
  \label{fig:firebit_native}
\end{figure}

Standard post-training quantizers \citep{frantar2023gptq,lin2024awq,dettmers2023qlora} assign a uniform bit-width per tensor under the assumption that channels contribute comparably to output loss. On the 50.0B-trained 197.45M \slvthree{} checkpoint (\texttt{J03}, calibrated strictly on \texttt{train\_prefix.bin}), measuring empirical \emph{post-deadzone} sparse Hessians $H_{\mathrm{sp}} = \frac{1}{N}\sum_{t=1}^N x_{\mathrm{sp},t} x_{\mathrm{sp},t}^\top$ reveals extreme power-law curvature skew (\Cref{fig:firebit_native}b): across the $4{,}096$-channel FFN intermediate axis (\texttt{ffn.down}), the \textbf{coldest $50\%$ of channels carry only $7.326\%$ of total post-deadzone curvature}, whereas the \textbf{hottest $25\%$ concentrate $76.485\%$} ($>20\times$ per-channel disparity); across the $768$-channel shared residual axis, the coldest $50\%$ carry $28.733\%$ while the hottest $25\%$ carry $54.364\%$. Consequently, uniform \texttt{INT3-G64} ($3.25$ effective bits) degrades 11-domain 197M PPL by $+51.20\%$ ($23.72 \to 35.87$), uniform \texttt{INT2-G64} ($2.25$b) collapses ($44{,}884.02$), and per-tensor mixed-precision GPTQ ($3.021$b) still degrades PPL by $+36.15\%$ ($32.30$) because assigning an entire matrix to 2 bits clips its hot $25\%$ channels.

To allocate contiguous 2-bit (Cold), 3-bit (Warm), and 4-bit (Hot) slabs \emph{inside every weight matrix} aligned to group size $G=64$ with \textbf{zero runtime gather index tables}, \firebit{} exploits the permutation equivariance of \texttt{UnitRMSNorm} and element-wise $2\times$ \texttt{FirmShrink} (\Cref{prop:c2h}). Sorting global residual channels in ascending (\texttt{Cold$\to$Hot}) order via column-permutation matrix $\Pi_{\mathrm{res}} \in \{0,1\}^{D\times D}$ by cross-layer output-weighted post-deadzone curvature $\mathcal{I}_{\mathrm{res},i} = \sum_{\ell=1}^{L}(\|W_{\mathrm{in},\ell}[:,i]\|_2^2 (H_{\mathrm{sp},\ell}^{(1)})_{ii} + \|W_{\mathrm{up},\ell}[:,i]\|_2^2 (H_{\mathrm{sp},\ell}^{(2)})_{ii})$ and per-layer FFN channels via $\Pi_{\mathrm{ffn},\ell} \in \{0,1\}^{D_{\mathrm{ff}}\times D_{\mathrm{ff}}}$ by $\mathcal{I}_{\mathrm{ffn},\ell,m} = \|W_{\mathrm{down},\ell}[:,m]\|_2^2 (H_{\mathrm{sp},\ell}^{(3)})_{mm}$, the offline bi-axial inverse permutation (under PyTorch linear layout $y = W x$, $W \in \mathbb{R}^{d_{\mathrm{out}}\times d_{\mathrm{in}}}$, $W_{\mathrm{emb}} \in \mathbb{R}^{V\times D}$, and $\gamma'_f = \Pi_{\mathrm{res}}^\top\gamma_f, \beta'_f = \Pi_{\mathrm{res}}^\top\beta_f$)
\begin{equation}
\label{eq:biaxial}
\begin{aligned}
  W'_{\mathrm{emb}} &= W_{\mathrm{emb}}\Pi_{\mathrm{res}}, &
  \gamma'_\ell &= \Pi_{\mathrm{res}}^\top \gamma_\ell, &
  W'_{\mathrm{in},\ell} &= W_{\mathrm{in},\ell}\Pi_{\mathrm{res}}, \\
  W'_{\mathrm{out},\ell} &= \Pi_{\mathrm{res}}^\top W_{\mathrm{out},\ell}, &
  W'_{\mathrm{up},\ell} &= \Pi_{\mathrm{ffn},\ell}^\top W_{\mathrm{up},\ell}\Pi_{\mathrm{res}}, &
  W'_{\mathrm{down},\ell} &= \Pi_{\mathrm{res}}^\top W_{\mathrm{down},\ell}\Pi_{\mathrm{ffn},\ell},
\end{aligned}
\end{equation}
preserves \texttt{tie\_word\_embeddings=True} identically with $0\,$bytes of runtime index tables and $0$ parameter change. Across all 17 layers of 197.45M \slvthree{}, full FP32 forward max logit difference is $4.20\times 10^{-5}$, and pure FP64 FFN-to-tied-head verification matches to \textbf{$9.95\times 10^{-14}$}.

\begin{proposition}[Unidirectional \texttt{Cold$\to$Warm$\to$Hot} Upper-Triangular Cholesky Error Absorption]
\label{prop:c2h}
Let $W' \in \mathbb{R}^{d_{\mathrm{out}} \times d_{\mathrm{in}}}$ have input columns ordered in ascending post-deadzone sparse curvature $[0, C_2)$ (2-bit Cold), $[C_2, C_3)$ (3-bit Warm), and $[C_3, d_{\mathrm{in}})$ (4-bit Hot) aligned to $G=64$ groups, and let $U$ be the upper-triangular Cholesky factor satisfying $U^\top U = (H_{\mathrm{sp}}' + \lambda I)^{-1}$. Sequential column quantization from $j=1$ to $d_{\mathrm{in}}$ with error feedback $\Delta W'_{:, j+1:} = -\frac{w'_j - q(w'_j)}{U_{jj}} U_{j, j+1:}$ propagates coarse 2-bit Cold discretization residuals ($\sigma_2^2 \approx 0.118\sigma^2$) strictly forward into high-resolution 3-bit Warm ($\sigma_3^2 \approx 0.035\sigma^2$) and 4-bit Hot ($\sigma_4^2 \approx 0.0095\sigma^2$, $12.4\times$ finer variance) columns, avoiding the clipping incurred when reversed \texttt{Hot$\to$Cold} ordering pushes residual error into saturated 2-bit slabs.
\end{proposition}
\begin{proof}
Because $U$ is upper-triangular ($U_{j,m} = 0$ for $m < j$), quantizing column $j$ updates only unquantized columns $m > j$. Ordering $[0, C_2) \prec [C_2, C_3) \prec [C_3, d_{\mathrm{in}})$ ensures all cross-slab off-diagonal couplings $(j \in \text{Cold}, m \in \text{Warm}\cup\text{Hot})$ flow strictly into higher-cardinality codebooks before those columns are discretized, minimizing the quadratic surrogate $\|(W' - \hat{W}')(H_{\mathrm{sp}}' + \lambda I)^{1/2}\|_F^2$ without saturating coarse 4-level centroids.
\end{proof}

To eliminate byte-alignment waste on 3-bit weights, \firebit{} packs every $8$ contiguous Warm output columns into \textbf{three contiguous byte planes} ($3 \times 8 = 24\,$bits, $0.0\%$ padding). On GPU \texttt{sm\_120}, our Triton sparse row-gather kernel branches uniformly on each active input row index $r$ across $r < C_2$ (packed 2-bit byte load), $C_2 \le r < C_3$ (three byte-plane loads reassembled via 24-bit shift-OR \texttt{b0 | (b1<<8) | (b2<<16)}), and $r \ge C_3$ (packed 4-bit byte load) with \textbf{zero intra-warp divergence}, reconstructing odd-symmetric normal-optimal centroids ($C_2 = \pm\{0.4528, 1.5104\}$, $C_3 = \pm\{0.2451, 0.7560, 1.3439, 2.1520\}$, 16-level $C_4$) via register sign-select trees without shared-memory bank conflicts. On ARMv8.2-A CPUs (\Cref{app:details}), load-time pre-scaling maps $C_b$ to signed \texttt{INT8} vector tables $L_b = \mathrm{round}(127 C_b / c_{\max,b})$ while folding $(c_{\max,b}/127)$ into FP16 group scales $s'_{g,n}$; online execution buckets active rows strictly inside natural group fences $[64g, 64g+63]$ (padding $1$--$3$ virtual zero rows at group tails rather than crossing into group $g+1$) so single-cycle \texttt{TBL} instructions feed 4-way \texttt{SDOT} accumulators without cross-group scale skew.

\begin{table}[!htbp]
\centering
\caption{\firebit{} 11-domain quantization shootout and ablation ladder on 197.45M \slvthree{} (\texttt{J03}, $160.43\mathrm{M}$ backbone parameters, footprints in binary MiB [$2^{20}\,$B], $45{,}056$ equal-stratum \texttt{val.bin} tokens, calibrated strictly on disjoint \texttt{train\_prefix.bin}).}
\label{tab:firebit_197m}
{\small
\begin{tabularx}{\textwidth}{Yrrrrr}
\toprule
Quantization Scheme (All 17L Backbone Linear Parameters) & Raw b & Eff.\ b & Footprint & Val PPL $\downarrow$ & vs.\ FP32 \\
\midrule
01. FP32 Unquantized Reference & 32.00 & 32.000 & 612.00\,MiB & 23.7230 & 0.00\% \\
02. Uniform \texttt{INT4-G64} (RTN) & 4.00 & 4.250 & 81.28\,MiB & 25.1692 & $+6.10\%$ \\
03. Uniform \texttt{NF3-G64} OptScale (RTN) & 3.00 & 3.250 & 62.16\,MiB & 26.8241 & $+13.07\%$ \\
04. Uniform \texttt{INT3-G64} (RTN Baseline) & 3.00 & 3.250 & 62.16\,MiB & 35.8700 & $+51.20\%$ \\
05. Uniform \texttt{INT2-G64} (RTN) & 2.00 & 2.250 & 43.03\,MiB & 44884.02 & collapse \\
06. Per-Tensor Mixed \texttt{RCO GPTQ} (2b/3b/4b whole matrices) & 2.77 & 3.021 & 57.77\,MiB & 32.2977 & $+36.15\%$ \\
\midrule
07. \firebit{} Ablation: Pre-Deadzone \emph{Dense} Hessian & 2.79 & 3.037 & 58.09\,MiB & 29.1855 & $+23.03\%$ \\
08. \firebit{} Ablation: 3-Slab RTN Only (No Hessian) & 2.79 & 3.037 & 58.09\,MiB & 28.8006 & $+21.40\%$ \\
09. \firebit{} Ablation: Reversed \texttt{Hot$\to$Cold} Sparse $H_{\mathrm{sp}}$ & 2.79 & 3.037 & 58.09\,MiB & 28.7408 & $+21.15\%$ \\
\rowcolor{slpale}
\textbf{10. \firebit{} Full (\texttt{Cold$\to$Hot} + Post-Deadzone Sparse $H_{\mathrm{sp}}$)} & \textbf{2.79} & \textbf{3.037} & \textbf{58.09\,MiB} & \textbf{28.3444} & \textbf{$+19.48\%$} \\
\rowcolor{slpale}
\textbf{11. \firebit{} UltraCompact (\texttt{Cold$\to$Hot} + Sparse $H_{\mathrm{sp}}$)} & \textbf{2.56} & \textbf{2.810} & \textbf{53.74\,MiB} & \textbf{30.2118} & \textbf{$+27.35\%$} \\
\bottomrule
\end{tabularx}}
\end{table}

\Cref{tab:firebit_197m} and \Cref{fig:firebit_native} confirm every component of the design: calibrating on a standard \emph{pre-deadzone dense} Hessian actually performs worse than plain 3-slab RTN ($29.19$ vs.\ $28.80$) because dense Hessians weight silent dead-zone channels, and reversing Cholesky feedback to \texttt{Hot$\to$Cold} degrades PPL to $28.74$, whereas Full \firebit{} (\texttt{Cold$\to$Hot} + post-deadzone $H_{\mathrm{sp}}$) reaches $28.3444$ at $3.037$ effective bits (and $30.2118$ at $2.810$ bits). Benchmarked across all 17 layers of \texttt{ffn.down} on RTX~5090 (replicated $6\times$ to $102$ distinct matrices = $612\,$MiB BF16 $> 96\,$MiB L2 inside a single-wave \texttt{CUDAGraph}, normalized per 17-layer pass), tri-plane packing shrinks static weights from $102.0\,$MiB (BF16) / $20.72\,$MiB (\texttt{INT3}) to $18.53\,$MiB and reduces active dynamic reads to \textbf{$1.002\,$MiB/token} ($2{,}098$ Cold + $603$ Warm + $1{,}234$ Hot active rows; \textbf{$20.68\times$} dynamic bandwidth reduction vs.\ dense \texttt{INT3}, max dequantization error $1.53\times 10^{-5}$), cutting latency from $0.0664\,$ms (\cublas{} BF16) to \textbf{$0.0093\,$ms ($7.17\times$ speedup)}.

\subsection{\texorpdfstring{\deltaspec{}}{SL3-DeltaSpec}: Target-Aligned Orthogonal Self-Speculation and Lock-Free L2 Execution}
\label{subsec:deltaspec}

In dense LLMs, verifying $K=4$ speculative draft tokens in parallel amortizes weight reads fourfold \citep{leviathan2023fast}. In activation-sparse \slvthree{} (\texttt{J01}/\texttt{J02}), however, taking the $K=4$ union $\mathcal{U}_4 = \bigcup_{m=1}^4 \mathcal{S}(a_m)$ inflates active row reads from $34.8\%$ ($B=1$) to $63.0\%$ ($177.83\,$MiB of $282.09\,$MiB BF16). Worse, drafting at elevated thresholds $t_{\mathrm{high}} > t_{\mathrm{low}}$ via naive shifted $\operatorname{FirmShrink}(u; t_{\mathrm{high}})$ creates severe ramp mismatch: because \texttt{UnitRMSNorm} fixes $\mathrm{rms}(u)\approx 1$, every channel in $[t_{\mathrm{high}}, 2t_{\mathrm{high}})$ changes value between draft and target, forcing verification to \emph{reread} the heaviest core rows already fetched during drafting (eliminating only $27.06\%$ of rereads at Site~1 and $6.37\%$ at Site~2). We introduce \textbf{Target-Aligned Truncated Shrinkage (\texttt{TA-FirmShrink})}:
\begin{equation}
\label{eq:ta_firmshrink}
g_{\mathrm{TA}}(u;\,t_{\mathrm{low}}, t_{\mathrm{high}})
\;=\;
\operatorname{FirmShrink}(u;\,t_{\mathrm{low}}) \cdot \mathbf{1}\!\big[|u| \ge t_{\mathrm{high}}\big],
\qquad t_{\mathrm{high}} > t_{\mathrm{low}} > 0.
\end{equation}

\begin{proposition}[Strict Annular Orthogonality and Zero Core Reread]
\label{prop:annular}
For any $u \in \mathbb{R}^D$ and $t_{\mathrm{high}} > t_{\mathrm{low}} > 0$, let $a_{\mathrm{draft}} = g_{\mathrm{TA}}(u; t_{\mathrm{low}}, t_{\mathrm{high}})$ and $a_{\mathrm{low}} = \operatorname{FirmShrink}(u; t_{\mathrm{low}})$. Their verification residual $\delta = a_{\mathrm{low}} - a_{\mathrm{draft}}$ satisfies
\begin{equation}
\label{eq:annular_decomp}
\delta_i \;=\; \operatorname{FirmShrink}(u_i;\,t_{\mathrm{low}}) \cdot \mathbf{1}\!\big[t_{\mathrm{low}} < |u_i| < t_{\mathrm{high}}\big],
\qquad
\mathcal{S}_{\mathrm{draft}} \cap \mathcal{S}_{\mathrm{verify}} \;=\; \varnothing,
\end{equation}
where $\mathcal{S}_{\mathrm{draft}} = \{i : |u_i| \ge t_{\mathrm{high}}\}$ and $\mathcal{S}_{\mathrm{verify}} = \{i : t_{\mathrm{low}} < |u_i| < t_{\mathrm{high}}\}$. Caching $y_{\mathrm{draft}} = a_{\mathrm{draft}} W^{\mathsf{T}}$ yields exact reconstruction $y_{\mathrm{low}} = y_{\mathrm{draft}} + \delta W^{\mathsf{T}}$ with \textbf{strictly $0.0\%$ core-row reread} and zero downward amplitude bias on drafted core channels.
\end{proposition}
\begin{proof}
For $|u_i| \ge t_{\mathrm{high}}$, $a_{\mathrm{draft},i} = a_{\mathrm{low},i}$ identically so $\delta_i = 0$; for $|u_i| \le t_{\mathrm{low}}$, both vanish. Thus $\delta_i \neq 0$ only on $(t_{\mathrm{low}}, t_{\mathrm{high}})$, proving $\mathcal{S}_{\mathrm{draft}} \cap \mathcal{S}_{\mathrm{verify}} = \varnothing$ and $y_{\mathrm{draft}} + \delta W^{\mathsf{T}} = a_{\mathrm{low}} W^{\mathsf{T}}$.
\end{proof}

In single-layer sweeps on 197.45M (\Cref{prop:annular}), \texttt{TA-FirmShrink} verifies $0.0$ max activation reconstruction error and $0.0\%$ core reread, lifting single-layer reread elimination at $1.50\times$ drafting ($[0.63, 1.125]$ vs.\ $[0.42, 0.75]$) from $27.06\% / 6.37\%$ to \textbf{$76.73\%$ (Site~1) and $52.44\%$ (Site~2)}. Across deeper layers ($\ell \ge 1$), small hidden-state drift produces $\sim 10^{-3}$ jitter on locked core channels; applying \textbf{scale-aware relative continuous shrinkage}
\begin{equation}
\label{eq:corelock}
\tilde{\delta}_i \;=\; \operatorname{FirmShrink}\!\Big(\delta_i;\; \tau_{\mathrm{abs}} + \rho_{\mathrm{rel}}\,|a_{\mathrm{draft},i}|\Big),
\end{equation}
suppresses negligible relative drift on large $|a_{\mathrm{draft},i}|$ without discontinuous step jumps while keeping tight threshold $\tau_{\mathrm{abs}}$ on newly awakened annular channels ($a_{\mathrm{draft},i}=0$). Pairing \Cref{eq:corelock} with an adaptive draft horizon gated by Layer-0 active bitmask count (\texttt{L0 popcount}, truncating draft length early on high-entropy tokens) raises lossless ($\tau=0$) per-token acceptance across 11 domains from $91.61\%$ (fixed $K=4$, $4.50\,$tokens/verify) to \textbf{$96.61\%$} (shorter adaptive horizon emitting $2.87\,$tokens/verify, $11/11$ exact token-for-token sequence match; \textbf{$99.14\%$} acceptance and $2.90\,$tokens/verify under \texttt{CoreLock-Opt}), while \texttt{CoreLock-Opt} and \texttt{CoreLock-Fast} eliminate \textbf{$89.37\%$--$91.75\%$} of sparse verification rereads ($96.31\%$--$97.13\%$ vs.\ dense) at $+0.311\%$--$+0.343\%$ PPL drift (\Cref{tab:deltaspec_sweep}).

\begin{table}[!htbp]
\centering
\caption{\deltaspec{} 17-layer verification residual sweep on 197.45M \slvthree{} (\texttt{J01}, $22{,}528$ equal-stratum \texttt{val.bin} tokens across all 11 strata, target $[0.42, 0.75]$, draft $[0.483, 0.8625]$).}
\label{tab:deltaspec_sweep}
{\small
\begin{tabularx}{\textwidth}{Yrrrrrr}
\toprule
Verification Policy & $(\tau_{\mathrm{abs}}, \rho_{\mathrm{rel}})$ & Val PPL $\downarrow$ & Drift & Top-1 $\uparrow$ & Verify Rows $\downarrow$ & Elim.\ vs.\ Sparse / Dense $\uparrow$ \\
\midrule
Lossless Exact ($\tau{=}0$) & $(0.000, 0.000)$ & 23.1704 & $0.000\%$ & $100.00\%$ & $33.88\%$ & $2.56\%$ / $66.12\%$ \\
Fixed Deadzone Ablation & $(0.040, 0.000)$ & 23.1979 & $+0.119\%$ & $98.65\%$ & $11.06\%$ & $68.19\%$ / $88.94\%$ \\
CoreLock-Tight & $(0.025, 0.035)$ & 23.2140 & $+0.188\%$ & $97.83\%$ & $7.32\%$ & $78.96\%$ / $92.69\%$ \\
\rowcolor{slpale}
\textbf{CoreLock-Opt} & \textbf{$(0.035, 0.055)$} & \textbf{23.2424} & \textbf{$+0.311\%$} & \textbf{$97.76\%$} & \textbf{$3.69\%$} & \textbf{$89.37\%$ / $96.31\%$} \\
\rowcolor{slpale}
\textbf{CoreLock-Fast} & \textbf{$(0.045, 0.080)$} & \textbf{23.2498} & \textbf{$+0.343\%$} & \textbf{$97.73\%$} & \textbf{$2.87\%$} & \textbf{$91.75\%$ / $97.13\%$} \\
\bottomrule
\end{tabularx}}
\end{table}

To convert this $86\%$--$89\%$ $K=4$ union byte reduction into Cold-L2 wall-clock speedups over \cublas{} BF16 Tensor Cores without separate compaction launches or \texttt{cudaMemsetAsync} calls, we implemented a single-launch C++/CUDA kernel (\texttt{p41\_p46\_fused\_verify.cu}, \texttt{nvcc -O3 -arch=sm\_120}; pseudocode in \Cref{app:details}) executing three phases inside one \textbf{$16{,}384$-byte ($16\,$KiB) shared-memory \texttt{union}} per 128-thread CTA ($16$ eight-thread sub-warps covering $64$ output columns): (1)~live $512$-row window evaluation of \Cref{eq:corelock} across $K=4$ tokens with lock-free \texttt{\_\_ballot\_sync} + \texttt{\_\_popc} union compaction into a $10{,}244$-B queue; (2)~double-buffered 128-bit \texttt{uint4} streaming performing $32$ register FMAs across all $4$ tokens per weight load; and (3)~in-place reinterpretation of the same $16\,$KiB shared memory as a $[4][16][64]$ FP32 reduction buffer, streaming partial \texttt{Split-K} sums directly to L2 via \texttt{st.global.cg} + \texttt{membar.gl} so the last arriving tile reduces via \texttt{ld.global.cg}, adds $Y_{\mathrm{draft}}$, and atomically self-resets the tile barrier to zero (max BF16 numerical difference $0.000122$).

\begin{table}[!htbp]
\centering
\caption{Native \texttt{sm\_120} single-kernel C++/CUDA Graph vs.\ \cublas{} BF16 Tensor Cores on RTX~5090 across 197.45M (17L, 51 sparse-gated projections = $282.09\,$MiB BF16 across all 11 disjoint strata of \texttt{val.bin}; per-stratum breakdown in \Cref{tab:per_stratum_cold}) and scaled native 1.5B (12L $\times$ $[2048{\times}8192, 2048{\times}8192, 8192{\times}2048] = 1{,}152\,$MiB BF16, $12\times$ L2 capacity; \texttt{J02}). Cold-L2 timings overwrite an independent $256\,$MiB buffer before every graph replay; weights are in binary MiB ($2^{20}\,$B) and dense-equivalent bandwidths in decimal GB/s ($10^9\,$B/s) from exact 4-decimal timings.}
\label{tab:cuda_cold_l2_native}
{\footnotesize
\setlength{\tabcolsep}{3.1pt}
\begin{tabularx}{\textwidth}{Yrrrrrrr}
\toprule
Native Suite \& Weight Bank & Kernel Mode & Read Vol. & Warm & Cold L2 & Speedup (W / C) & Warm Eq.\ BW & Cold Eq.\ BW \\
\midrule
197M 17L, $K{=}4$ ($282.1\,$MiB) & \cublas{} BF16 & 282.1\,MiB & 0.395\,ms & 0.425\,ms & $1.00\times$ / $1.00\times$ & 749\,GB/s & 697\,GB/s \\
197M 17L, $K{=}4$ (11 strata) & Warp-Ballot Full & 177.8\,MiB & 0.366\,ms & 0.374\,ms & $1.08\times$ / $1.14\times$ & 808\,GB/s & 791\,GB/s \\
197M 17L, $K{=}4$ (11 strata) & Fixed $\tau{=}0.04$ & 92.2\,MiB & 0.334\,ms & 0.348\,ms & $1.18\times$ / $1.22\times$ & 887\,GB/s & 851\,GB/s \\
\rowcolor{slpale}
\textbf{197M 17L, $K{=}4$ (11/11 win)} & \textbf{CoreLock-Opt} & \textbf{38.1\,MiB} & \textbf{0.248\,ms} & \textbf{0.307\,ms} & \textbf{$1.59\times$ / $1.38\times$} & \textbf{1,193\,GB/s} & \textbf{964\,GB/s} \\
\rowcolor{slpale}
\textbf{197M 17L, $K{=}4$ (11/11 win)} & \textbf{CoreLock-Fast} & \textbf{30.2\,MiB} & \textbf{0.240\,ms} & \textbf{0.299\,ms} & \textbf{$1.64\times$ / $1.42\times$} & \textbf{1,230\,GB/s} & \textbf{989\,GB/s} \\
\midrule
1.5B 12L, $B{=}1$ ($1{,}152\,$MiB) & \cublas{} BF16 & 1,152\,MiB & 1.001\,ms & 1.045\,ms & $1.00\times$ / $1.00\times$ & 1,207\,GB/s & 1,156\,GB/s \\
\rowcolor{slpale}
\textbf{1.5B 12L, $B{=}1$ ($1{,}152\,$MiB)} & \textbf{Warp-Ballot ($B{=}1$)} & \textbf{400.3\,MiB} & \textbf{0.492\,ms} & \textbf{0.525\,ms} & \textbf{$2.04\times$ / $1.99\times$} & \textbf{2,456\,GB/s} & \textbf{2,300\,GB/s} \\
1.5B 12L, $K{=}4$ ($1{,}152\,$MiB) & \cublas{} BF16 & 1,152\,MiB & 0.851\,ms & 0.879\,ms & $1.00\times$ / $1.00\times$ & 1,419\,GB/s & 1,374\,GB/s \\
1.5B 12L, $K{=}4$ ($1{,}152\,$MiB) & Warp-Ballot Full & 726.2\,MiB & 0.680\,ms & 0.691\,ms & $1.25\times$ / $1.27\times$ & 1,775\,GB/s & 1,747\,GB/s \\
1.5B 12L, $K{=}4$ ($1{,}152\,$MiB) & Fixed $\tau{=}0.04$ & 376.6\,MiB & 0.479\,ms & 0.490\,ms & $1.78\times$ / $1.80\times$ & 2,522\,GB/s & 2,467\,GB/s \\
\rowcolor{slpale}
\textbf{1.5B 12L, $K{=}4$ ($1{,}152\,$MiB)} & \textbf{CoreLock-Opt} & \textbf{155.5\,MiB} & \textbf{0.350\,ms} & \textbf{0.358\,ms} & \textbf{$2.43\times$ / $2.46\times$} & \textbf{3,452\,GB/s} & \textbf{3,377\,GB/s} \\
\rowcolor{slpale}
\textbf{1.5B 12L, $K{=}4$ ($1{,}152\,$MiB)} & \textbf{CoreLock-Fast} & \textbf{123.3\,MiB} & \textbf{0.326\,ms} & \textbf{0.334\,ms} & \textbf{$2.61\times$ / $2.63\times$} & \textbf{3,706\,GB/s} & \textbf{3,614\,GB/s} \\
\bottomrule
\end{tabularx}}
\end{table}

\begin{figure}[!htbp]
  \centering
  \includegraphics[width=\textwidth]{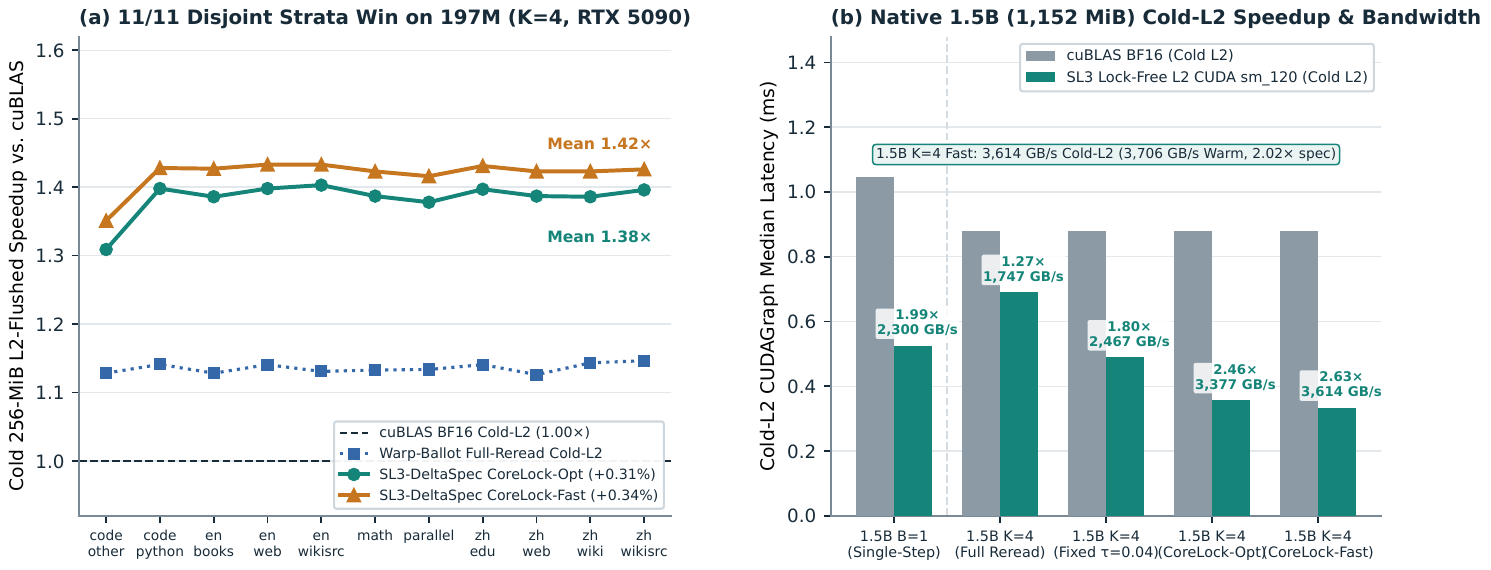}
  \caption{Native \texttt{sm\_120} Cold-L2 C++/CUDA Graph evaluation against \cublas{} BF16 Tensor Cores on RTX~5090 (\texttt{J02}). (a)~Across all $11/11$ disjoint validation strata of 197.45M ($282.1\,$MiB BF16, $K=4$), single-kernel \deltaspec{} outperforms \cublas{} BF16 on every stratum under strict $256\,$MiB L2 flushing ($1.38\times$--$1.42\times$ mean). (b)~On native 1.5B ($1{,}152\,$MiB BF16, $12\times$ L2 capacity), Cold-L2 speedups scale to $1.99\times$ ($B=1$) and $2.46\times$--$2.63\times$ ($K=4$), reaching $3{,}614\,$GB/s Cold-L2 ($3{,}706\,$GB/s Warm) dense-equivalent bandwidth ($2.02\times$ physical GDDR7 specification).}
  \label{fig:deltaspec_native}
\end{figure}

\Cref{tab:cuda_cold_l2_native} and \Cref{fig:deltaspec_native} show that eliminating separate compaction launches flips Cold-L2 197M execution from $0.719\times$ (\Cref{tab:rtx5090}) into an \textbf{$11/11$-stratum win ($1.38\times$--$1.42\times$ Cold-L2, $1.59\times$--$1.64\times$ Warm)} over \cublas{} BF16 Tensor Cores. At 1.5B scale ($1{,}152\,$MiB BF16), where \cublas{} BF16 already reaches $1{,}374\,$GB/s Cold-L2 ($1{,}419\,$GB/s Warm), single-kernel \deltaspec{} achieves \textbf{$1.99\times$ Cold-L2 at $B=1$ ($2{,}300\,$GB/s Cold-L2 / $2{,}456\,$GB/s Warm)} and \textbf{$2.46\times$--$2.63\times$ Cold-L2 at $K=4$}, reaching \textbf{$3{,}614\,$GB/s Cold-L2 ($3{,}706\,$GB/s Warm)} dense-equivalent bandwidth.

\subsection{\texorpdfstring{\cleanengram{}}{SL3-CleanEngram}: Unit-Sphere Collision-Free Conditional Memory and Two-Level PCIe Circuit Breakers}
\label{subsec:cleanengram}

Offloading static lexical and factual knowledge from compact low-bit neural backbones into multi-gigabyte host-pinned DDR5 $N$-gram hash tables (\texttt{Engram}, \citealp{cheng2026engram}) provides $O(1)$ parametric capacity at zero GPU VRAM cost, but introduces two serving hazards: (i)~as hash load factor $\alpha$ rises from $0.15$ to $0.75$, unseen $N$-grams collide into occupied slots and conventional sigmoid gating ($\sigma(0)=0.5$) leaks $\sim 0.52$ RMS collision noise into the residual stream ($0.00\%$ exact collision zeroing); and (ii)~issuing host-to-device PCIe reads on every token saturates bus bandwidth with predictable stopwords and non-consensus $N$-grams.

\begin{figure}[!htbp]
  \centering
  \includegraphics[width=\textwidth]{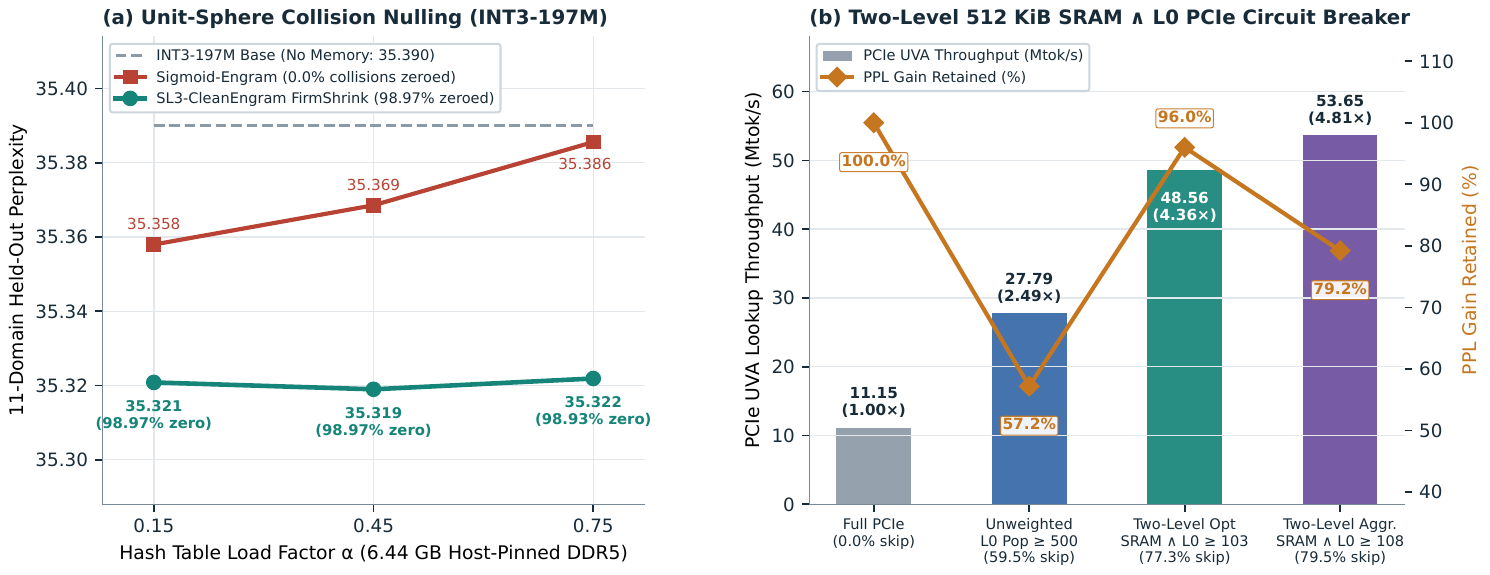}
  \caption{\cleanengram{} evaluation on \texttt{INT3-197M} with a real $6.44\,$GB host-pinned DDR5 bank on RTX~5090 (\texttt{J04}). (a)~Across a $5\times$ hash load increase ($\alpha: 0.15 \to 0.75$), \texttt{Sigmoid-Engram} erodes nearly back to the $35.390$ no-memory baseline, whereas unit-sphere \cleanengram{} zeroes $98.93\%$--$98.98\%$ of collisions and maintains flat PPL ($35.319$--$35.322$). (b)~Combining the $512\,$KiB on-chip SRAM consensus bitmap with selective 192-bit Layer-0 sparse mask \texttt{popcount} cuts PCIe traffic by $77.34\%$ ($4.36\times$ UVA throughput) while preserving $96.0\%$ of perplexity improvement.}
  \label{fig:cleanengram_native}
\end{figure}

We evaluate \cleanengram{} (\texttt{J04}) on our compressed \texttt{INT3-197M} student backbone (11-domain base PPL $35.3900$ across $22{,}528$ held-out tokens) paired with a \textbf{$6.44\,$GB host-pinned DDR5 memory bank} ($4{,}194{,}304 \times 768$ FP16, $132{,}793$ consensus recurring rows indexed strictly from $720{,}896$ disjoint training tokens). First, we subtract the global memory bank mean offline and fold it into the terminal normalization bias ($0$ runtime FLOPs), then pass the cosine similarity $s_t$ between the whitened token state and retrieved memory vector through a \textbf{unit-sphere \texttt{FirmShrink} deadzone gate} ($t_m = 0.23$). Because uncorrelated random collisions concentrate within $|s_t| \le O(D^{-1/2}) < t_m$ on $\mathbb{S}^{D-1}$, \cleanengram{} snaps \textbf{$98.93\%$--$98.98\%$} of false-positive collisions to exact floating-point zero across $\alpha \in \{0.15, 0.45, 0.75\}$, cutting collision leakage RMS by \textbf{$30\times$} ($0.523 \to 0.018$) and holding flat perplexity gains where \texttt{Sigmoid-Engram} degrades almost back to the no-memory baseline (\Cref{tab:engram_eval} Part~A, \Cref{fig:cleanengram_native}a).

Second, before issuing any PCIe Unified Virtual Addressing (UVA) read in our native CUDA kernel (\texttt{p48\_pcie\_uva.cu}), each warp evaluates a \textbf{two-level on-chip hardware circuit breaker}: (1)~slot membership in a \textbf{$512\,$KiB on-chip SRAM consensus bitmap} ($1\,$bit/slot), \texttt{AND} (2)~a \textbf{selective 192-bit Layer-0 sparse mask \texttt{popcount}} measuring token novelty directly from \slvthree{}'s Site-1 bitmask already resident in registers. On RTX~5090 over real $6.44\,$GB host-pinned DDR5 (\Cref{tab:engram_eval} Part~B, \Cref{fig:cleanengram_native}b), \texttt{Two-Level Opt} skips \textbf{$77.34\%$} of PCIe transactions ($288.0 \to 66.0\,$MB across $65{,}536$ tokens), raising real UVA lookup throughput \textbf{$4.36\times$} ($11.15 \to 48.56\,$Mtok/s) while retaining \textbf{$96.0\%$} of full-lookup perplexity improvement (vs.\ only $57.2\%$ retained by unweighted \texttt{L0 popcount} alone).

\begin{table}[!htbp]
\centering
\caption{\cleanengram{} false-positive hash-collision nulling (Part~A) and real $6.44\,$GB host-pinned DDR5 PCIe UVA circuit-breaker benchmark (Part~B) on RTX~5090 (\texttt{J04}, \texttt{INT3-197M} student backbone, Base PPL $35.3900$ on $22{,}528$ equal-stratum \texttt{val.bin} tokens; PCIe throughput measured over $65{,}536$-token batches).}
\label{tab:engram_eval}
{\footnotesize
\renewcommand{\arraystretch}{1.08}
\setlength{\tabcolsep}{3.0pt}
\begin{tabularx}{\textwidth}{Yrrrrrr}
\toprule
\multicolumn{7}{l}{\textbf{Part A: False-Positive Hash-Collision Nulling Across Table Load Factors (\texttt{INT3-197M} Base PPL: 35.3900)}} \\
\midrule
Table Load Factor $\alpha$ & Hits / Coll. & Sig.\ PPL & Clean PPL & Sig.\ Zero\% & Clean Zero\% & Coll.\ RMS (Sig / Cln) \\
\midrule
$\alpha = 0.15$ & 4,252 / 9,463 & 35.3580 & \textbf{35.3208} & $0.00\%$ & \textbf{$98.98\%$} & 0.525 / \textbf{0.017} \\
$\alpha = 0.45$ & 4,252 / 28,274 & 35.3686 & \textbf{35.3190} & $0.00\%$ & \textbf{$98.97\%$} & 0.523 / \textbf{0.018} \\
\rowcolor{slpale}
\textbf{$\alpha = 0.75$ (high load)} & \textbf{4,252 / 47,353} & \textbf{35.3856} & \textbf{35.3219} & \textbf{$0.00\%$} & \textbf{$98.93\%$} & \textbf{0.523 / 0.018 ($30\times$)} \\
\midrule
\multicolumn{7}{l}{\textbf{Part B: Real $6.44\,$GB Host-Pinned DDR5 PCIe UVA Circuit-Breaker Policies ($65{,}536$-Token Batch)}} \\
\midrule
PCIe UVA Lookup Policy & Skip\% & Payload & Val PPL $\downarrow$ & Gain Ret. & Latency & UVA Thru.\ (Speedup) \\
\midrule
01. Full PCIe Lookup (No Breaker) & $0.00\%$ & 288.0\,MB & 35.3190 & $100.0\%$ & 5.877\,ms & 11.15\,Mtok/s ($1.00\times$) \\
02. Unweighted \texttt{L0 popcount $\ge 500$} & $59.52\%$ & 115.5\,MB & 35.3494 & $57.2\%$ & 2.358\,ms & 27.79\,Mtok/s ($2.49\times$) \\
\rowcolor{slpale}
\textbf{03. Two-Level Opt (SRAM $\land$ Sel.\ $\ge 103$)} & \textbf{$77.34\%$} & \textbf{66.0\,MB} & \textbf{35.3218} & \textbf{$96.0\%$} & \textbf{1.349\,ms} & \textbf{48.56\,Mtok/s ($4.36\times$)} \\
04. Two-Level Aggr.\ (SRAM $\land$ Sel.\ $\ge 108$) & $79.47\%$ & 59.7\,MB & 35.3338 & $79.2\%$ & 1.222\,ms & 53.65\,Mtok/s ($4.81\times$) \\
\bottomrule
\end{tabularx}}
\end{table}

\subsection{Positioning Relative to Recent Sparse, Low-Bit, and Neuromorphic LLM Systems}
\label{subsec:related_systems}

\paragraph{Quantization and Permutation Compilers.}
GPTQ \citep{frantar2023gptq} and AWQ \citep{lin2024awq} perform uniform bit-width compensation, QuaRot \citep{ashkboos2024quarot} and SpinQuant \citep{liu2025spinquant} apply online/learned rotations for 4-bit uniformity, and PRQuant \citep{wang2026prquant} pairs permutation with residual \texttt{MXFP4} block quantization. \firebit{} instead conditions curvature strictly on \emph{post-deadzone} sparse activations (showing pre-deadzone dense Hessians hurt sparse models, \Cref{tab:firebit_197m}), splits individual matrices into contiguous 2b/3b/4b slabs with unidirectional \texttt{Cold$\to$Hot} upper-triangular Cholesky feedback, and executes via zero-padding 24-bit tri-plane kernels at zero runtime index-table cost.

\paragraph{Activation-Sparse Execution, Speculation, and Hardware Co-Design.}
Deja~Vu \citep{liu2023dejavu}, PowerInfer \citep{song2024powerinfer}, ReLU Strikes Back \citep{mirzadeh2024relu}, TEAL \citep{liu2025teal}, SpAx \citep{kim2026spax}, and RoShift \citep{song2026roshift} exploit post-hoc or predictor-driven sparsity on dense checkpoints, whereas \slvthree{} and \slblock{} establish native analytical fixed points (\texttt{UnitRMSNorm + FirmShrink}) and Dual-Stage Supply Homeostasis from scratch. In neuromorphic and FPGA literature, \citet{richter2026eventdriven} simulated thresholded linear-attention sparsity for neuromorphic hardware while noting GPU irregularity penalties, and PENSA \citep{balasubramanian2026pensa} deployed dense 1.58-bit BitNet on an Alveo U50 HBM FPGA ($58.09\,$\tps{} at context 128, zero activation sparsity). Meanwhile, dense speculative decoders \citep{leviathan2023fast,cai2024medusa,li2024eagle} verify full matrices; \deltaspec{} makes draft and verify channel supports strictly disjoint ($\mathcal{S}_{\mathrm{draft}}\cap\mathcal{S}_{\mathrm{verify}}=\varnothing$) and beats \cublas{} BF16 directly under Cold-L2 cache flushing. Finally, \cleanengram{} resolves both high-load hash-collision leakage and unthrottled PCIe traffic in host-offloaded conditional memory \citep{cheng2026engram}.

\section{Discussion, Operating Envelope, and Scope Boundaries}
\label{sec:discussion}

Several architectural and systems boundaries frame how the results in this monograph should be applied:
\begin{enumerate}
\item \textbf{Complementary Row-Sparse and Block-Sparse Batch Regimes:} Unstructured active-row gathering (\Cref{sec:arch,sec:roofline}) and \deltaspec{} multi-token delta verification (\Cref{subsec:deltaspec}) maximize memory-bandwidth savings in latency-critical single-stream and small-batch ($B=1..4$) decoding across CPUs and GPUs. When serving larger concurrent batches ($B=8..64$) or scaling wide $12D$ feed-forward layers on Tensor Cores, \slblock{} (\Cref{sec:block}) preserves both token-adaptive compute ($10.0\times$ dynamic block range) and multi-request Zipfian cache reuse ($-5.0\%$ to $-8.0\%$ $B=64$ FFN traffic vs.\ balanced Top-$K$ MoE). Extending our native C++/CUDA Graph and ARM \texttt{SDOT} engines from 2D row gathering to fused 3D $128$-channel block gather with intra-block $\mathrm{ReLU}^2$ column skipping is a direct systems continuation, as \Cref{tab:gate_b} currently reports unfused PyTorch eager \texttt{grouped\_mm} timings.
\item \textbf{Ablation Scales vs.\ Full Pre-Training Scales:} Matched dense \gnew{} controls were trained at 1.0B, 4.0B, and 50.0B tokens, and the three-corner 0.61B MoE arena ran for 10.0B tokens, whereas the nine 17-layer row-sparse single-factor/seed runs (\Cref{tab:ablation}, 1.0B tokens) and the four-arm 12-layer 227.30M $2\times 2$ Dual-Stage Supply Homeostasis study (\Cref{tab:ablation_2x2}, 157.3M deterministic tokens) were executed at controlled ablation budgets to isolate causal mechanisms cleanly. Integrating Dual-Stage Supply Homeostasis directly into $\ge 0.6\mathrm{B}$ multi-tens-of-billions-token pre-training is a natural next step.
\item \textbf{Lossless vs.\ Core-Locked Self-Speculation and CPU Tri-Plane Packaging:} Purely lossless \deltaspec{} ($\tau=0$) guarantees 100\% bit-identical token sequences across $11/11$ domains with $96.61\%$ adaptive acceptance, whereas peak Cold-L2 GPU speedups ($1.42\times$ on 197M, $2.63\times$ on 1.5B) use scale-aware relative core-locking at a bounded $+0.31\%$--$+0.34\%$ perplexity trade-off. Similarly, while our 1,024-B anti-prefetch ARMv8.2-A \texttt{SDOT} engine is silicon-verified on ROCK~5T (\Cref{tab:rock5t}), the \texttt{G=64} group-fence \texttt{TBL$\to$SDOT} bridge for 24-bit tri-plane \firebit{} weights is specified algebraically (\Cref{subsec:firebit} and \Cref{app:details}) and remains to be packaged into an end-to-end ARM binary.
\item \textbf{Scope Separation from Post-Training External Model Retrofitting:} Every experiment in this monograph investigates native \slvthree{} and \slblock{} models trained from scratch on our shared 48K tokenizer, together with native 1.5B kernel scaling shapes. Post-training sparse homotopy retrofitting, multimodal/MoE cross-topology compilation, and million-token KV compression on external pre-trained dense and MoE foundation models are studied separately in dedicated companion works.
\end{enumerate}

\section{Conclusion}
\label{sec:conclusion}

\slvthree{} establishes a unified native activation-sparse language modeling and hardware execution stack. At the row-sparse level (197.45M parameters, 50.0B tokens), pairing \texttt{UnitRMSNorm} and continuous $2\times$ FirmShrink with an $O(1)$-state parallel \texttt{RoPE $256+4$ Softmax $\parallel$ Conv4 + output-gated RG-LRU} mixer holds dynamic backbone skipping at $59.94\%$, outperforms a matched-recipe 50.0B dense \gnew{} baseline across perplexity ($35.53$ vs.\ $37.82$), natural-text BPB, commonsense, and procedural reasoning ($35.81\%$ vs.\ $32.55\%$), bounds $253\times$-overtrained \texttt{NVFP4} RTN drift to $+2.38\%$ (vs.\ $+308.63\%$), and delivers verified single-step speedups across ROCK~5T ($65.49\,$\tps{}), GTX~1060~6GB ($494.7\,$\tps{}, $4.50\times$ at 4K), and RTX~5090 ($1{,}400.7\,$\tps{}, $9.26\times$ at 4K; $1{,}806.6\,$GB/s at 1.5B). Scaling to Tensor-Core block granularity, \slblock{} (0.61B, 10.0B tokens) cuts active backbone reads by $21.66\%$ and raises procedural reasoning by $+7.16\,$pp over matched-$O(1)$ fine-grained Top-6 MoE while lowering $B=1..64$ FFN weight traffic, and Dual-Stage Supply Homeostasis ($b_{\mathrm{cone}}=-W_{g2}\mu_{\mathrm{ema}}$) resolves positive-$\mathrm{SiLU}$ unit-sphere DC deadlock ($E_{\mathrm{DC}}+E_{\mathrm{AC}}=1$) to eliminate $100\%$ of dead blocks ($36 \to 0$) at zero inference cost. Finally, \firebit{} zero-index sub-3-bit tri-plane compilation ($7.17\times$ decode speedup, $20.68\times$ dynamic bandwidth cut), \deltaspec{} zero-reread orthogonal self-speculation ($11/11$ Cold-L2 wins on 197M; $2.63\times$ Cold-L2 and $3{,}614\,$GB/s Cold-L2 / $3{,}706\,$GB/s Warm dense-equivalent bandwidth on 1.5B), and \cleanengram{} unit-sphere collision-free conditional memory ($98.97\%$ collision zeroing, $4.36\times$ PCIe UVA throughput) demonstrate that native continuous sparsity compounds cleanly across static weight compression, multi-token verification, and host-offloaded memory hierarchies.

\clearpage
\bibliographystyle{plainnat}
\bibliography{references_v3}

\clearpage
\appendix
\section{Unified Evaluation Protocols, Hardware Platforms, and SHA-256 Provenance}
\label{app:provenance}

All models across \Cref{sec:arch,sec:protocol,sec:roofline,sec:block,sec:native_systems} share the 48,000-piece bilingual SentencePiece BPE tokenizer \texttt{sl48k\_ufw\_v3} (SHA-256 \texttt{c986a911...76942e98}) and the decontaminated 11-stratum training and validation splits (\texttt{val.bin}: $47{,}228{,}904$ tokens, $172{,}153{,}943$ UTF-8 bytes; $855{,}391$ overlapping candidate documents removed via exact matching plus 13-word and 32-character sliding-window hashes).

\paragraph{Row-Sparse Pre-Training and Three-Tier Hardware Protocol (\Cref{sec:protocol,sec:roofline}).}
In the 50.0B row-sparse run (197.45M), Stage~1 trains for $43.0\mathrm{B}$ tokens at $L=512$ and global batch $262{,}144$ ($164{,}032$ steps; AdamW $\beta_1=0.9, \beta_2=0.95, \epsilon=10^{-8}$, weight decay $0.1$ on $\ge 2$D tensors and $0.0$ on 1D parameters, clip $1.0$, z-loss $10^{-4}$, 2,000-step warmup to $5\times 10^{-4}$, final $13\%$ WSD decay to $3\times 10^{-6}$, linear \texttt{FirmShrink} ramp to $(0.42,0.75)$ over steps $1{,}000$--$3{,}000$), followed by Stage~2 for $7.0\mathrm{B}$ tokens at $L=1{,}024$ and 80M-token chat SFT. Strict IEEE FP32 evaluation (\texttt{allow\_tf32 = False}) runs \texttt{shootout\_eval\_20260920\_v1}. Hardware decode medians use $5\times 64$ uninstrumented steps plus $3\times 64$ per-step 256\,MB L2-flushed cold runs across ROCK~5T (\texttt{RK3588}, pinned \texttt{cpu4--cpu7}), GTX~1060~6GB (\texttt{sm\_61}, standalone NVRTC), and RTX~5090 (\texttt{sm\_120}, $32{,}607\,$MiB GDDR7, $96\,$MiB L2, $754\,$GiB host DDR5, CUDA~12.8, PyTorch~2.8.0+cu128, Triton~3.4.0), backed by 37 primary JSON records and 81 ablation/seed records.

\paragraph{Cortical Block-Firing Four-Gate Protocol (\Cref{sec:block}).}
Across the three 0.61B arena models---\slblock{} ($610{,}612{,}548$), \moehybrid{} ($609{,}020{,}928$), and \moefull{} ($606{,}210{,}048$)---training runs for $38{,}147$ steps at $L_{\mathrm{seq}}=2{,}048$ and global batch $262{,}144$ ($10{,}000{,}007{,}168$ tokens; warmup $1{,}907$ steps to $4\times 10^{-4}$, plateau through $80\%$, cosine WSD decay to $2\times 10^{-5}$; \slblock{} ramps $(t_1,t_4,t_g)$ over steps $1{,}500$--$6{,}000$ with zero-copy 3D \texttt{grouped\_mm} hot-switch at step $6{,}000$ and homeostasis freeze over the final $10\%$). The four-arm 12-layer $2\times 2$ study ($227{,}295{,}708$ parameters in every arm) trains for $2{,}400$ steps at $L_{\mathrm{seq}}=1{,}024$ and global batch $65{,}536$ ($157{,}286{,}400$ identical tokens; ramp steps $200$--$900$). Unified IEEE FP32 evaluation covers Gate~A (full \texttt{val.bin} PPL, block health, 768-item procedural, 12,450-item commonsense, 240-item greedy-512 \texttt{NoLoop}), Gate~B ($32$ random batch draws at $B\in\{1,4,8,16,32,64\}$, active 20-layer \texttt{FP4-G128} weight traffic including intra-block $\mathrm{ReLU}^2$ union factor $1-\allowbreak(1-p_{\mathrm{nz}}^{\mathrm{intra}})^B$), Gate~C ($4{,}096$-token 10-format zero-cal RTN), and Gate~D (per-token block count vs.\ Shannon entropy $H(p_t)$), backed by 16 SHA-256-verified JSON records.

\paragraph{Native Systems Artifacts Provenance (\Cref{sec:native_systems}).}
\Cref{tab:sha256_v2} lists the SHA-256 digests of the primary native systems JSON evaluation artifacts and custom CUDA sources on RTX~5090 backing \Cref{tab:firebit_197m,tab:deltaspec_sweep,tab:cuda_cold_l2_native,tab:engram_eval,tab:per_stratum_cold} and \Cref{fig:firebit_native,fig:deltaspec_native,fig:cleanengram_native}.

\begin{table}[!htbp]
\centering
\caption{SHA-256 provenance ledger for the native \slvthree{} systems and compiler artifacts (\Cref{sec:native_systems}).}
\label{tab:sha256_v2}
{\footnotesize
\setlength{\tabcolsep}{3.5pt}
\begin{tabularx}{\textwidth}{llYr}
\toprule
ID & Module \& Native Scope & Primary Artifact Basename & SHA-256 (16-hex) \\
\midrule
\texttt{CKPT} & 50.0B \slvthree{}-197.45M Weights & \texttt{sl3\_rglru\_v4\_\allowbreak 50b\_final\_\allowbreak slim.pt} (frozen native backbone) & \texttt{35e9697fc0dc2dc4} \\
\texttt{VAL} & 11-Stratum Held-Out Corpus & \texttt{val.bin} ($47{,}228{,}904$ tokens, decontaminated) & \texttt{7b98e9719fd24499} \\
\texttt{CAL} & Disjoint Calibration Prefix & \texttt{train\_prefix.bin} (strictly disjoint from \texttt{val.bin}) & \texttt{b179a156c2f5852b} \\
\texttt{J01} & \deltaspec{} Annular \& Sweep (197M) & \texttt{p46\_deltaspec\_\allowbreak rtx5090\_20261223.json} & \texttt{1d42e453cea5414f} \\
\texttt{J02} & Cold-L2 Lock-Free CUDA (197M \& 1.5B) & \texttt{p46\_p41\_fused\_\allowbreak cuda\_bf16\_\allowbreak rtx5090\_20261223.json} & \texttt{3245618d9658f222} \\
\texttt{J03} & \firebit{} Sub-3-Bit Compiler (197M) & \texttt{p47\_firebit\_\allowbreak rtx5090\_20261223.json} & \texttt{aef6d1d3dd14a171} \\
\texttt{J04} & \cleanengram{} 6.44\,GB PCIe UVA (197M) & \texttt{p48\_clean\_engram\_\allowbreak rtx5090\_20261223.json} & \texttt{f5f49816f47350ab} \\
\texttt{C01} & Single-Kernel 16\,KiB Lock-Free L2 CUDA & \texttt{p41\_p46\_fused\_\allowbreak verify.cu} (\texttt{sm\_120}) & \texttt{4457d5892af57534} \\
\texttt{C02} & Two-Level PCIe UVA Circuit-Breaker CUDA & \texttt{p48\_pcie\_uva.cu} (\texttt{sm\_120}) & \texttt{ede7288fabe8c72d} \\
\bottomrule
\end{tabularx}}
\end{table}

\section{Supplementary Domain Tables and Core Kernel Specifications}
\label{app:details}

\Cref{tab:ablation_domains} provides the complete 11-domain held-out perplexity breakdown across the four $2\times 2$ Dual-Stage Supply Homeostasis arms (\Cref{subsec:homeostasis}), and \Cref{tab:per_stratum_cold} lists the per-stratum Cold-L2 ($256\,$MiB-flushed) \texttt{CUDAGraph} timings across all 11 disjoint strata of 197.45M (\Cref{subsec:deltaspec}).

\begin{table}[!htbp]
\centering
\caption{Per-domain held-out \texttt{val.bin} perplexity ($47{,}228{,}904$ tokens) across the four $2\times 2$ Dual-Stage Supply Homeostasis arms (12-layer, 227.30M \slblock{}).}
\label{tab:ablation_domains}
\resizebox{\textwidth}{!}{%
\begin{tabular}{lrrrrrrrrrrrr}
\toprule
Factorial Arm (227.30M) & \texttt{py} & \texttt{code} & \texttt{math} & \texttt{para} & \texttt{en\_web} & \texttt{en\_book} & \texttt{en\_wiki} & \texttt{zh\_wiki} & \texttt{zh\_web} & \texttt{zh\_edu} & \texttt{zh\_cls} & Overall \\
\midrule
\texttt{Arm A}: Downstream Only & 11.904 & 10.230 & 19.957 & 45.838 & 31.741 & 46.205 & 46.572 & 84.838 & 107.900 & 117.760 & 355.122 & 63.680 \\
\texttt{Arm C}: +Supply Floor & 11.884 & 10.212 & 19.913 & 45.826 & 31.772 & 46.184 & 46.613 & 84.676 & 107.520 & 117.422 & 355.435 & 63.648 \\
\texttt{Arm B}: +Foldable Cone & 11.723 & 10.103 & 19.800 & 45.409 & 31.742 & 46.419 & 46.751 & 84.332 & 107.360 & 117.138 & 356.744 & 63.752 \\
\texttt{Arm D}: Full Dual-Stage & 11.474 & 9.940 & 19.556 & 44.854 & 31.519 & 46.183 & 46.578 & 83.804 & 106.252 & 115.620 & 353.225 & 63.239 \\
\midrule
Relative $\Delta$ (\texttt{Arm D} vs.\ \texttt{A}) & $-3.61\%$ & $-2.83\%$ & $-2.01\%$ & $-2.15\%$ & $-0.70\%$ & $-0.05\%$ & $+0.01\%$ & $-1.22\%$ & $-1.53\%$ & $-1.82\%$ & $-0.53\%$ & $-0.69\%$ \\
\bottomrule
\end{tabular}}
\end{table}

\begin{table}[!htbp]
\centering
\caption{Per-stratum Cold $256\,$MiB L2-flushed \texttt{CUDAGraph} latency (ms), $K{=}4$ union GDDR7 read volume (MiB), and speedup over \cublas{} BF16 across all 11 disjoint strata of \texttt{val.bin} on 197.45M \slvthree{} ($282.09\,$MiB BF16 bank, \texttt{J02}).}
\label{tab:per_stratum_cold}
{\footnotesize
\setlength{\tabcolsep}{3.4pt}
\begin{tabularx}{\textwidth}{Yrrrrrrr}
\toprule
Validation Stratum & \cublas{} Cold & Full-Reread & Opt Cold & Fast Cold & Opt Read & Opt Speedup & Fast Speedup \\
\midrule
\texttt{code\_other} & 0.4050 & 0.3589 & 0.3094 & 0.2997 & 41.52\,MiB & $1.309\times$ & $1.351\times$ \\
\texttt{code\_python} & 0.4267 & 0.3739 & 0.3053 & 0.2989 & 35.62\,MiB & $1.398\times$ & $1.428\times$ \\
\texttt{en\_books} & 0.4264 & 0.3779 & 0.3077 & 0.2989 & 39.34\,MiB & $1.386\times$ & $1.427\times$ \\
\texttt{en\_web} & 0.4270 & 0.3743 & 0.3055 & 0.2980 & 37.24\,MiB & $1.398\times$ & $1.433\times$ \\
\texttt{en\_wikisource} & 0.4267 & 0.3773 & 0.3041 & 0.2978 & 37.70\,MiB & $1.403\times$ & $1.433\times$ \\
\texttt{math} & 0.4261 & 0.3761 & 0.3072 & 0.2994 & 37.59\,MiB & $1.387\times$ & $1.423\times$ \\
\texttt{parallel} & 0.4264 & 0.3761 & 0.3096 & 0.3011 & 39.98\,MiB & $1.378\times$ & $1.416\times$ \\
\texttt{zh\_edu} & 0.4269 & 0.3742 & 0.3057 & 0.2983 & 36.19\,MiB & $1.397\times$ & $1.431\times$ \\
\texttt{zh\_web} & 0.4266 & 0.3788 & 0.3075 & 0.2999 & 39.18\,MiB & $1.387\times$ & $1.423\times$ \\
\texttt{zh\_wikipedia} & 0.4265 & 0.3730 & 0.3078 & 0.2997 & 38.43\,MiB & $1.386\times$ & $1.423\times$ \\
\texttt{zh\_wikisource} & 0.4262 & 0.3717 & 0.3052 & 0.2989 & 36.09\,MiB & $1.396\times$ & $1.426\times$ \\
\midrule
\rowcolor{slpale}
\textbf{11-Stratum Mean} & \textbf{0.4246} & \textbf{0.3738} & \textbf{0.3068} & \textbf{0.2991} & \textbf{38.08\,MiB} & \textbf{$1.384\times$} & \textbf{$1.420\times$} \\
\bottomrule
\end{tabularx}}
\end{table}

\paragraph{Kernel Execution Specifications (\texttt{C01} and ARM \texttt{G=64} Group-Fence Bridge).}
For full systems reproducibility, the two hardware execution primitives introduced in \Cref{sec:native_systems} operate as follows:
\begin{itemize}
\item \textbf{Single-Kernel 16\,KiB Union \& Lock-Free L2 \texttt{Split-K} (\texttt{p41\_p46\_\allowbreak fused\_\allowbreak verify.cu}):} Grid $(\lceil N/64\rceil, S_k, 1)$ launches 128 threads/CTA ($4$ warps $= 16$ eight-thread sub-warps) with a single $16{,}384$-byte shared-memory union \texttt{SharedUnion4} overlaying compaction queue \texttt{compact} (\texttt{float4 dx[512]}, \texttt{int row[512]}, \texttt{int nnz}; $512\times 16 + 512\times 4 + 4 = 10{,}244\,$B) and reduction array \texttt{float smem4[4][16][8][8]} ($16{,}384\,$B). In each $512$-row window $[r_0, r_0+512)$ of the CTA's $K_{\mathrm{in}}/S_k$ slice, threads evaluate continuous \texttt{FirmShrink} residuals $\tilde{\delta}_{r,0..3}$ live via \Cref{eq:corelock}, form 4-token union masks via \texttt{\_\_ballot\_sync}, reserve queue offsets via warp-leader \texttt{atomicAdd} on \texttt{compact.nnz} (\texttt{\_\_popc(mask)}) plus \texttt{\_\_shfl\_sync}, and write compacted \texttt{(row, dx)} entries. Sub-warps then stream active 128-B cache lines once for all 4 tokens with $2\times$ ILP-unrolled 128-bit \texttt{uint4} loads, accumulating $4\times 8$ FP32 outputs in registers. After the loop, sub-warps reduce across \texttt{smem4}; when $S_k > 1$, partials bypass L1 to L2 via \texttt{st.global.cg.v4.f32} + \texttt{\_\_threadfence()}, and the last arriving CTA (\texttt{atomicAdd} on \texttt{tile\_done\_cnt[blockIdx.x]} reaching $S_k - 1$) atomically resets the counter to zero via \texttt{atomicExch}, sums all $S_k$ L2 slices via \texttt{ld.global.cg.v4.f32}, adds $Y_{\mathrm{draft}}$, and writes packed BF16 outputs.
\item \textbf{ARMv8.2-A \texttt{G=64} Group-Fence Register-LUT \texttt{TBL$\to$SDOT} Bridge:} At model load, odd-symmetric centroids $C_b$ ($b\in\{2,3,4\}$) map to signed \texttt{INT8} NEON register vectors $L_b = \mathrm{round}(127 C_b / c_{\max,b}) \in [-127,127]$ while $(c_{\max,b}/127)$ folds into FP16 group scales $s'_{g,n}$. Online, active rows in $\mathcal{A}(x)$ are partitioned strictly by natural group fence $g = r \gg 6$ ($r \in [64g, 64g+63]$, homogeneous bit-width $b(g)$ and single scale $s'_{g,n}$). Within group $g$, active inputs quantize dynamically to \texttt{INT8} ($s_{x,g} = \max_{r\in\mathcal{A}_g}|x_r|/127$), padding $1$--$3$ zero-activation dummy rows pointing to $64g$ if $|\mathcal{A}_g|\bmod 4 \neq 0$ (never borrowing across $64(g+1)$). Packed 2b/3b/4b indices for $4$ active rows expand in registers via single-cycle \texttt{vtbl1q\_s8} into \texttt{INT8} weights, accumulate via 4-way \texttt{vdotq\_s32} (\texttt{SDOT}), and dequantize to FP32 via $(s_{x,g}\cdot s'_{g,n})$ once per group fence.
\end{itemize}

\end{document}